\PassOptionsToPackage{table}{xcolor}
\documentclass{article}
\usepackage{iclr2027_conference,times}

\usepackage{amsmath,amsfonts,bm}

\def\eqref#1{equation~\ref{#1}}

\def\1{\bm{1}}

\DeclareMathAlphabet{\mathsfit}{\encodingdefault}{\sfdefault}{m}{sl}
\SetMathAlphabet{\mathsfit}{bold}{\encodingdefault}{\sfdefault}{bx}{n}

\usepackage{hyperref}
\usepackage{url,graphicx,booktabs,tabularx,multirow,makecell}
\usepackage{amsmath,float,mathptmx,placeins}
\usepackage[table]{xcolor}
\usepackage{subcaption,array,enumitem,etoc}
\usepackage{subfiles}

\newcolumntype{G}{!{\hspace{2pt}\vrule width 0.4pt\hspace{3pt}}ccc}
\newcommand{\atifla}[1]{\hfill\textcolor{gray}{#1}\hspace*{1cm}}
\iclrfinalcopy
\title{FakeVLA: A Probe for Analyzing\\Visual Representations for Robot Actions}
\hypersetup{hidelinks,
  pdftitle={FakeVLA: A Probe for Analyzing Visual Representations for Robot Actions},
  pdfsubject={ICLR 2027},
  pdfkeywords={robotic manipulation, visual representations, nearest-neighbor retrieval, vision-language-action models}}

\usepackage[T1,OT1]{fontenc}
\usepackage{accsupp}

\newcommand{\cedillaS}[1]{%
  \BeginAccSupp{method=pdfstringdef,unicode,ActualText={#1}}%
  #1\EndAccSupp{}%
}

\newcommand{\authorline}[1]{%
  {\fontencoding{T1}\selectfont\bfseries #1}%
}

\newcommand{\affiliationline}[1]{%
  {\normalfont\fontencoding{T1}\selectfont #1}%
}

\author{%
\authorline{Yaman Ye\cedillaS{ş}ilnur\textsuperscript{1,2,4},
Ahmet Eren Çolak\textsuperscript{1,2},
Aytaç Sekmen\textsuperscript{1,2},}\\
\authorline{Muhammet Ali \cedillaS{Ş}entürk\textsuperscript{1,2},
Deniz Aynur\textsuperscript{2,3,4},
Murat Kanta\cedillaS{ş}\textsuperscript{4},}\\
\authorline{Erol Sahin\textsuperscript{1,2},
Sinan Kalkan\textsuperscript{1,2,\textdagger},
Ramazan Gokberk Cinbis\textsuperscript{1,2,\textdagger}}\\[4pt]
\affiliationline{\textsuperscript{1}Dept. of Computer Eng., Middle East Technical University, Türkiye}\\
\affiliationline{\textsuperscript{2}METU Robotics and AI Research Center (ROMER), Türkiye}\\
\affiliationline{\textsuperscript{3}INSA Centre-Val de Loire, France}\\
\affiliationline{\textsuperscript{4}Arçelik A.Ş., Türkiye}
\\[3pt]
\affiliationline{\textsuperscript{\textdagger}Equal senior contribution.}
}

\hypersetup{
  pdfauthor={Yaman Yeşilnur, Ahmet Eren Çolak, Aytaç Sekmen,
  Muhammet Ali Şentürk, Deniz Aynur, Murat Kantaş,
  Erol Sahin, Sinan Kalkan, Ramazan Gokberk Cinbis}
}

\begin{document}
\maketitle
\etocdepthtag.toc{main}

\begin{abstract}
Frozen vision encoders are commonly evaluated through downstream probes that
reveal what information is encoded and how readily it can be used for prediction.
In robotic manipulation, however, visual representations are typically evaluated
within complete visuomotor policies, making it difficult to separate representation
quality from downstream control. We propose FakeVLA, a framework for probing frozen
visual representations through manipulation-specific tests that connect feature
geometry to action selection. FakeVLA uses nearest-neighbor (NN) retrieval to select
actions from demonstrations. We introduce Drift, the distance between the
end-effector positions of the demonstrations selected by visual and
state-based retrieval. We also use lightweight action predictors to test
whether useful information remains decodable beyond local NN geometry.
We evaluate generic, vision-language, and VLA-derived representations under
controlled state and visual shifts, and compare probe trends with corresponding
full-VLA policies whose vision modules remain frozen. With fixed object locations, lower Drift is strongly
associated with higher manipulation success, and texture changes cause the
largest drop in performance. Nonlinear predictors perform strongly under familiar
observations but degrade more sharply under visual shifts than NN retrieval,
showing that action decodability and local geometry capture distinct properties.
Across models and test conditions, probe performance is positively associated with
full-VLA performance, but it does not reproduce full-VLA rankings.
Frozen visual features support
action retrieval across multiple object layouts, but most encoders achieve lower
placement success on new combinations of familiar object and target positions.
Finally, strong within-domain performance does not carry over across domains:
cross-domain retrieval remains substantially weaker, although VLA pretraining and
real-domain adaptation improve Sim$\rightarrow$Real transfer.
Our code is available at \url{https://github.com/romerhomerobotics/FakeVLA}
\end{abstract}

\section{Introduction}

\begin{figure}[!t]
    \centering
    \includegraphics[
        width=\linewidth,
        height=0.48\textheight,
        keepaspectratio,
        trim=68bp 20bp 48bp 6bp,
        clip
    ]{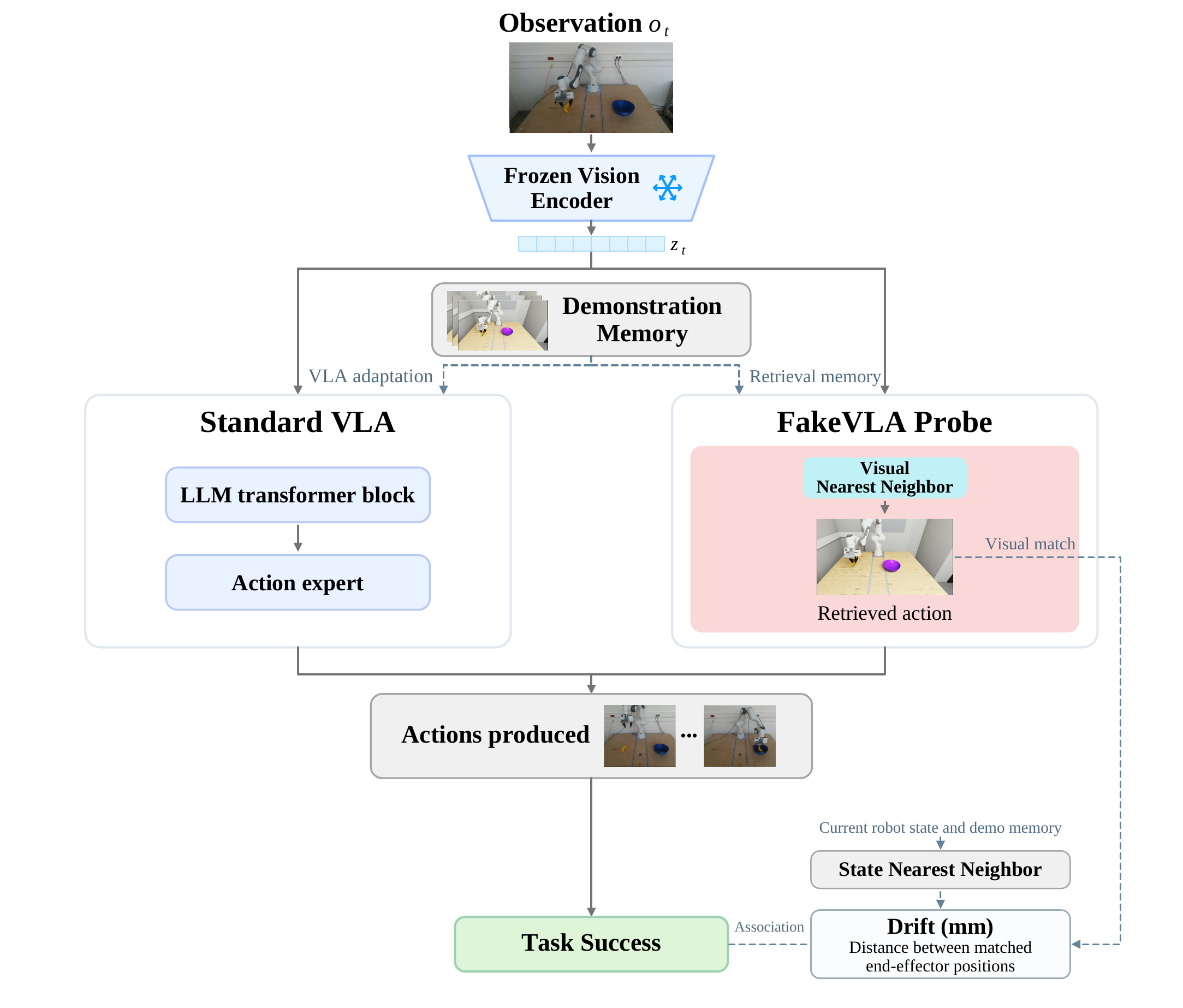}
    \caption{\textbf{Standard VLA and FakeVLA.}
    Both paths use features from a frozen vision encoder. The standard VLA
    generates actions through a learned policy, while FakeVLA retrieves
    actions from the visually nearest demonstration frame. Both are
    evaluated on task success. For FakeVLA, State--Vision Drift measures
    the distance between the end-effector positions of the visual and
    state-based matches.}
    \label{fig:teaser}
\end{figure}

Learning-based robotic manipulation increasingly relies on large pretrained visual representations, including self-supervised encoders and vision-language models (VLMs) \citep{nvidia2025gr00tn1openfoundation, kim2024openvlaopensourcevisionlanguageactionmodel, black2026pi0visionlanguageactionflowmodel, intelligence2025pi05visionlanguageactionmodelopenworld}. Yet, unlike in computer vision—where the usefulness of an encoder is routinely isolated and analyzed through downstream probes \citep{alain2018understandingintermediatelayersusing, kornblith2019betterimagenetmodelstransfer, chen2020simpleframeworkcontrastivelearning, grill2020bootstraplatentnewapproach, oquab2024dinov2learningrobustvisual, radford2021learningtransferablevisualmodels, zhai2023sigmoidlosslanguageimage}—robotic visual encoders are almost exclusively evaluated through the success rate of a complete visuomotor policy \citep{nair2022r3muniversalvisualrepresentation, chi2024diffusionpolicyvisuomotorpolicy, kim2024openvlaopensourcevisionlanguageactionmodel}. This convention evaluates the representation indirectly, leaving the manipulation-relevant information intrinsically contained within the frozen visual features largely unexamined.

\noindent\textbf{Research Gap.} Standard VLA models map a visual observation $I_t$ to an action $a_t$ by composing a visual encoder $f_\theta$ with a policy $\pi_\phi$:

\begin{equation}
I_t \xrightarrow{f_\theta} z_t \xrightarrow{\pi_\phi} a_t.
\end{equation}
Evaluating systems purely on final action correctness tests the composition $\pi_\phi \circ f_\theta$, fundamentally entangling perception with action generation. Consequently, assessing a novel visual representation requires costly end-to-end policy optimization, and task failures cannot be cleanly attributed to perceptual deficits in $f_\theta$ versus capacity limitations in $\pi_\phi$. This leaves a critical gap in understanding the intrinsic manipulation capabilities of different visual representations.

\noindent\textbf{Main Contributions.} To address this gap, we introduce {\em FakeVLA}, a non-parametric probing framework that retrieves the nearest demonstration observation purely in visual feature space and reuses its associated action chunk. By applying this uniform retrieval mechanism across vision encoders, we eliminate downstream policy optimization from the comparison, making the manipulation-relevant local geometry of each representation directly observable.

To quantify this geometry, we introduce State--Vision Drift, the distance
between the end-effector positions of the demonstration frames selected by
visual and state-based retrieval. We report Drift alongside direct positional
error (Sec.~\ref{sec:metrics}). Our framework evaluates (1) action retrieval
for pick-and-place tasks with fixed and varied object locations, (2)
representation transfer across the sim-to-real gap, and (3) robustness to
changes in lighting, texture, and camera pose.

\noindent\textbf{Main Findings.}
Through extensive evaluations across off-the-shelf vision encoders,
VLM-derived representations, and VLA visual encoders, FakeVLA reveals
several properties of manipulation-relevant visual representations:
\begin{itemize}[leftmargin=*]

\item \textbf{Local visual geometry tracks manipulation success.}
State--Vision Drift is strongly negatively correlated with both Grasp
and Place success, showing that representations whose visual neighborhoods
better preserve manipulation-relevant physical state also support more
successful nearest-neighbor action retrieval. However, the absolute Drift
scale varies across objects, making it most useful as a comparative
diagnostic within a matched evaluation setting.

\item \textbf{Manipulation relevance and visual robustness are distinct.}
VLA-pretrained representations achieve the strongest average Grasp and
Place performance, but this advantage is not uniform across distribution
shifts. Texture produces the largest degradation across representations,
while camera-pose perturbations substantially reduce the nominal advantage
of VLA representations. Strong task performance therefore does not imply
uniform invariance to visual changes.

\item \textbf{Representation quality depends on how features are decoded.}
Linear probes recover little useful action information, whereas nonlinear
MLPs achieve strong performance under familiar observations but degrade
sharply under visual perturbations. Nearest-neighbor FakeVLA remains more
robust under these shifts, indicating that linear decodability, nonlinear
action decodability, and local neighborhood structure capture different
properties of the same frozen representation.
Across model--condition pairs, probe and full-VLA success rates are
positively associated. Within individual conditions, nearest-neighbor probe
and full-VLA rankings agree only partially.

\item \textbf{Strong within-domain performance does not carry over across domains.}
Representations support high manipulation success when demonstration memory
and execution remain within the same domain, but performance drops sharply
for Sim$\rightarrow$Real and Real$\rightarrow$Sim retrieval. VLA
pretraining provides a partial advantage in the Sim$\rightarrow$Real
direction, and real-domain adaptation further improves transfer, while
simulation-only adaptation can strengthen in-domain performance without
improving cross-domain compatibility.

\end{itemize}

\section{Related Work}

Appendix~\ref{app:related_work} provides an extended discussion.

\noindent\textbf{Probing Visual Representations.}
Pretrained visual representations are commonly evaluated through
frozen-feature probes, nearest-neighbor retrieval, and lightweight
downstream predictors to assess the accessibility of task-relevant
information. This paradigm has been applied to self-supervised
encoders such as SimCLR \citep{chen2020simpleframeworkcontrastivelearning},
BYOL \citep{grill2020bootstraplatentnewapproach}, and DINOv2
\citep{oquab2024dinov2learningrobustvisual}, as well as robotic
representations such as R3M \citep{nair2022r3muniversalvisualrepresentation}
and VI-PRoM \citep{jing2023exploringvisualpretrainingrobot}.
Unlike recognition-oriented probes, robotic manipulation requires
features that preserve physical-state distinctions relevant to action
selection. We therefore evaluate frozen representations through
manipulation-specific state correspondence and control.

\noindent\textbf{Representation Geometry and Retrieval-Based Manipulation.}
Representation geometry can be examined through visual correspondence
\citep{florence2018denseobjectnetslearning} and the recoverability
of robot-related variables
\citep{singh2026keplerencoderv01multimodalembeddingmodel}.
Retrieval-based imitation provides a complementary behavioral probe:
VINN \citep{pari2021surprisingeffectivenessrepresentationlearning}
reuses actions associated with visually similar demonstrations, while
subsequent methods extend retrieval-based control
\citep{kwon2025rtcachetrainingfreeretrievalrealtime,
pfeifer2026differenceawareretrievalpoliciesimitation,
zhang2026remobotretrievalbasedfewshotimitation}.
However, information accessible to a learned predictor need not be
organized into neighborhoods suitable for direct action reuse.
We therefore use Vision FakeVLA to probe local feature geometry
through retrieval and physical-state correspondence, and compare
its behavior with learned action prediction.

\noindent\textbf{Vision-Language-Action Models and Frozen Visual Features.}
VLA models combine pretrained visual representations with learned
robotic policies, differing in visual backbones and action generation
(Table~\ref{tab:vla_backbones}).
Complete-policy evaluation entangles representation quality with
policy architecture and optimization.
We isolate visual representations through shared retrieval and
learned-prediction settings, then examine whether the observed
trends persist in full VLA control.

\begin{table}[hbt!]
\centering
\caption{
Representative VLA models, their visual backbones, and
action-generation mechanisms. For OpenVLA, OFT denotes the fine-tuning recipe used for the
corresponding full policy; see Appendix~\ref{app:openvla_naming}.
}
\label{tab:vla_backbones}

\footnotesize
\setlength{\tabcolsep}{5pt}
\renewcommand{\arraystretch}{1.15}

\resizebox{\columnwidth}{!}{%
\begin{tabular}{@{}lll@{}}
\toprule
\textbf{VLA Model} &
\textbf{Visual Backbone} &
\textbf{Action Generation} \\
\midrule

OpenVLA
\atifla{\citep{kim2024openvlaopensourcevisionlanguageactionmodel,kim2025finetuningvisionlanguageactionmodelsoptimizing}}
&
DINOv2 + SigLIP
&
Continuous action chunks (OFT)
\\

$\pi_{0.5}$
\atifla{\citep{intelligence2025pi05visionlanguageactionmodelopenworld}}
&
PaliGemma (SigLIP)
&
Flow matching
\\

X-VLA
\atifla{\citep{zheng2025xvlasoftpromptedtransformerscalable}}
&
Florence-2-Large
&
Soft-prompted Transformer
\\

GR00T N1.7
\atifla{\citep{nvidia2025gr00tn1openfoundation}}
&
Cosmos-Reason2-2B (Qwen3-VL)
&
Flow-matching DiT
\\

\bottomrule
\end{tabular}%
}
\end{table}

\begin{figure}[hbt!]
    \centering
    \includegraphics[width=0.99\linewidth]{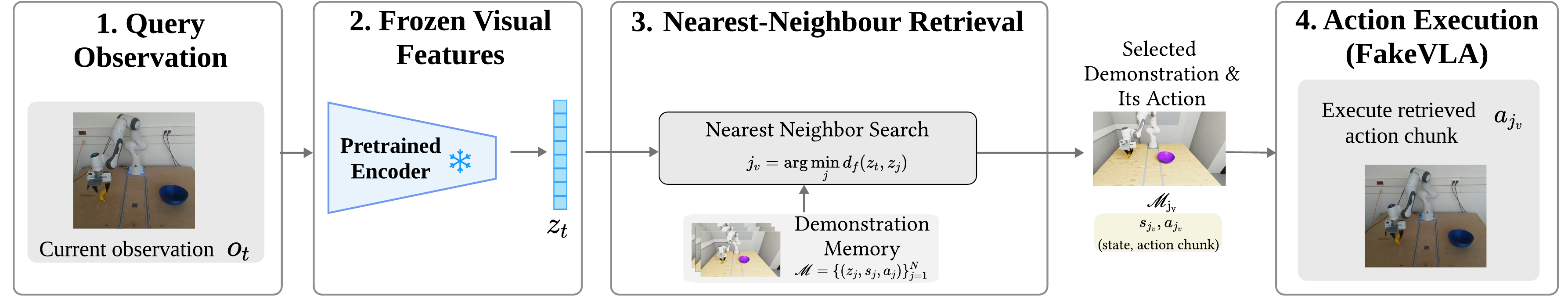}
    \caption{\textbf{An overview of FakeVLA.} FakeVLA is a visual probe that uses visual features of the current observation $o_t$ to retrieve the visually closest demonstration $o'_t$ from the demonstration memory. FakeVLA executes the action corresponding to the retrieved demonstration.}
    \label{fig:method_overview}
\end{figure}

\section{Methodology: FakeVLA}
\label{sec:method}

FakeVLA probes manipulation-relevant information encoded in frozen visual
representations independently of a separately trained action
predictor. As illustrated in Figure~\ref{fig:method_overview}, given a memory of robot demonstrations,
Vision FakeVLA retrieves observations using visual features
and executes their associated actions.

\subsection{Problem Definition}

We assume a dataset of $K$ robot demonstrations,
$\mathcal{D}=\{\tau_i\}_{i=1}^{K}$, where each trajectory
$\tau_i=\{(I_{i,t},s_{i,t},a_{i,t})\}_{t=1}^{T_i}$
contains visual observations, corresponding physical states,
and executed actions or action chunks. For a frozen visual encoder $f_\theta$, we construct a
demonstration memory from all demonstration observations:
\begin{equation}
\mathcal{M}
=
\left\{
(z_{i,t},s_{i,t},a_{i,t})
\;\middle|\;
\substack{
i=1,\ldots,K\\
t=1,\ldots,T_i
}
\right\},
\qquad
z_{i,t}=f_\theta(I_{i,t}),
\label{eq:memory}
\end{equation}
where $I_{i,t}$ is a visual observation, $z_{i,t}$ its
representation, $s_{i,t}$ the corresponding physical state,
and $a_{i,t}$ the associated action or action chunk.
Our goal is to probe how effectively the visual representation
supports action selection from the demonstration memory
given a query image $I$.

\subsection{FakeVLA}
\label{sec:vision_fakevla}
\paragraph{Vision FakeVLA.}

Given demonstration memory $\mathcal{M}$, Vision FakeVLA retrieves the
nearest demonstration to the current observation $I_t$ in frozen visual
feature space:
\begin{equation}
j^v(t)=\arg\min_j d_f\!\left(f_\theta(I_t),z_j\right),
\label{eq:vision_nn}
\end{equation}
where $d_f$ is cosine distance. We concatenate the front and wrist features,
normalize the resulting vector to unit length and use FAISS inner-product
search. For these normalized vectors, this is equivalent to cosine
nearest-neighbor search. We retrieve the action chunk starting at the matched
frame and update the action queue after each new observation
(Appendix~\ref{app:setup_details}). This tests whether visually similar
observations support the reuse of demonstrated actions.

\paragraph{State FakeVLA.}
\label{sec:state_fakevla}

For complementary analysis, State FakeVLA retrieves directly in physical
state space. We define $s_t=[x_t,y_t,z_t,r_t,p_t,\psi_t,g_t]$, with
end-effector position $(x_t,y_t,z_t)$, roll--pitch--yaw
$(r_t,p_t,\psi_t)$, and binary gripper state $g_t\in\{-1,+1\}$. It retrieves
\begin{equation}
j^s(t)=\arg\min_j d_s\!\left(s_t,s_j\right),
\label{eq:state_nn}
\end{equation}
where $d_s(s,s')=\,\lVert\Delta \mathbf{p}\rVert_2+\,\lVert\Delta \mathbf{r}\rVert_2+\,\lvert\Delta g\rvert$
with position $\mathbf{p}$ in meters (robot base frame) and roll--pitch--yaw
$\mathbf{r}$ in radians (wrapped), without rescaling; only memory frames with
the query's gripper state are candidates, and $k=1$. StateNN is computed
offline for every VisionNN query as the Drift reference and is not deployed
as a policy.

\paragraph{Demonstration Memory.}
\label{sec:memory_conditions}

Demonstration memories are constructed from synchronized
robot trajectories containing visual observations,
physical states, and actions. Visual representations
are computed offline using the encoder under evaluation,
while the underlying demonstrations and retrieval
procedure remain fixed across encoder comparisons.

\section{Experiments}

\label{sec:experiments}

We evaluate visual representations through three complementary research
questions (RQs). \textbf{RQ1} asks whether frozen pretrained visual features
organize observations according to manipulation-relevant physical state and
remain robust under controlled distribution shifts. \textbf{RQ2} asks
whether trends exposed by nearest-neighbor FakeVLA remain informative when
the same frozen features are consumed by learned action predictors and
complete VLA policies. \textbf{RQ3} examines how task-specific visual
adaptation affects this structure within and across simulation and real-world
domains.

\subsection{Experimental Setup}

\paragraph{Task and dataset.}
We collect tabletop pick-and-place demonstrations for Apple and Banana in
simulation and for Banana in the real world. The Apple simulation memory holds
100 demonstrations, with 10 more held out for validation.
Our simulation environment is built in Isaac Sim and closely replicates the real-world setup in terms of robot, workspace, camera configuration, and task geometry.
In Exp.~1--3, the pick and place
locations remain fixed, while the robot's initial configuration is randomized
across episodes. Each demonstration is saved as visual observations, robot states,
and action sequences.
Probes see only front and wrist RGB images; further setup details are in
Appendix~\ref{app:setup_details}.

The simulation dataset is used as retrieval memory in RQ1; to train
the Linear and MLP probes and adapt the non-visual components of the
full VLAs in RQ2; and for VLA fine-tuning in RQ3. The visual encoder
remains frozen throughout RQ2 and is made trainable for the adapted
VLA variants in RQ3. The real-world dataset is used as retrieval
memory and for VLA fine-tuning with a trainable visual encoder in RQ3.

\paragraph{Object selection.}
Apple and Banana were chosen to provide complementary object geometries commonly
encountered in tabletop manipulation. Apple provides a compact, approximately
isotropic shape, whereas Banana provides an elongated and curved geometry with a more
direction-dependent grasp configuration. Evaluating both objects therefore tests
whether representation behavior is consistent across substantially different
geometric structures rather than being specific to a single object shape.

\paragraph{Visual encoders.}
We compare off-the-shelf representations from DINOv2, SigLIP, and
DINOv2+SigLIP; VLM-derived representations from Prismatic and PaliGemma;
and VLA-pretrained visual encoders from OpenVLA, $\pi_{0.5}$, GR00T, and
X-VLA (Appendix~\ref{app:experimental_details}). A canonical feature readout is used for each encoder in the main
comparison, while alternative pooling strategies and architectural variants
are treated as ablations.

\paragraph{Visual perturbations.} In simulation, we vary four factors independently:
\textbf{Light Intensity},
\textbf{Light Color}, \textbf{Camera Pose}, and \textbf{Texture}.
Light Intensity is varied over five levels
$\{2000, 6000, 12000, 20000, 30000\}$, while Light Color is sampled from
five distinct RGB illumination colors spanning red, blue, green, orange,
and cyan/teal. Camera Pose moves the front camera by $\pm2$\,cm
per axis, $\pm15^{\circ}$ roll and $\pm5^{\circ}$ pitch and yaw around a point
15\,cm above the training view.
Texture re-colors the table, stand, wall, floor, a gray plate mesh and
the robot; the bowl is never re-colored. These factors are varied
independently to measure sensitivity to controlled appearance and viewpoint
changes.
We additionally consider two robot-initialization conditions without visual
perturbations: \textbf{Dataset Init.}, where the robot is initialized from
the $t=0$ state of a demonstration episode, and \textbf{Unseen Init.},
where the initial robot state is not present in the demonstration dataset (Appendix~\ref{app:experimental_details}).

\subsection{Evaluation Metrics}
\label{sec:metrics}

We evaluate FakeVLA using three complementary metrics:
\textbf{Grasp}, \textbf{Place}, and
\textbf{StateNN--VisionNN Drift}.

\paragraph{Grasp and Place Success.}
Let $\mathrm{grasp}_i$ and $\mathrm{place}_i$ denote binary indicators of
successful grasping and task completion in rollout $i$, respectively.
Over $N$ evaluation rollouts,

\begin{equation}
P_{\mathrm{grasp}}
=
\frac{1}{N}\sum_{i=1}^{N}\mathrm{grasp}_i,
\qquad
P_{\mathrm{place}}
=
\frac{1}{N}\sum_{i=1}^{N}\mathrm{place}_i.
\label{eq:success}
\end{equation}

Reporting both separates object-acquisition failures from failures occurring
after a successful grasp.

\paragraph{StateNN--VisionNN Drift.}
To quantify the physical-state relevance of visual retrieval, we define
StateNN--VisionNN Drift as the hand-position distance between the
demonstrations selected by StateNN and VisionNN:

\begin{equation}
D_{\mathrm{drift}}(t)
=
\big\lVert \mathbf{p}_{j^s(t)}-\mathbf{p}_{j^v(t)}\big\rVert_2,
\label{eq:drift}
\end{equation}
where $\mathbf{p}_j$ is the hand position of memory frame $j$ (mm),
with rollout-level Drift defined as:
\begin{equation}
\overline{D}_{\mathrm{drift}}
=
\frac{1}{T}
\sum_{t=1}^{T}
D_{\mathrm{drift}}(t).
\label{eq:mean_drift}
\end{equation}
We average Drift over the queries in each rollout, then over all rollouts
in a condition, including failures. Lower Drift indicates closer agreement
between the two retrieval methods. Both can select positions far from the
current one. We therefore also report direct positional error,
$E(t)=\lVert \mathbf{p}_t-\mathbf{p}_{j^v(t)}\rVert_2$, which compares the
current end-effector position with the visual match.
On 1,215 held-out simulation frames, mean Drift and direct error for
DINOv2 were 7.02 and 7.06\,mm, respectively
(Appendices~\ref{app:common_query}--\ref{app:richer_state}).

\subsection{Downstream Probes and Policies}
\label{sec:downstream_policies}

Nearest-neighbor retrieval evaluates the local geometry of the frozen
representation, but unsuccessful NN control does not imply that
manipulation-relevant information is absent. We therefore evaluate the same
features using a linear layer and an MLP, testing linear and nonlinear action
decodability. Where available, we additionally evaluate the corresponding
full VLA while keeping its visual encoder frozen. Together, these comparisons
separate local neighborhood structure, learned action decodability, and
complete-policy behavior.
We report success rates (Section~\ref{sec:metrics}) with trial counts.
Each cell in Exp.~1--2 has 25 rollouts. We run one rollout per start for
Dataset Init.\ (25 dataset starts) and Unseen Init.\ (25 unseen starts).
For the other conditions, we run five rollouts from each of five starts
(Appendix Table~\ref{tab:app_protocols}). The 95\% Wilson intervals have
half-widths of up to about 18 percentage points.
We also repeat Exp.~1 on Apple with 100 rollouts per cell and report
bootstrap intervals that group rollouts by start
(Appendix~\ref{app:rerun100}). The full VLAs use their own action code
with a chunk size of 4.

\subsection{Exp. 1: Structure and Robustness of Frozen Representations (RQ1)}
\label{sec:rq1}

We first ask whether frozen pretrained visual representations organize
observations according to manipulation-relevant state, and whether this
structure remains useful under controlled distribution shifts.
FakeVLA encodes the current observation with a frozen visual encoder,
retrieves the nearest demonstration observation in feature space, and
executes its associated action chunk.

We evaluate \textbf{Grasp}, \textbf{Place}, and
\textbf{StateNN--VisionNN Drift} (\textbf{Drift}).
Grasp and Place measure closed-loop pick-and-place success, while Drift
measures the physical-state disagreement between the visually retrieved
demonstration and the nearest demonstration in ground-truth state space.
Lower Drift therefore indicates better alignment between visual
neighborhoods and manipulation-relevant physical state.

We evaluate the frozen representations under the initialization and
environmental conditions defined in the experimental setup. Full
per-condition results are reported in Appendix \ref{app:results}.

\begin{figure}[!htbp]
    \centering
    \includegraphics[width=\linewidth]
    {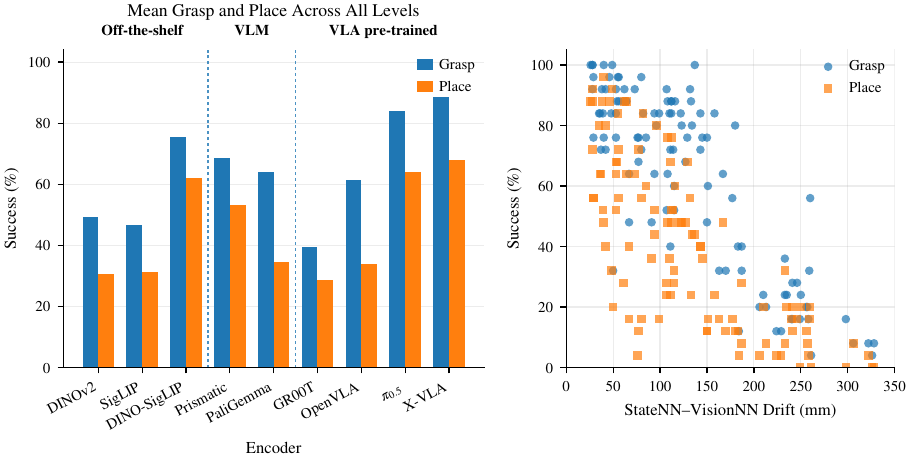}

    \caption{
    \textbf{Exp.~1: Overall evaluation of frozen representation quality.}
    Left: mean Grasp and Place success for Apple across the six evaluation
    conditions.
    Right: Grasp and Place success versus StateNN--VisionNN Drift for Apple
    and Banana.
    Lower Drift generally corresponds to higher task success, although the
    absolute Drift scale differs across objects.
    Full results are provided in Appendix Table~\ref{tab:rq1}.
    }
    \label{fig:rq1_main_summary}
\end{figure}

\paragraph{Results.}
Figure~\ref{fig:rq1_main_summary} shows that manipulation performance is
closely related to the physical-state organization of the visual feature
space. Across the 54 aggregated Apple encoder--condition observations
($9$ encoders $\times$ $6$ conditions), StateNN--VisionNN Drift is
strongly negatively correlated with Grasp ($r=-0.876$) and Place
($r=-0.805$), where $r$ is the Pearson correlation coefficient;
poorer agreement between visual and physical-state neighborhoods
therefore tends to coincide with lower task success.

Texture causes the largest drop in performance. For Apple, mean Grasp
falls from 86.7\% under Dataset Init.\ to 19.6\% under Texture, and Place
falls from 62.2\% to 8.0\%. Mean Drift increases from 54.1 to 241.7\,mm.
VLA-pretrained representations perform best on average, although their
advantage varies under camera-pose shifts.

\paragraph{Extended evaluation.}
We repeated the Apple experiment with 100 rollouts per encoder and condition.
Across the same six conditions, Drift remained strongly correlated with
Grasp ($r=-0.93$) and Place ($r=-0.83$). When we changed the scene textures
but kept the robot's appearance fixed, Grasp improved for seven of the nine
encoders compared with changing the robot's appearance as well
(Appendices~\ref{app:texture_norobot} and~\ref{app:rerun100}).

\paragraph{Varying object positions.}
In simulation, we combined three apple positions with three bowl positions
and used the same ten robot starts across all nine layouts. Six layouts
appeared in memory. Increasing the memory from 60 to 240 demonstrations
improved Grasp and Place for all nine encoders. With 240 demonstrations,
eight encoders placed the apple less often on the three held-out layouts.
For $\pi_{0.5}$, Place fell from 38\% to 12\%, while OpenVLA achieved
28\% and 29\%, respectively. In a separate test with a single fixed robot
start, eight encoders had no successful placements on held-out layouts
(Appendices~\ref{app:moving_objects} and~\ref{app:fixed_start}).

\paragraph{What does the robot retrieve before it moves?}
In a separate simulation experiment with an apple and a bowl, we examined the
first frame retrieved using $\pi_{0.5}$ and X-VLA features. The apple
position in that frame matched the apple position in the test scene in 78--80\% of trials on
seen layouts and only 10--17\% on held-out layouts. The gap was already
visible before the robot took its first action
(Appendix~\ref{app:offline_memory}).

\paragraph{LIBERO-Spatial.}
We also tested retrieval on all ten tasks in this simulation benchmark
\citep{liu2023liberobenchmarkingknowledgetransfer}. Using frozen features
from four LIBERO-fine-tuned VLAs, VisionNN achieved 53.5--69.5\% task
success under Dataset Init.\ across 200 rollouts per encoder. With unseen
robot starts, success fell to 3--6\% (Appendix~\ref{app:libero}).

\subsection{Exp. 2: From Representation Probes to Downstream Policies (RQ2)}
\label{sec:rq2}

Exp.~1 evaluates whether frozen representations organize observations into
manipulation-relevant local neighborhoods. We next ask whether the same
representations expose useful action information to different downstream
decoders. We keep the visual representation frozen and compare four action
mappings: a \textbf{Linear} probe, nearest-neighbor \textbf{FakeVLA}
(\textbf{NN}), a learned nonlinear \textbf{MLP}, and the corresponding
\textbf{full VLA} with its base visual encoder frozen.

Linear, NN, and MLP policies provide complementary probes of the same frozen
features. The linear probe measures whether actions can be recovered through
a single global linear mapping, NN measures whether local feature-space
neighborhoods directly support action reuse, and the MLP measures whether
action-relevant information can be recovered through a learned nonlinear
mapping. Full-VLA performance additionally incorporates the model-specific
action-generation architecture and training.

\begin{figure}[!htbp]
    \centering
    \includegraphics[width=\linewidth]
    {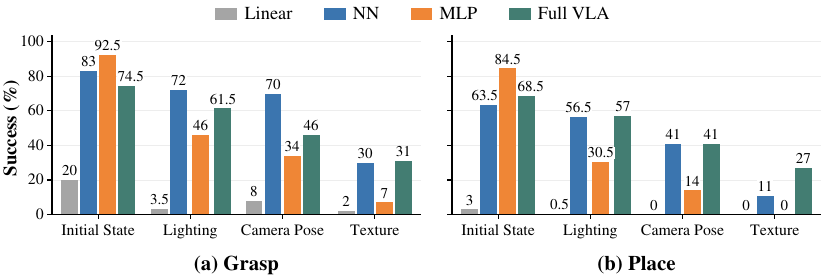}

    \caption{
        \textbf{Exp.~2: Comparison of action decoders over frozen visual
        representations.}
        Grasp and Place success are averaged over the four encoders with
        corresponding full-VLA evaluations.
        Dataset Init.\ and Unseen Init.\ are grouped as Initial State,
        while Light Intensity and Light Color are grouped as Lighting.
        Full results are provided in Appendix Table~\ref{tab:rq2_policy}.
    }
    \label{fig:apple_policy_comparison}
\end{figure}

\paragraph{Results.}
Figure~\ref{fig:apple_policy_comparison} shows that representation quality
depends strongly on how frozen features are consumed. Linear probes perform
poorly across nearly all conditions, while NN retrieval achieves substantially
higher success, showing that useful local feature-space structure can exist
without a successful global linear action mapping.

The MLP exposes more action-relevant information under familiar observations:
over Dataset Init.\ and Unseen Init., it achieves 92.5\% Grasp and 84.5\%
Place, compared with 83.0\%/63.5\% for NN. This advantage reverses under
visual shifts: MLP Place falls to 18.8\%, whereas NN retains 41.3\% and
the corresponding full VLAs 45.5\%.

Across the six conditions and four models (OpenVLA, $\pi_{0.5}$, X-VLA
and GR00T), NN success correlated with full-VLA success at $r=0.57$ for
Grasp and $0.40$ for Place (24 pairs). For the MLP, the corresponding
correlations were $0.63$ and $0.57$. When we ranked the four models
separately under each condition, agreement between NN and full-VLA
rankings was weak (mean Kendall's $\tau=0.12$ for Grasp and $0.08$ for
Place). The probe and full policies can therefore be sensitive to the same
conditions while ranking the models differently
(Appendix~\ref{app:vla_correlation}).

Thus, linear decodability, nonlinear action prediction, and local
neighborhood structure expose different properties of the same frozen
representation. Exp.~3 next asks whether this manipulation-relevant
structure remains compatible across simulation and reality.

\subsection{Exp. 3: Cross-Domain Representation Transfer and Adaptation (RQ3)}
\label{sec:rq3}

We finally ask whether manipulation-relevant visual geometry remains compatible
across simulation and real-world domains. Unlike Exp.~1 and Exp.~2, we now
explicitly modify the visual representation. For the supported VLA models, we
compare the original pretrained visual encoder with variants fine-tuned on
simulation or real-world demonstrations.
Each representation is evaluated under four memory--query configurations:
\textbf{Sim$\rightarrow$Sim}, \textbf{Sim$\rightarrow$Real},
\textbf{Real$\rightarrow$Sim}, and \textbf{Real$\rightarrow$Real}, where the
first domain specifies the demonstration memory and the second specifies the
query and execution domain. Full per-model results are reported in
Appendix Table~\ref{tab:rq3_sim2real}.

\begin{figure}[!htbp]
    \centering
    \includegraphics[width=\linewidth]
    {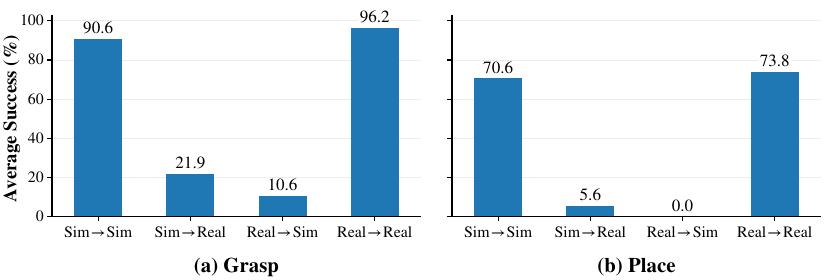}

    \caption{
        \textbf{Exp.~3: Within-domain and cross-domain retrieval performance.}
        Grasp and Place success are averaged over all evaluated
        representations and adaptations.
        The first domain denotes the demonstration-memory domain, while the
        second denotes the query and execution domain.
        Full results are provided in Appendix Table~\ref{tab:rq3_sim2real}.
    }
    \label{fig:rq3_domain_average}
\end{figure}

\paragraph{Results.}
Figure~\ref{fig:rq3_domain_average} reveals a large gap between within-domain
and cross-domain retrieval. Sim$\rightarrow$Sim achieves 90.6\% Grasp and
70.6\% Place, while Real$\rightarrow$Real achieves 96.2\%/73.8\%.
In contrast, Sim$\rightarrow$Real falls to 21.9\%/5.6\%, and
Real$\rightarrow$Sim to 10.6\% Grasp with no successful placements.

Among pretrained representations, generic/VLM features obtain 0\% Grasp
and Place under Sim$\rightarrow$Real, whereas pretrained VLA
representations average 30.0\% Grasp and 5.0\% Place, with X-VLA reaching
70\%/20\%. This advantage is directional: under Real$\rightarrow$Sim,
pretrained VLA representations average only 5.0\% Grasp versus 15.0\%
for the generic/VLM group, and neither achieves successful placement.
Adaptation further separates in-domain specialization from transfer.
Real fine-tuning improves average Sim$\rightarrow$Real performance from
30.0\%/5.0\% to 45.0\%/15.0\% Grasp/Place. Simulation fine-tuning
instead raises Sim$\rightarrow$Sim Place from 67.5\% to 82.5\%, while
reducing Sim$\rightarrow$Real performance to 12.5\%/2.5\%.
Cross-domain Grasp remains more common than successful Place, showing that
partial cross-domain correspondence does not necessarily support completion
of the full pick-and-place task. We use the same controller in both domains and apply no coordinate conversion (Appendix~\ref{app:matched_state}).

\section{Discussion}

\paragraph{Main results.}
Across the three experiments, FakeVLA reveals complementary properties of
frozen visual representations. First, lower Drift is associated with higher
Grasp and Place success under fixed layouts (Section~\ref{sec:rq1}).
Second, the usefulness of a representation depends on the decoder.
The MLP performs well under familiar observations but loses more accuracy
than NN under visual shifts (Section~\ref{sec:rq2}). Third, both simulated
and real demonstrations support successful retrieval within their own
domain, but performance drops sharply when the robot retrieves actions
from the other domain (Section~\ref{sec:rq3}).

\paragraph{Main takeaways.}

Our results suggest that manipulation-relevant representation quality is
multidimensional. Local physical-state geometry, action decodability, visual
invariance, and cross-domain compatibility are related but distinct
properties. Action-oriented pretraining generally improves manipulation
performance, but does not guarantee robustness to viewpoint or appearance
changes. This agrees with prior manipulation and VLA robustness studies that
identify lighting, texture, and camera variation as important sources of
failure \citep{pmlr-v270-burns25a,Fei_2026_CVPR,10342471}.

FakeVLA tests whether nearby visual observations support the reuse of
demonstrated actions. Its results depend on which demonstrations are
available. For example, an encoder that performs well on familiar layouts
may struggle when the same object positions appear in a new combination.
The probe also has limited agreement with full-policy rankings under the
same test conditions.

\begin{samepage}
\paragraph{Limitations.}
\label{sect:limitations}
Experiments~1--3 use fixed pick and place locations. Our Isaac Sim study
covers two objects, and our real-robot study covers one. The additional
simulation experiments vary object positions and extend the evaluation to
LIBERO-Spatial. The full VLAs use their own action execution code, which
can also affect comparisons with the probes (Appendix~\ref{app:limitations}).
FakeVLA also intentionally evaluates one-neighbor
action reuse. Poor retrieval therefore does not imply that action-relevant
information is absent, as demonstrated by the MLP results. Finally,
family-level comparisons are descriptive because the evaluated encoders and
VLAs differ in architecture, pretraining data, model scale, and downstream
action generation.
\par\end{samepage}

\section{Conclusion}

We introduced FakeVLA, a non-parametric probe for evaluating whether frozen
visual representations organize observations according to
manipulation-relevant physical state. Across controlled simulation shifts,
downstream action decoders, and sim-to-real transfer, our results show that
representation quality cannot be captured by a single notion of task
success. Local physical-state geometry strongly tracks manipulation behavior,
but action decodability, visual robustness, and cross-domain compatibility
remain distinct properties. VLA-pretrained representations generally provide
stronger manipulation performance and improved Sim$\rightarrow$Real
retrieval. Most encoders remain sensitive to visual and domain shifts and
struggle with layouts absent from the demonstration memory.
These results motivate evaluating visual representations directly, alongside
complete policies, when designing robust visuomotor systems.

\FloatBarrier

\subsubsection*{Acknowledgments}

This work was funded in part by Arçelik A.Ş.
G.~Cinbis is supported by the Young Scientist Awards Program (BAGEP)
of the Science Academy, Türkiye.

The numerical calculations reported in this paper were partially performed
at TUBITAK \mbox{ULAKBIM}, High Performance and Grid Computing Center (TRUBA resources).
We also thank ImageLab at the Department of Computer Engineering,
Middle East Technical University, for providing access to its computing cluster.

\subsection*{AI use statement}
We used generative AI tools to help write simulation code, plan additional
experiments, interpret results and improve the clarity of the manuscript.
We manually checked and tested the AI-assisted simulation code and reviewed
the text for accuracy. We take responsibility for the final content of
this work, including all claims, code and results.

\subsection*{Ethics statement}
Our study does not involve human participants. We discuss limitations and
potential failure modes in Section~\ref{sect:limitations} and
Appendix~\ref{app:limitations}.

\subsection*{Reproducibility statement}
Section~\ref{sec:method} describes the retrieval procedure.
Appendix~\ref{app:experimental_details} documents the encoders, training
settings, cameras and action interface. Table~\ref{tab:app_protocols}
summarizes the demonstration memories and evaluation protocols.
The supplementary code includes dependencies, configurations and scripts
for the retrieval probe, learned predictors and full VLA policies.

\bibliographystyle{iclr2027_conference}
\bibliography{iclr2027_conference}

\clearpage
\appendix
\etocdepthtag.toc{appendix}
\etocsettagdepth{main}{none}
\etocsettagdepth{appendix}{subsection}
\etocsettocstyle{\subsection*{Appendix contents}}{}
\tableofcontents

\section{Related Work: An Extended Discussion}
\label{app:related_work}

\noindent\textbf{Probing Visual Representations.}
A common practice in visual representation learning is to evaluate
pretrained encoders through constrained downstream probes rather
than solely through their pretraining objectives. This approach
has been adopted across supervised, self-supervised, and
vision-language pretraining to assess the transferability and
task-relevant information encoded in frozen visual features. Methods such as SimCLR
\citep{chen2020simpleframeworkcontrastivelearning}, BYOL
\citep{grill2020bootstraplatentnewapproach}, and DINOv2
\citep{oquab2024dinov2learningrobustvisual} learn visual representations without
task-specific supervision and are commonly evaluated using frozen features,
nearest-neighbor retrieval, or lightweight downstream predictors. Such evaluations
ask not only whether information is present in a representation, but also how
readily it can be accessed by a simple downstream mechanism.

Robotic manipulation increasingly relies on the same class of pretrained
representations. R3M \citep{nair2022r3muniversalvisualrepresentation} learns visual
features from large-scale human video and evaluates them as frozen inputs to
downstream robot policies, while VI-PRoM
\citep{jing2023exploringvisualpretrainingrobot} compares visual pretraining
strategies under controlled manipulation evaluation. Vision-language models such as
CLIP \citep{radford2021learningtransferablevisualmodels} and SigLIP
\citep{zhai2023sigmoidlosslanguageimage} provide another source of transferable
features, and systems such as CLIPort
\citep{shridhar2021cliportpathwaysroboticmanipulation} combine pretrained semantic
features with spatial mechanisms designed for manipulation.

The relevant prediction target in manipulation differs from standard recognition
probes. A useful representation must preserve distinctions required for selecting
actions as the robot, object configuration, gripper state, and task progress change.
Consequently, semantic separability alone does not establish that the representation
is organized appropriately for control. Our work adopts the probing perspective of
representation learning but evaluates frozen visual features through
manipulation-specific targets: physical-state correspondence and action selection.

\noindent\textbf{Representation Geometry and Retrieval-Based Manipulation.}
One way to evaluate a representation is to ask whether proximity in feature space
corresponds to similarity in an underlying task-relevant space. Visual
correspondence methods such as Dense Object Nets
\citep{florence2018denseobjectnetslearning} directly evaluate geometric
correspondence, while recent probing approaches such as Kepler
\citep{singh2026keplerencoderv01multimodalembeddingmodel} examine whether
robot-related variables can be recovered from learned visual representations.
These approaches test what information is accessible from visual features, but do
not necessarily determine whether the local geometry of the representation supports
action selection.

Retrieval-based imitation provides a direct behavioral test of this geometry. VINN
\citep{pari2021surprisingeffectivenessrepresentationlearning} retrieves visually
similar demonstration observations and reuses their associated actions, showing
that pretrained visual neighborhoods can support manipulation without learning a
fully parametric policy. RT-Cache
\citep{kwon2025rtcachetrainingfreeretrievalrealtime} extends retrieval-based control
to larger memories, while methods such as DARP
\citep{pfeifer2026differenceawareretrievalpoliciesimitation} and ReMoBot
\citep{zhang2026remobotretrievalbasedfewshotimitation} combine retrieval with
learned adaptation or trajectory reasoning.

These methods use retrieval primarily as a control or imitation mechanism:
the objective is to select useful demonstrations and improve task execution.
Our goal is different. We use retrieval as a diagnostic of the visual
representation itself. In particular, Vision FakeVLA probes an encoder's
ability to extract and organize manipulation-relevant physical state from
visual observations by asking whether nearby features correspond to nearby
physical states that admit similar actions. This distinction matters because
a representation may contain action-relevant information without organizing
it so that a single visual nearest neighbor yields an appropriate action,
while strong local neighborhood structure may support direct action reuse even
without a learned predictor. FakeVLA therefore fixes the retrieval rule across
encoders and treats nearest-neighbor control as a controlled probe rather than
a complete manipulation policy. We quantify this local physical-state geometry
by comparing the state retrieved in visual feature space with a state-space
nearest-neighbor reference, and separately evaluate the same frozen features
with learned action predictors to distinguish local neighborhood usability
from broader action decodability.

\noindent\textbf{Vision-Language-Action Models and Frozen Visual Features.}
Vision-language-action (VLA) models integrate pretrained visual or
vision-language representations with policies trained on robot
demonstrations, but differ substantially in both their visual backbones
and action-generation mechanisms. OpenVLA uses a fused
DINOv2+SigLIP representation with continuous action chunks
\citep{kim2025finetuningvisionlanguageactionmodelsoptimizing}, while
$\pi_{0.5}$ uses PaliGemma with a SigLIP visual backbone and
generate actions through flow matching
\citep{black2026pi0visionlanguageactionflowmodel,
intelligence2025pi05visionlanguageactionmodelopenworld}.
X-VLA instead builds on Florence-2-Large and uses a soft-prompted
Transformer for action generation
\citep{zheng2025xvlasoftpromptedtransformerscalable}, whereas
GR00T N1.7 uses Cosmos-Reason2-2B, based on Qwen3-VL, together with a
flow-matching DiT action model
\citep{nvidia2025gr00tn1openfoundation}.

These architectural differences make complete-policy comparisons
difficult to interpret as comparisons of visual representation quality:
performance may reflect the visual backbone, multimodal processing,
action decoder, optimization procedure, or their interaction. This
motivates evaluating the visual representations under a shared
downstream setting.

Our evaluation therefore freezes the visual representations and compares
them using the same nearest-neighbor retrieval mechanism and learned
action predictors. We additionally evaluate the corresponding complete
VLA policies on the same manipulation task to examine whether trends
observed through controlled representation probes persist in end-to-end
control.

\section{Additional Experimental Details}
\label{app:experimental_details}

\paragraph{Simulation and communication stack.}
Our simulation environment is implemented in Isaac Sim~5.1.
Simulation data collection and policy inference use ROS~2 as the
communication layer between the environment, inference pipeline, and robot
control components. The simulated setup is designed to reproduce the
corresponding real-world robot, workspace, camera configuration, and task
geometry as closely as possible.

\paragraph{Pretrained visual representations.}
\label{app:visual_representations}
For OpenVLA, we initialize from the
OpenVLA-7B checkpoint. For the off-the-shelf encoders, we use
\texttt{dinov2\_vitl14\_reg} for DINOv2 and
\texttt{siglip-so400m-patch14-224} for SigLIP; the fused
DINOv2+SigLIP representation uses these same two checkpoints.
For $\pi_{0.5}$, we use the PyTorch-converted checkpoint originating from
the Physical Intelligence JAX release. X-VLA is initialized from
\texttt{2toINF/X-VLA-Pt}, and GR00T from the \texttt{nvidia/GR00T-N1.7-3B}.

For NN retrieval and the Linear and MLP probes, we use the CLS-token output
for DINOv2, the pooled representation for SigLIP, and mean-pooled patch
features for the remaining encoders. The same feature readout is used
consistently across these probes for a given encoder.

\paragraph{Probe training and VLA adaptation.}
The Linear and MLP probes are trained using the same optimization setup.
The MLP uses a three-layer architecture with GELU activations and LayerNorm,
while the Linear probe consists of a single linear layer. Both are trained
with AdamW using a learning rate of $1\times10^{-4}$ and a batch size of 64
for up to 30 epochs, with early stopping based on validation loss and a
patience of five epochs.
The MLP predicts chunks of 4 actions.

For VLA fine-tuning, we use a batch size of 8, a learning rate of
$2\times10^{-4}$, and LoRA with rank 8, while otherwise retaining the
default optimization settings provided by each model repository. Fine-tuning
typically converges within approximately 4--6 epochs. The same training
configuration is used for the VLA evaluations in RQ2, where LoRA is applied
only to the non-visual components and the visual encoder remains frozen.
In RQ3, the visual encoder is instead made trainable to study the effect of
domain-specific visual adaptation.

\paragraph{OpenVLA terminology.}
\label{app:openvla_naming}
We refer to the visual representation as OpenVLA throughout. OpenVLA-OFT denotes the fine-tuning procedure used to adapt the corresponding VLA policy; it does not introduce a different visual backbone. Accordingly, adapted representations are reported as OpenVLA with the corresponding sim- or real-domain OFT adaptation.

\paragraph{Evaluation protocol.}
A fixed random seed governs the simulation setup for reproducibility.
Within each evaluation condition, the robot's initial configuration is
drawn from a fixed schedule (the harness configuration is the same for all
encoders). In Exp.~1 and Exp.~2 each condition is tested over $R=25$ rollouts:
Dataset Init.\ uses 25 dataset start episodes with one run each; Unseen Init.\ uses
25 distinct unseen start poses with one run each; Light Intensity, Light Color,
Camera Pose and Texture use 5 dataset start episodes with 5 runs each, and the 5
runs of a start differ in the perturbation draw (light level or color index, camera
and texture seed). Only these four conditions therefore repeat runs from the same
start. Table~\ref{tab:app_protocols} summarizes the main evaluation protocols.
Unseen Init.\ uses 25 fixed start positions that are not in the dataset, at least 6--8\,cm from the dataset start poses.
The same seeded evaluation sequence is used across encoders and NN, Linear
and MLP policies to provide matched comparison conditions; the full-VLA policies
use the same seen and unseen start schedule as VisionNN.
In Exp.~3, we evaluate each transfer configuration over $R=10$ rollouts.
Tables~\ref{tab:rq1} and~\ref{tab:rq2_policy} report 95\% Wilson intervals
for Grasp and Place. These assume independent outcomes and may be too narrow
when five runs share a start. Table~\ref{tab:rq3_sim2real} gives the
approximate maximum half-width for $n=10$.
For the extended Apple and moving-object evaluations, we resample entire
groups of trials that share a robot start. With a fixed start, we resample
scenes. We use 10,000 bootstrap resamples and preserve pairing for comparisons
on shared scenes. For fixed-start cells with no successes, we report exact
Clopper--Pearson intervals.

Real-world experiments are conducted under a consistent physical setup,
including the same robot, camera configuration, workspace, and lighting
conditions across evaluations, unless the corresponding experimental
condition explicitly changes one of these factors.

\paragraph{Automated data collection.}
Simulation demonstrations are collected automatically without human
intervention. Object poses are obtained directly from the simulator and are
used to generate the required end-effector motions for each pick-and-place
episode. Real-world collection follows the same high-level procedure:
the object pose is recorded automatically, the robot executes the
corresponding pick-and-place trajectory, and the robot performs the reset
required for the subsequent episode. Thus, human intervention is not
required between individual data-collection episodes.

\paragraph{Initialization diversity and overlap with the demonstration memory.}
\label{app:unseen_init}
Dataset Init.\ starts the arm at the first state of a demonstration in memory
(median position error 1.7\,mm). Unseen Init.\ uses 25 distinct start poses
outside the dataset. The four visual perturbation conditions reuse dataset
starts and change the appearance of the scene or the viewpoint. In
Exp.~1--3, both the object and the bowl remain at fixed locations.
Appendices~\ref{app:moving_objects} and~\ref{app:fixed_start} examine
what happens when their positions vary.

\subsection{Setup Details, Visual Inputs and Action Interface}
\label{app:setup_details}

\paragraph{Robot and simulator.}
All experiments use a Franka Panda arm with the Franka Hand, in simulation and
on the real robot. The simulator is Isaac Sim~5.1 with physics at 60\,Hz and
rendering at 30\,Hz. Each simulated evaluation episode runs for a fixed 600
simulator frames.

\paragraph{Cameras.}
Every policy sees two RGB cameras: a fixed front camera and a wrist camera on
the hand. In simulation both use Isaac Sim's RealSense D435 camera model and
are published as compressed 1280$\times$720 images. The front camera looks back
at the robot about 30$^{\circ}$ downward with a horizontal field of view of
about 90$^{\circ}$; the wrist camera has a horizontal field of view of about
70$^{\circ}$, matched to the calibration of the real wrist camera. A third
simulated camera only records evaluation videos and is never a policy input.
On the real robot, front and wrist Intel RealSense d435 cameras record 1280$\times$720
images at 30\,Hz.
No method uses depth.

\paragraph{What the probes see.}
The NN, Linear and MLP probes receive only the two RGB images: no depth, no
proprioception and no language. Memory and training frames are taken from the
recorded 1280$\times$720 videos, passed through one JPEG round trip (quality
95) and resized to 224$\times$224 (Lanczos, squashed from 16:9). At test time
each live frame is JPEG-compressed once and then resized by each encoder's own
preprocessing to 224\,px (GR00T: 256\,px with a 0.95 crop). Every encoder
therefore sees 224-px inputs (256\,px for GR00T), not the 1280$\times$720
stream. VisionNN concatenates the per-camera global features (front, wrist) and
$\ell_2$-normalizes the joint vector before exact cosine search; the MLP
concatenates the same two vectors. Example observations are shown in
Fig.~\ref{fig:app_sim_real}.

\paragraph{Actions.}
Each demonstration label is the per-step change of the end-effector state:
the change in hand position (m, robot base frame), the change in hand rotation
(xyz Euler angles of the relative rotation $R_{t+1}R_t^{\top}$, rad) and the
next gripper state ($\pm1$). The learned heads use per-dimension min--max
normalization to $[-1,1]$ with the same statistics for all methods and undo it
at inference; NN returns the raw recorded labels. NN retrieves the next 4
recorded actions of the matched frame, and the MLP predicts 4 actions that are
converted back to physical units with the demonstration statistics. Both
probes use the front and wrist images. For NN and MLP, a new prediction is
made at every control step and refreshes the action queue;
each action is sent as a Cartesian twist (change divided by 0.1\,s, rotation
included) to a pseudo-inverse-Jacobian velocity controller running at 100\,Hz,
and the gripper value is mapped linearly to a 0--4\,cm opening. The full VLAs
use their own inference code with the action chunk size set to 4. We therefore do not describe the
probe--VLA comparison as matched at the action level.

\paragraph{Perturbations.}
Table~\ref{tab:app_perturbations} lists the settings of each condition, and
Fig.~\ref{fig:app_perturbations} shows one picture per perturbation. Each
perturbation is drawn once per trial from a fixed seed and logged, so every
trial can be replayed.

\begin{table}[ht]
\centering

\caption{Visual perturbation settings. Only one factor changes per condition.}
\label{tab:app_perturbations}
\scriptsize
\setlength{\tabcolsep}{4pt}
\begin{tabularx}{\textwidth}{@{}lX@{}}
\toprule
\textbf{Condition} & \textbf{Setting} \\
\midrule
Light intensity & Sphere light at 2000 / 6000 / 12000 / 20000 / 30000 (0.25$\times$ to 3.75$\times$ the training intensity); the second, directional light is unchanged. \\
Light color & Five saturated tints of the same light: red, blue, green, orange and cyan. \\
Camera pose & Front camera only. Uniform draws within $\pm2$\,cm per axis, roll $\pm15^{\circ}$, pitch and yaw $\pm5^{\circ}$, around a point about 15\,cm above the training view; this is a viewpoint shift plus jitter. The wrist camera is never moved. \\
Texture & One material per trial for each surface group: table and stand, walls, floor, a gray plate mesh, and the robot (links, hand, fingers, wrist-camera housing), drawn from the scene's material library (12 table, 16 wall, 16 floor and 4 robot materials). The target object and the bowl are never re-colored; lighting and camera stay nominal.  \\
\bottomrule
\end{tabularx}
\end{table}

\newcommand{\observationimg}[1]{\includegraphics[height=2.3cm]{figs/observations/#1}}
\begin{figure}[ht]
\centering
\setlength{\tabcolsep}{2pt}
\begin{tabular}{@{}cccc@{}}
& \scriptsize Simulation, raw 1280$\times$720 & \scriptsize Real, raw 1280$\times$720 & \scriptsize Real, stored 224$\times$224 \\
\rotatebox{90}{\scriptsize\quad Front} &
\observationimg{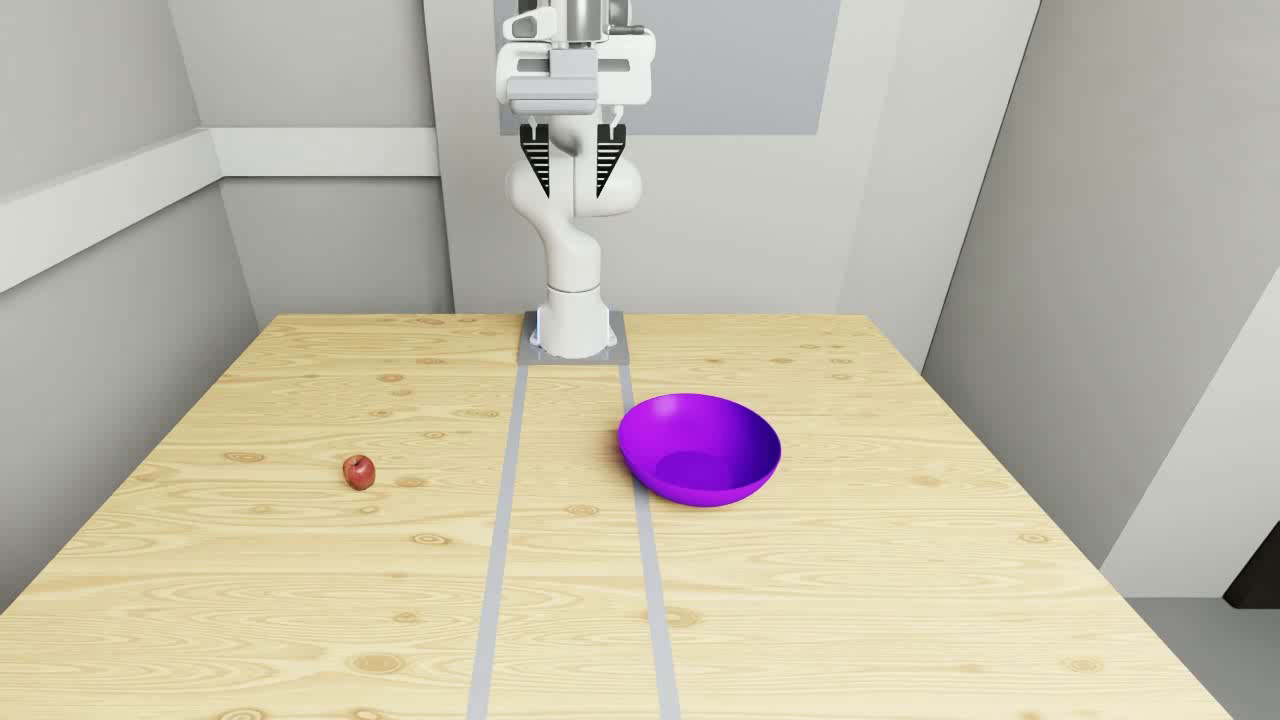} &
\observationimg{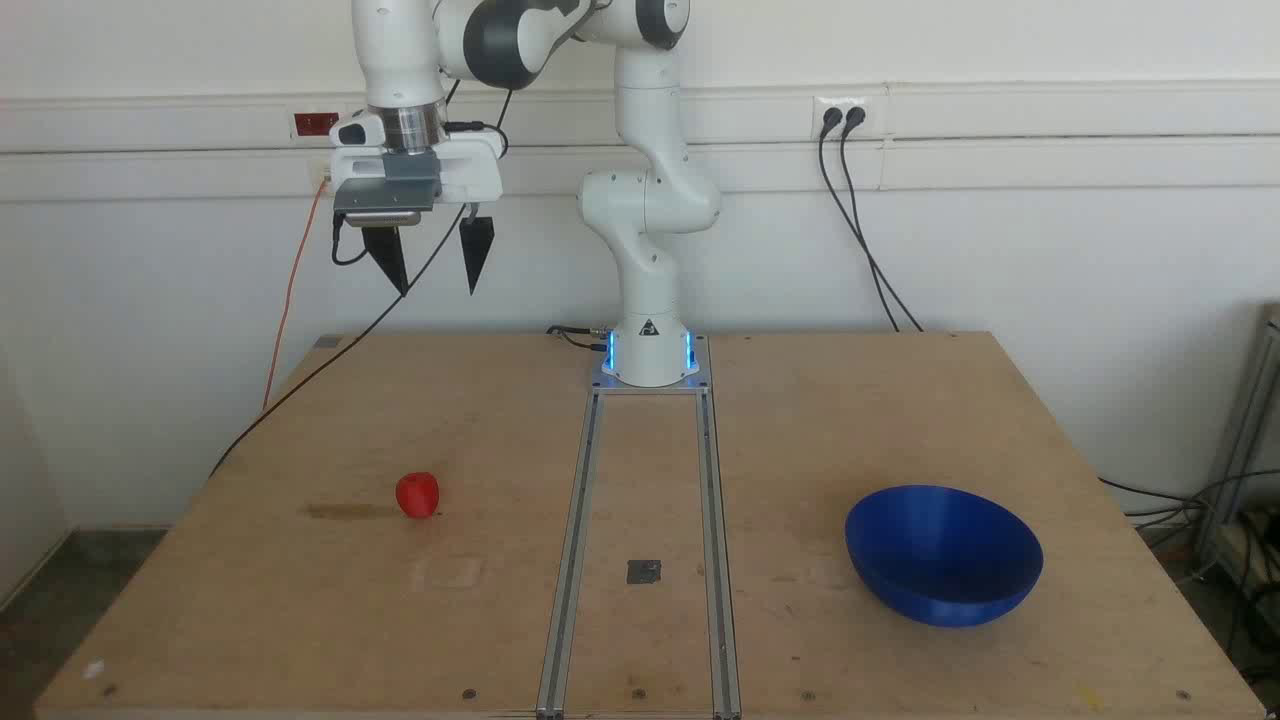} &
\observationimg{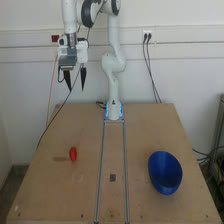} \\
\rotatebox{90}{\scriptsize\quad Wrist} &
\observationimg{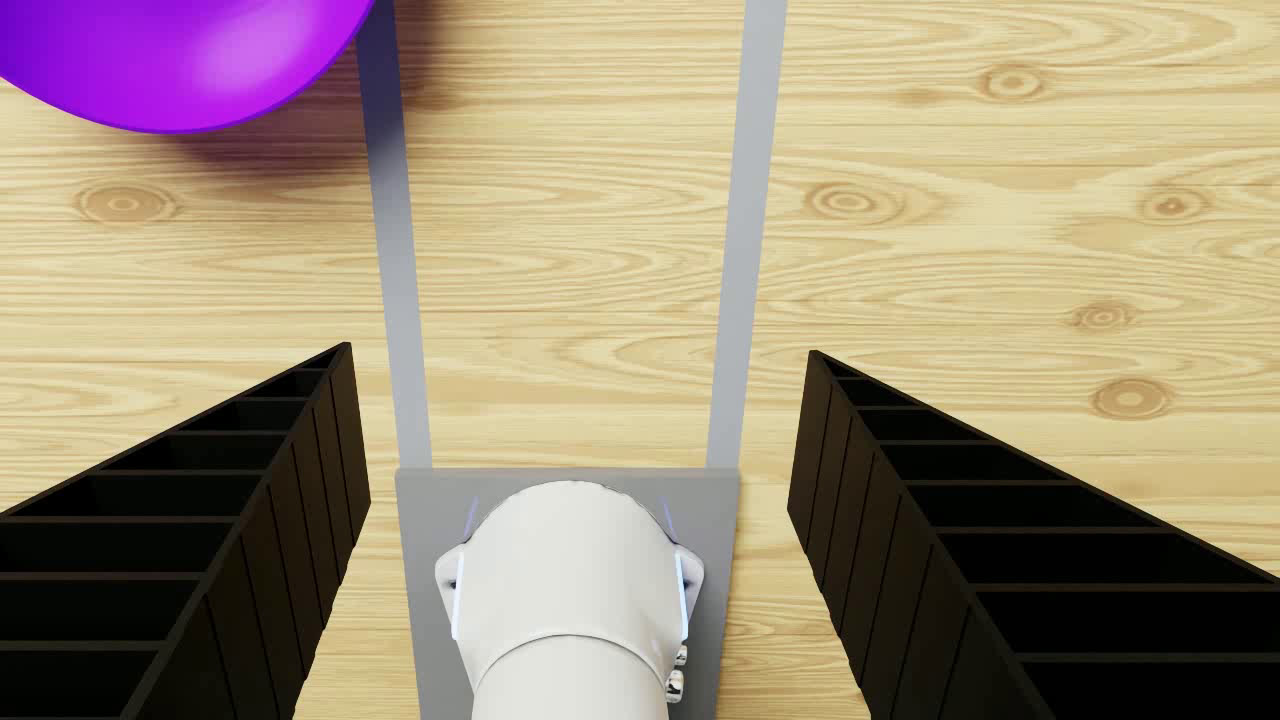} &
\observationimg{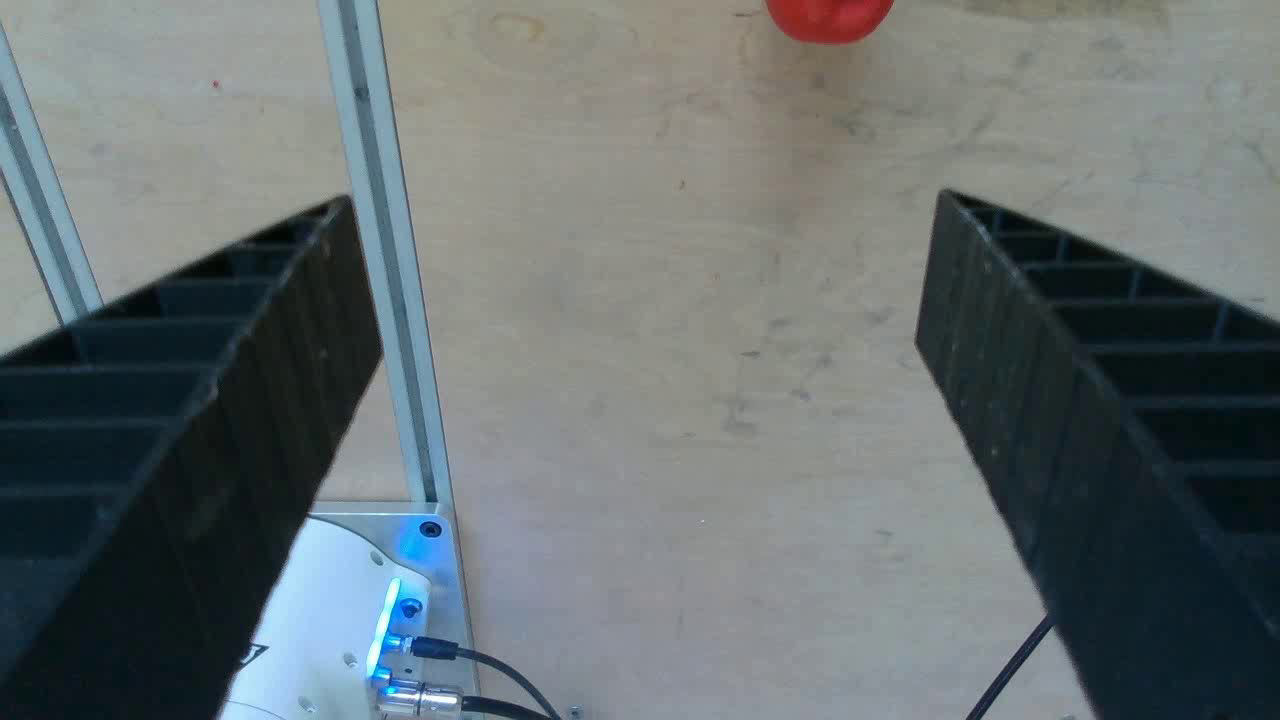} &
\observationimg{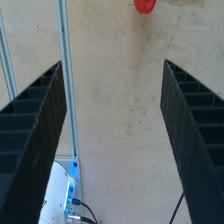} \\
\end{tabular}
\caption{\textbf{Simulation and real observations.} Front and wrist
cameras. Left: simulation, raw 1280$\times$720, first frame of a recorded run. Middle: real robot, raw 1280$\times$720. Right: real frames as
stored for training (224$\times$224, squashed from 16:9; a different episode
from the middle column). Visible physical mismatches include the table
texture, the bowl color (purple in simulation, blue in the real setup) and the
camera pose.}
\label{fig:app_sim_real}
\end{figure}

\newcommand{\perturbationimg}[1]{\includegraphics[width=0.24\linewidth]{figs/observations/#1}}
\begin{figure}[ht]
\centering
\setlength{\tabcolsep}{1pt}
\renewcommand{\arraystretch}{0.8}
\begin{tabular}{@{}cccc@{}}
\perturbationimg{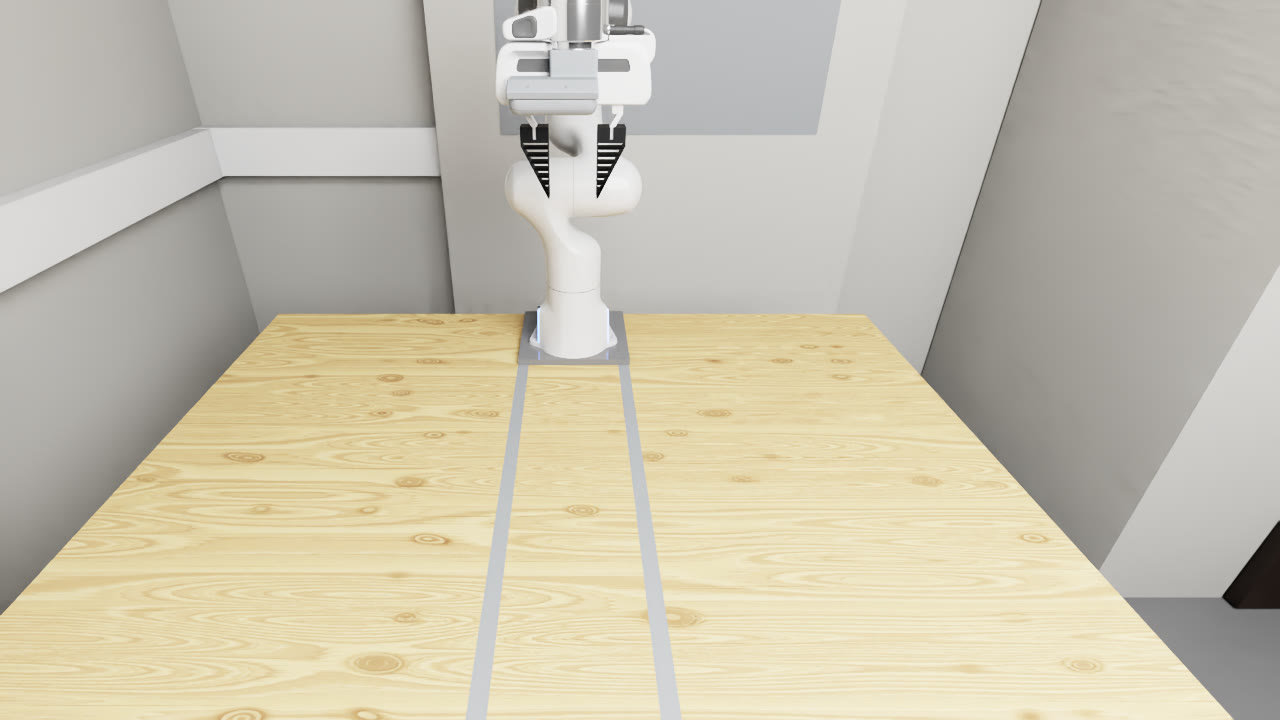} & \perturbationimg{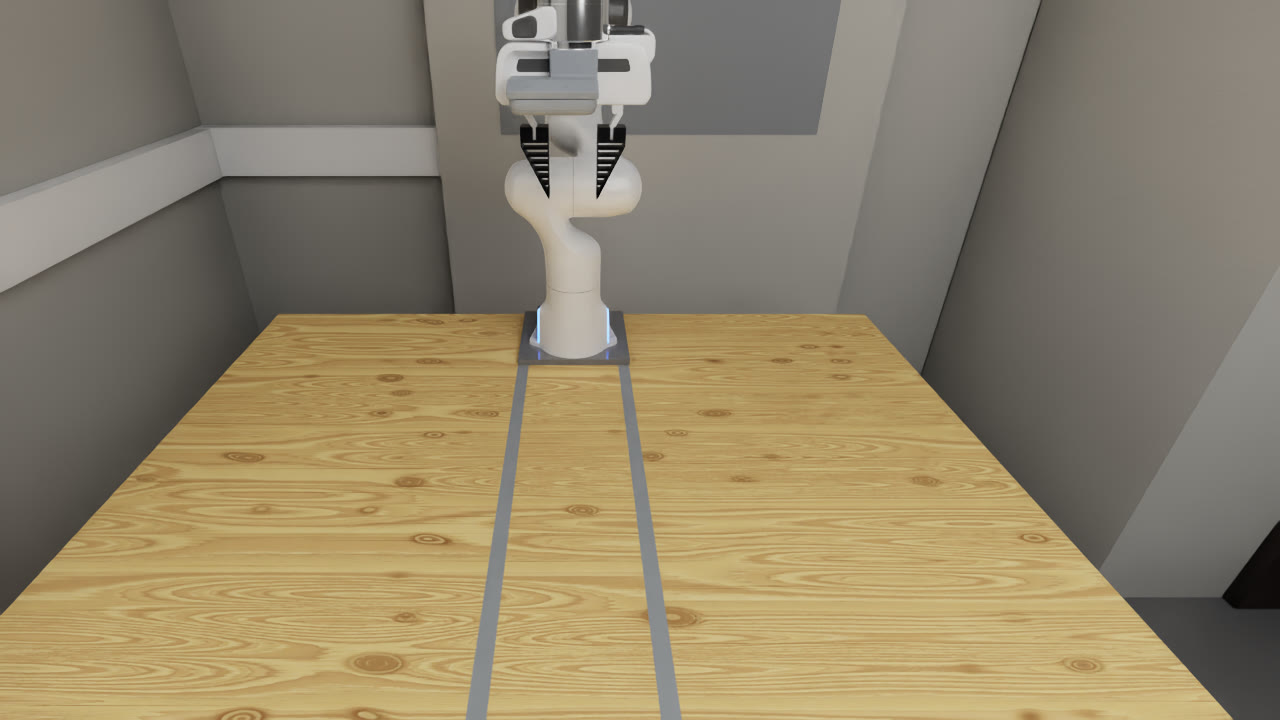} & \perturbationimg{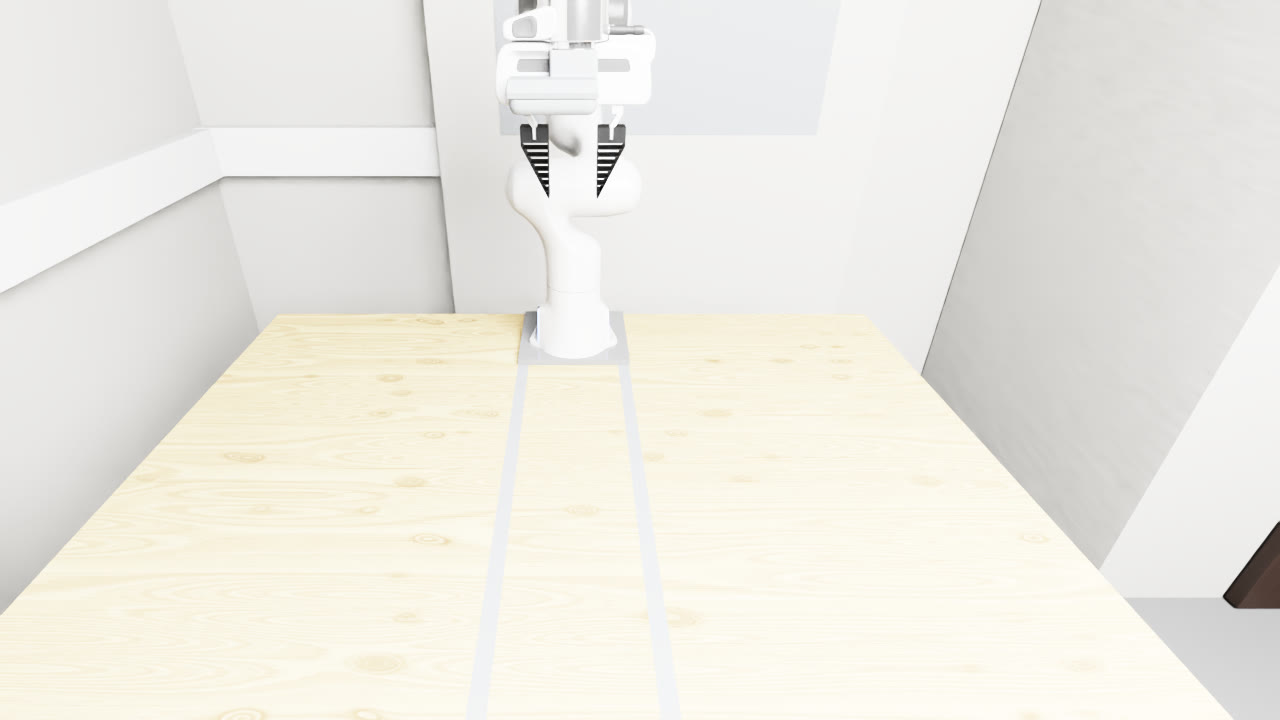} & \perturbationimg{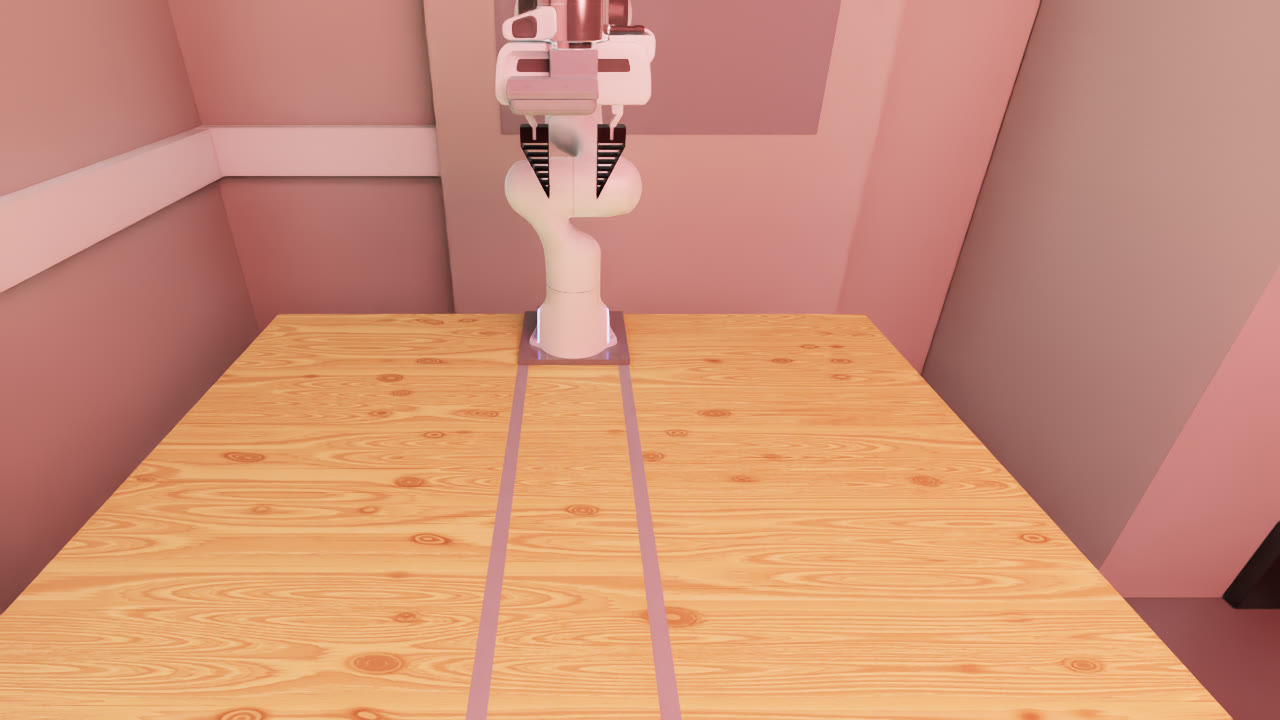} \\
\scriptsize (a) Nominal & \scriptsize (b) Intensity 2000 & \scriptsize (c) Intensity 30000 & \scriptsize (d) Color, red tint \\
\perturbationimg{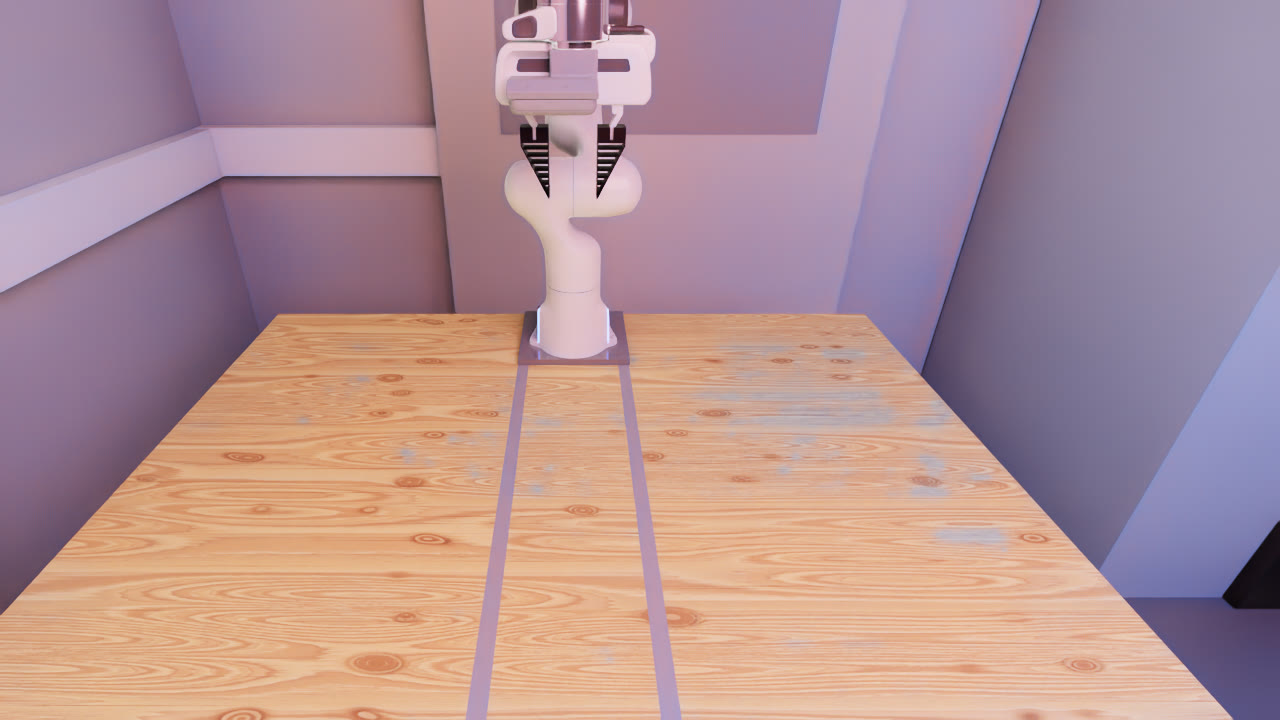} & \perturbationimg{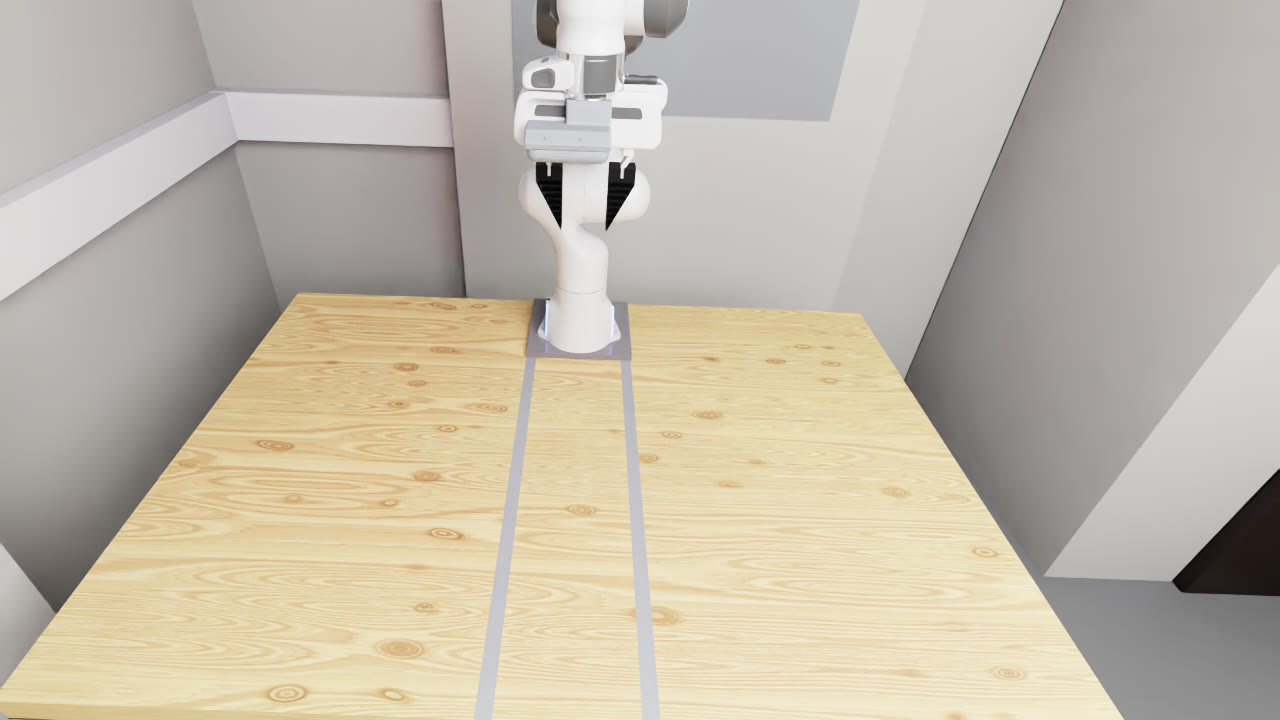} & \perturbationimg{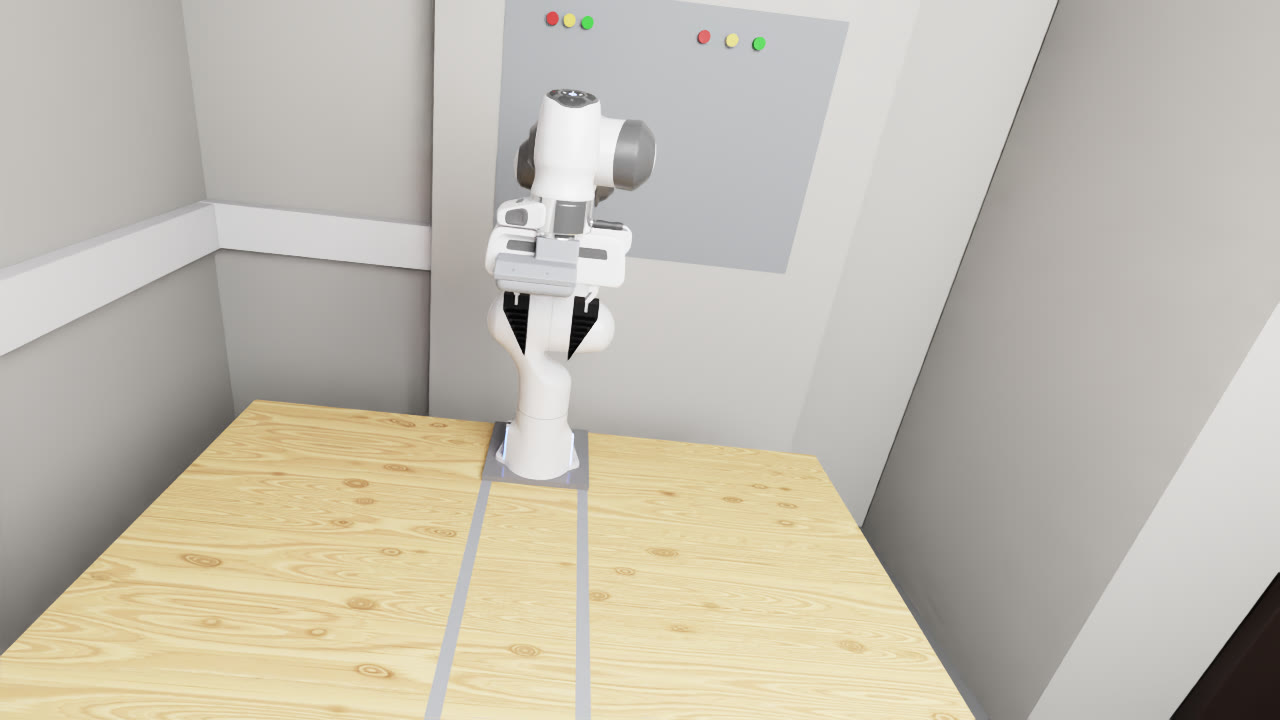} & \perturbationimg{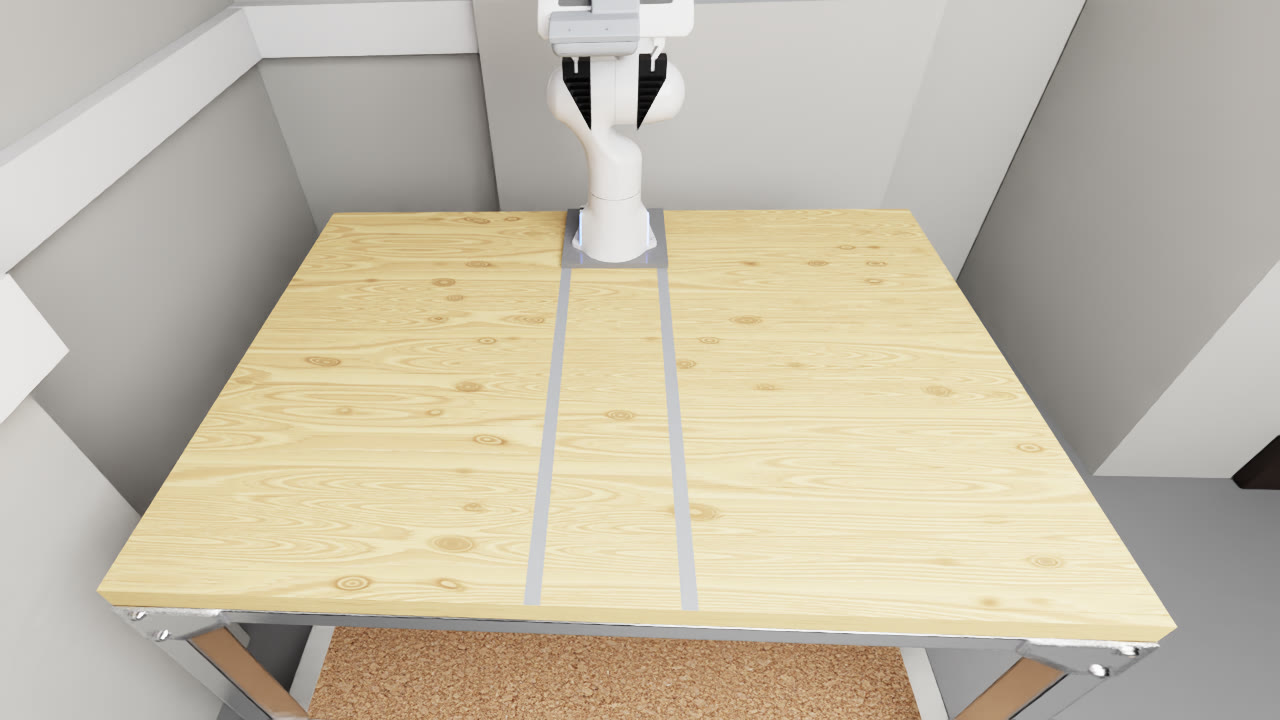} \\
\scriptsize (e) Color, blue tint & \scriptsize (f) Camera, center only & \scriptsize (g) Camera, draw 1 & \scriptsize (h) Camera, draw 2 \\
\perturbationimg{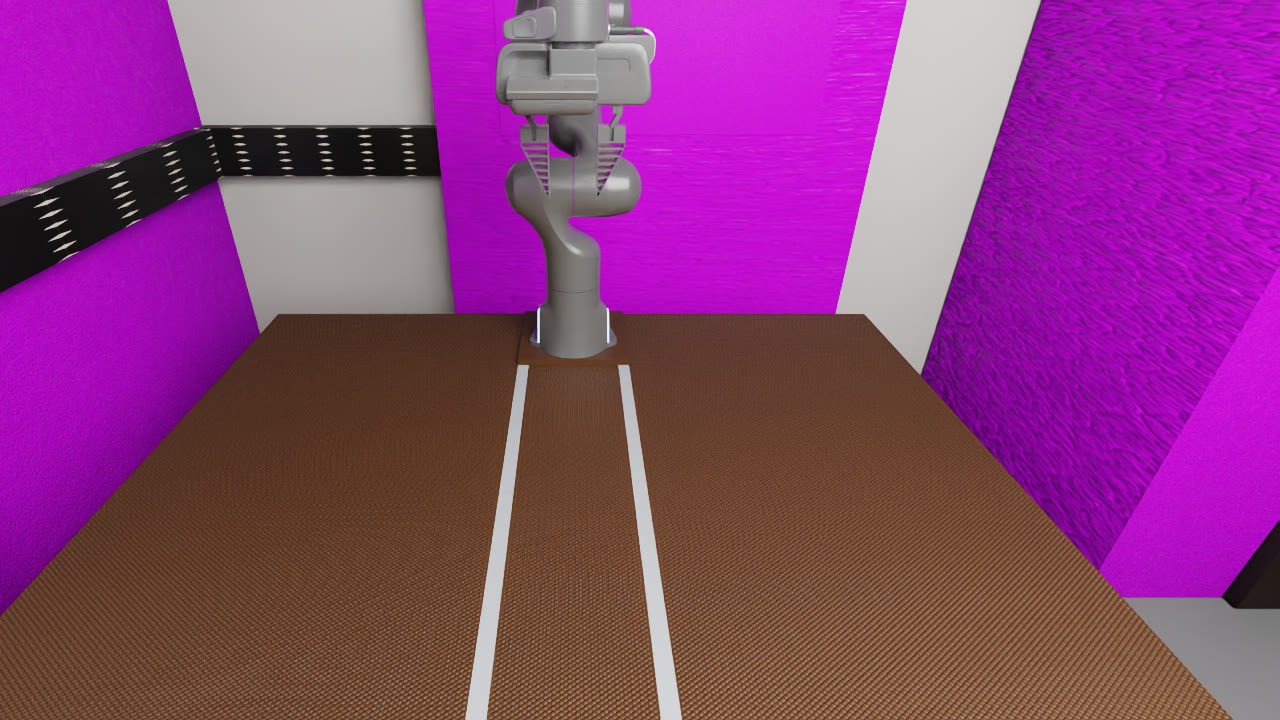} & \perturbationimg{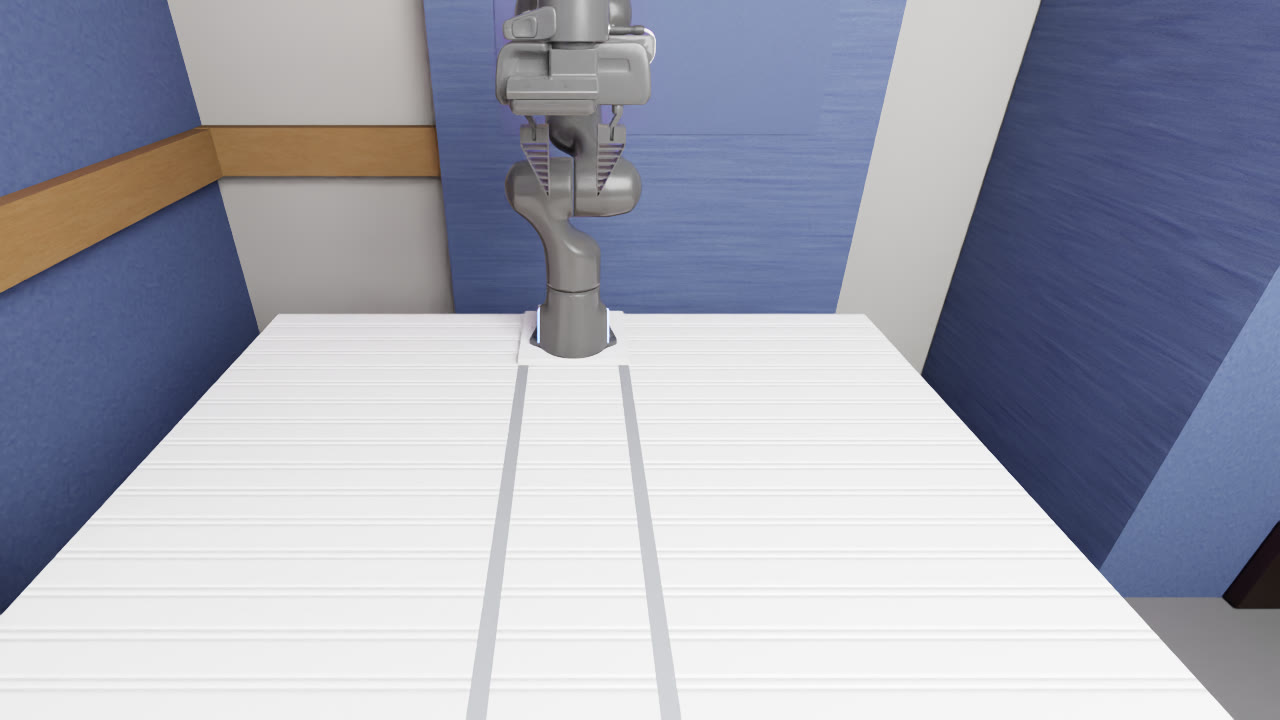} & \perturbationimg{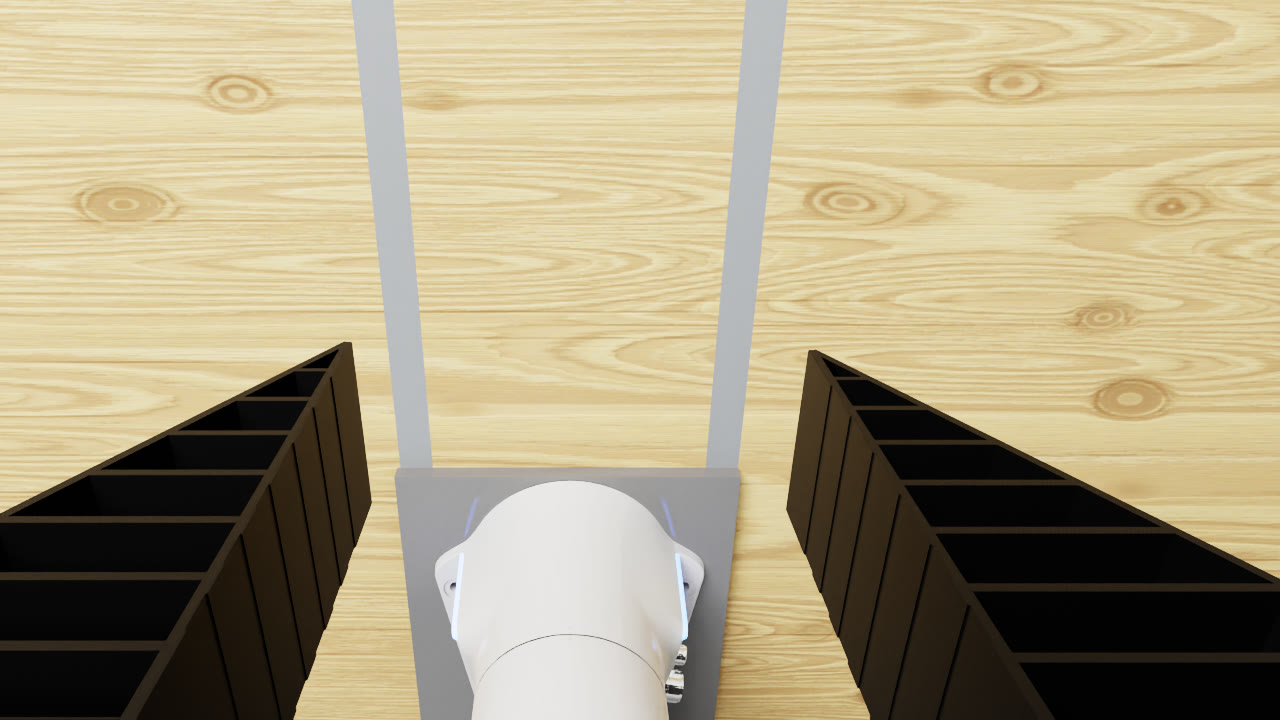} & \perturbationimg{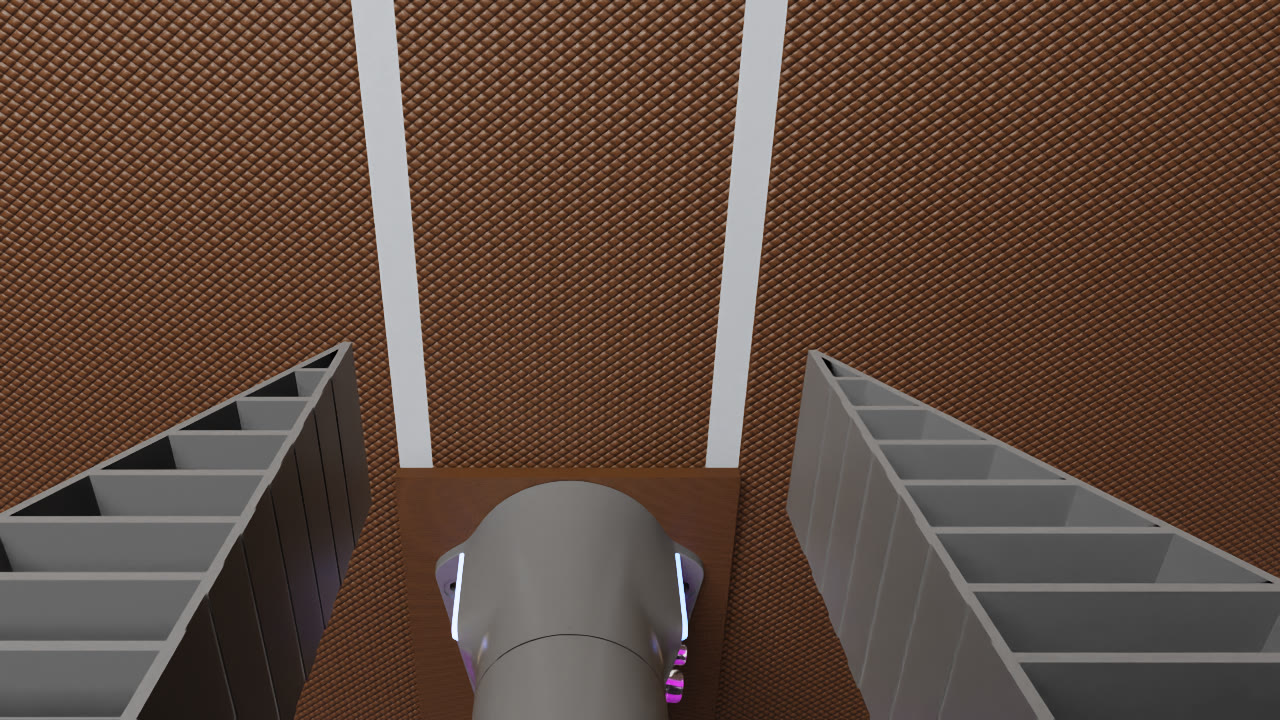} \\
\scriptsize (i) Texture, draw 1 & \scriptsize (j) Texture, draw 2 & \scriptsize (k) Nominal, wrist & \scriptsize (l) Texture draw 1, wrist \\
\end{tabular}
\caption{\textbf{Examples of visual perturbations.} These images
were rendered separately in the evaluation scene with the
perturbation settings of Table~\ref{tab:app_perturbations}, at one fixed
robot state and without the object and bowl (which are spawned at run time);
they are not frames recorded during the evaluation runs. (f) shows the
camera-pose center, about 15\,cm above the training view, without jitter;
(g, h) are two draws around it. The camera condition moves only the front
camera; the wrist camera is unchanged. In the texture condition the robot is
re-colored too (l); the bowl is never re-colored.}
\label{fig:app_perturbations}
\end{figure}

\clearpage

\section{Additional Experimental Results}
\label{app:results}

This section provides the complete experimental results corresponding to the analyses presented in the main paper. The tables report the full per-encoder and per-condition results for the evaluated visual representations and downstream policies, complementing the aggregated results and figures discussed in the main text. We include these detailed results to facilitate comparison across experimental conditions and improve transparency and reproducibility.

\begin{table*}[hbt!]
    \centering
    \caption{
    \textbf{Exp.~1: Frozen visual representations under controlled simulation shifts.}
    Grasp (G) and Place (P) are reported in \%, and
    StateNN--VisionNN Drift (D) in mm.
    Each cell aggregates $n=25$ rollouts (Dataset Init.: 25 dataset starts;
    Unseen Init.: 25 unseen start poses; other conditions: 5 starts $\times$ 5 runs;
    Table~\ref{tab:app_protocols}). Brackets under Grasp and Place are 95\% Wilson intervals for $n=25$.
They treat rollouts as independent and may be too narrow when five runs
share each start pose. The $\pm$ values for Drift are approximate 95\% half-widths.
We estimate them from the relative variability of the corresponding encoder
and condition in the 100-rollout Apple evaluation, scaled to each cell's
mean and $n=25$ with an adjustment for repeated starts. The Banana
estimates also use Apple variability.
Table~\ref{tab:app_rerun100} reports the directly measured bootstrap
intervals for Apple, and Table~\ref{tab:app_rerun_compare} compares the
two evaluations.}
    \label{tab:rq1}

    \setlength{\tabcolsep}{1.6pt}
    \renewcommand{\arraystretch}{1.12}

    \resizebox{\textwidth}{!}{%
    \begin{tabular}{cl*{6}{G}}
        \toprule

        &
        \textbf{Vision Encoder}
        & \multicolumn{3}{c}{\textbf{Dataset Init.}}
        & \multicolumn{3}{c}{\textbf{Unseen Init.}}
        & \multicolumn{3}{c}{\textbf{Light Int.}}
        & \multicolumn{3}{c}{\textbf{Light Color}}
        & \multicolumn{3}{c}{\textbf{Camera Pose}}
        & \multicolumn{3}{c}{\textbf{Texture}}
        \\

        &
        & \textbf{G} & \textbf{P} & \textbf{D}
        & \textbf{G} & \textbf{P} & \textbf{D}
        & \textbf{G} & \textbf{P} & \textbf{D}
        & \textbf{G} & \textbf{P} & \textbf{D}
        & \textbf{G} & \textbf{P} & \textbf{D}
        & \textbf{G} & \textbf{P} & \textbf{D}
        \\

        \midrule

        \rowcolor{gray!10} & \multicolumn{19}{l}{\color{gray}\textit{Off-the-shelf Vision Encoders}}\\
        \multirow{9}{*}{\rotatebox[origin=c]{90}{\textbf{Apple}}}
        & DINOv2
        & \makecell{76\\ {\tiny[57--89]}} & \makecell{48\\ {\tiny[30--67]}} & \makecell{40\\ {\tiny$\pm$13}}
        & \makecell{72\\ {\tiny[52--86]}} & \makecell{40\\ {\tiny[23--59]}} & \makecell{42\\ {\tiny$\pm$11}}
        & \makecell{64\\ {\tiny[45--80]}} & \makecell{40\\ {\tiny[23--59]}} & \makecell{67\\ {\tiny$\pm$30}}
        & \makecell{32\\ {\tiny[17--52]}} & \makecell{20\\ {\tiny[9--39]}} & \makecell{50\\ {\tiny$\pm$15}}
        & \makecell{48\\ {\tiny[30--67]}} & \makecell{36\\ {\tiny[20--55]}} & \makecell{91\\ {\tiny$\pm$27}}
        & \makecell{4\\ {\tiny[1--20]}} & \makecell{0\\ {\tiny[0--13]}} & \makecell{261\\ {\tiny$\pm$37}} \\

        & SigLIP
        & \makecell{72\\ {\tiny[52--86]}} & \makecell{56\\ {\tiny[37--73]}} & \makecell{80\\ {\tiny$\pm$31}}
        & \makecell{76\\ {\tiny[57--89]}} & \makecell{60\\ {\tiny[41--77]}} & \makecell{85\\ {\tiny$\pm$26}}
        & \makecell{64\\ {\tiny[45--80]}} & \makecell{44\\ {\tiny[27--63]}} & \makecell{94\\ {\tiny$\pm$45}}
        & \makecell{32\\ {\tiny[17--52]}} & \makecell{12\\ {\tiny[4--30]}} & \makecell{170\\ {\tiny$\pm$62}}
        & \makecell{32\\ {\tiny[17--52]}} & \makecell{16\\ {\tiny[6--35]}} & \makecell{163\\ {\tiny$\pm$62}}
        & \makecell{4\\ {\tiny[1--20]}} & \makecell{0\\ {\tiny[0--13]}} & \makecell{326\\ {\tiny$\pm$52}} \\

        & DINO-SigLIP
        & \makecell{92\\ {\tiny[75--98]}} & \makecell{72\\ {\tiny[52--86]}} & \makecell{28\\ {\tiny$\pm$11}}
        & \makecell{84\\ {\tiny[65--94]}} & \makecell{80\\ {\tiny[61--91]}} & \makecell{35\\ {\tiny$\pm$13}}
        & \makecell{84\\ {\tiny[65--94]}} & \makecell{52\\ {\tiny[33--70]}} & \makecell{39\\ {\tiny$\pm$15}}
        & \makecell{84\\ {\tiny[65--94]}} & \makecell{64\\ {\tiny[45--80]}} & \makecell{36\\ {\tiny$\pm$24}}
        & \makecell{92\\ {\tiny[75--98]}} & \makecell{88\\ {\tiny[70--96]}} & \makecell{38\\ {\tiny$\pm$24}}
        & \makecell{16\\ {\tiny[6--35]}} & \makecell{16\\ {\tiny[6--35]}} & \makecell{240\\ {\tiny$\pm$69}} \\

        \cmidrule(lr){2-20}
        \rowcolor{gray!10} & \multicolumn{19}{l}{\color{gray}\textit{Vision Encoders of VLMs}}\\

        & Prismatic
        & \makecell{76\\ {\tiny[57--89]}} & \makecell{56\\ {\tiny[37--73]}} & \makecell{29\\ {\tiny$\pm$11}}
        & \makecell{84\\ {\tiny[65--94]}} & \makecell{64\\ {\tiny[45--80]}} & \makecell{53\\ {\tiny$\pm$20}}
        & \makecell{72\\ {\tiny[52--86]}} & \makecell{64\\ {\tiny[45--80]}} & \makecell{37\\ {\tiny$\pm$14}}
        & \makecell{76\\ {\tiny[57--89]}} & \makecell{52\\ {\tiny[33--70]}} & \makecell{53\\ {\tiny$\pm$35}}
        & \makecell{92\\ {\tiny[75--98]}} & \makecell{80\\ {\tiny[61--91]}} & \makecell{42\\ {\tiny$\pm$27}}
        & \makecell{12\\ {\tiny[4--30]}} & \makecell{4\\ {\tiny[1--20]}} & \makecell{229\\ {\tiny$\pm$66}} \\

        & PaliGemma
        & \makecell{96\\ {\tiny[80--99]}} & \makecell{56\\ {\tiny[37--73]}} & \makecell{29\\ {\tiny$\pm$11}}
        & \makecell{84\\ {\tiny[65--94]}} & \makecell{32\\ {\tiny[17--52]}} & \makecell{48\\ {\tiny$\pm$14}}
        & \makecell{40\\ {\tiny[23--59]}} & \makecell{24\\ {\tiny[11--43]}} & \makecell{111\\ {\tiny$\pm$26}}
        & \makecell{92\\ {\tiny[75--98]}} & \makecell{64\\ {\tiny[45--80]}} & \makecell{73\\ {\tiny$\pm$57}}
        & \makecell{52\\ {\tiny[33--70]}} & \makecell{24\\ {\tiny[11--43]}} & \makecell{107\\ {\tiny$\pm$39}}
        & \makecell{20\\ {\tiny[9--39]}} & \makecell{8\\ {\tiny[2--25]}} & \makecell{257\\ {\tiny$\pm$45}} \\

        \cmidrule(lr){2-20}
        \rowcolor{gray!10} & \multicolumn{19}{l}{\color{gray}\textit{Vision Encoders of VLAs}}\\
        & OpenVLA
        & \makecell{84\\ {\tiny[65--94]}} & \makecell{40\\ {\tiny[23--59]}} & \makecell{143\\ {\tiny$\pm$38}}
        & \makecell{60\\ {\tiny[41--77]}} & \makecell{28\\ {\tiny[14--48]}} & \makecell{115\\ {\tiny$\pm$45}}
        & \makecell{52\\ {\tiny[33--70]}} & \makecell{32\\ {\tiny[17--52]}} & \makecell{115\\ {\tiny$\pm$61}}
        & \makecell{80\\ {\tiny[61--91]}} & \makecell{44\\ {\tiny[27--63]}} & \makecell{134\\ {\tiny$\pm$47}}
        & \makecell{72\\ {\tiny[52--86]}} & \makecell{52\\ {\tiny[33--70]}} & \makecell{114\\ {\tiny$\pm$55}}
        & \makecell{20\\ {\tiny[9--39]}} & \makecell{8\\ {\tiny[2--25]}} & \makecell{213\\ {\tiny$\pm$108}} \\

        & $\pi_{0.5}$
        & \makecell{96\\ {\tiny[80--99]}} & \makecell{72\\ {\tiny[52--86]}} & \makecell{56\\ {\tiny$\pm$15}}
        & \makecell{96\\ {\tiny[80--99]}} & \makecell{88\\ {\tiny[70--96]}} & \makecell{46\\ {\tiny$\pm$16}}
        & \makecell{88\\ {\tiny[70--96]}} & \makecell{64\\ {\tiny[45--80]}} & \makecell{64\\ {\tiny$\pm$20}}
        & \makecell{100\\ {\tiny[87--100]}} & \makecell{96\\ {\tiny[80--99]}} & \makecell{40\\ {\tiny$\pm$12}}
        & \makecell{100\\ {\tiny[87--100]}} & \makecell{44\\ {\tiny[27--63]}} & \makecell{137\\ {\tiny$\pm$31}}
        & \makecell{24\\ {\tiny[11--43]}} & \makecell{20\\ {\tiny[9--39]}} & \makecell{250\\ {\tiny$\pm$66}} \\

        & X-VLA
        & \makecell{100\\ {\tiny[87--100]}} & \makecell{92\\ {\tiny[75--98]}} & \makecell{28\\ {\tiny$\pm$13}}
        & \makecell{76\\ {\tiny[57--89]}} & \makecell{72\\ {\tiny[52--86]}} & \makecell{77\\ {\tiny$\pm$32}}
        & \makecell{100\\ {\tiny[87--100]}} & \makecell{88\\ {\tiny[70--96]}} & \makecell{28\\ {\tiny$\pm$10}}
        & \makecell{100\\ {\tiny[87--100]}} & \makecell{88\\ {\tiny[70--96]}} & \makecell{26\\ {\tiny$\pm$12}}
        & \makecell{88\\ {\tiny[70--96]}} & \makecell{56\\ {\tiny[37--73]}} & \makecell{56\\ {\tiny$\pm$20}}
        & \makecell{68\\ {\tiny[48--83]}} & \makecell{12\\ {\tiny[4--30]}} & \makecell{77\\ {\tiny$\pm$26}} \\

        & Gr00t
        & \makecell{88\\ {\tiny[70--96]}} & \makecell{68\\ {\tiny[48--83]}} & \makecell{54\\ {\tiny$\pm$17}}
        & \makecell{64\\ {\tiny[45--80]}} & \makecell{48\\ {\tiny[30--67]}} & \makecell{108\\ {\tiny$\pm$29}}
        & \makecell{40\\ {\tiny[23--59]}} & \makecell{28\\ {\tiny[14--48]}} & \makecell{187\\ {\tiny$\pm$56}}
        & \makecell{16\\ {\tiny[6--35]}} & \makecell{12\\ {\tiny[4--30]}} & \makecell{241\\ {\tiny$\pm$60}}
        & \makecell{20\\ {\tiny[9--39]}} & \makecell{12\\ {\tiny[4--30]}} & \makecell{256\\ {\tiny$\pm$68}}
        & \makecell{8\\ {\tiny[2--25]}} & \makecell{4\\ {\tiny[1--20]}} & \makecell{322\\ {\tiny$\pm$100}} \\

        \midrule
        \midrule

        \rowcolor{gray!10} & \multicolumn{19}{l}{\color{gray}\textit{Off-the-shelf Vision Encoders}}\\
        \multirow{9}{*}{\rotatebox[origin=c]{90}{\textbf{Banana}}}
        & DINOv2
        & \makecell{72\\ {\tiny[52--86]}} & \makecell{40\\ {\tiny[23--59]}} & \makecell{143\\ {\tiny$\pm$48}}
        & \makecell{84\\ {\tiny[65--94]}} & \makecell{24\\ {\tiny[11--43]}} & \makecell{158\\ {\tiny$\pm$42}}
        & \makecell{88\\ {\tiny[70--96]}} & \makecell{60\\ {\tiny[41--77]}} & \makecell{116\\ {\tiny$\pm$51}}
        & \makecell{88\\ {\tiny[70--96]}} & \makecell{52\\ {\tiny[33--70]}} & \makecell{112\\ {\tiny$\pm$34}}
        & \makecell{28\\ {\tiny[14--48]}} & \makecell{20\\ {\tiny[9--39]}} & \makecell{241\\ {\tiny$\pm$71}}
        & \makecell{8\\ {\tiny[2--25]}} & \makecell{8\\ {\tiny[2--25]}} & \makecell{306\\ {\tiny$\pm$44}} \\

        & SigLIP
        & \makecell{76\\ {\tiny[57--89]}} & \makecell{36\\ {\tiny[20--55]}} & \makecell{145\\ {\tiny$\pm$57}}
        & \makecell{88\\ {\tiny[70--96]}} & \makecell{24\\ {\tiny[11--43]}} & \makecell{133\\ {\tiny$\pm$41}}
        & \makecell{80\\ {\tiny[61--91]}} & \makecell{12\\ {\tiny[4--30]}} & \makecell{180\\ {\tiny$\pm$86}}
        & \makecell{56\\ {\tiny[37--73]}} & \makecell{20\\ {\tiny[9--39]}} & \makecell{260\\ {\tiny$\pm$95}}
        & \makecell{56\\ {\tiny[37--73]}} & \makecell{16\\ {\tiny[6--35]}} & \makecell{177\\ {\tiny$\pm$68}}
        & \makecell{8\\ {\tiny[2--25]}} & \makecell{0\\ {\tiny[0--13]}} & \makecell{328\\ {\tiny$\pm$52}} \\

        & DINO-SigLIP
        & \makecell{84\\ {\tiny[65--94]}} & \makecell{16\\ {\tiny[6--35]}} & \makecell{99\\ {\tiny$\pm$39}}
        & \makecell{96\\ {\tiny[80--99]}} & \makecell{16\\ {\tiny[6--35]}} & \makecell{80\\ {\tiny$\pm$31}}
        & \makecell{76\\ {\tiny[57--89]}} & \makecell{12\\ {\tiny[4--30]}} & \makecell{150\\ {\tiny$\pm$58}}
        & \makecell{92\\ {\tiny[75--98]}} & \makecell{68\\ {\tiny[48--83]}} & \makecell{53\\ {\tiny$\pm$35}}
        & \makecell{84\\ {\tiny[65--94]}} & \makecell{52\\ {\tiny[33--70]}} & \makecell{94\\ {\tiny$\pm$60}}
        & \makecell{32\\ {\tiny[17--52]}} & \makecell{8\\ {\tiny[2--25]}} & \makecell{187\\ {\tiny$\pm$54}} \\

        \cmidrule(lr){2-20}
        \rowcolor{gray!10} & \multicolumn{19}{l}{\color{gray}\textit{Vision Encoders of VLMs}}\\

        & Prismatic
        & \makecell{24\\ {\tiny[11--43]}} & \makecell{20\\ {\tiny[9--39]}} & \makecell{210\\ {\tiny$\pm$83}}
        & \makecell{24\\ {\tiny[11--43]}} & \makecell{8\\ {\tiny[2--25]}} & \makecell{233\\ {\tiny$\pm$90}}
        & \makecell{16\\ {\tiny[6--35]}} & \makecell{0\\ {\tiny[0--13]}} & \makecell{249\\ {\tiny$\pm$96}}
        & \makecell{12\\ {\tiny[4--30]}} & \makecell{4\\ {\tiny[1--20]}} & \makecell{184\\ {\tiny$\pm$121}}
        & \makecell{12\\ {\tiny[4--30]}} & \makecell{4\\ {\tiny[1--20]}} & \makecell{224\\ {\tiny$\pm$143}}
        & \makecell{20\\ {\tiny[9--39]}} & \makecell{4\\ {\tiny[1--20]}} & \makecell{206\\ {\tiny$\pm$59}} \\

        & PaliGemma
        & \makecell{92\\ {\tiny[75--98]}} & \makecell{28\\ {\tiny[14--48]}} & \makecell{107\\ {\tiny$\pm$39}}
        & \makecell{84\\ {\tiny[65--94]}} & \makecell{48\\ {\tiny[30--67]}} & \makecell{122\\ {\tiny$\pm$34}}
        & \makecell{64\\ {\tiny[45--80]}} & \makecell{48\\ {\tiny[30--67]}} & \makecell{167\\ {\tiny$\pm$39}}
        & \makecell{80\\ {\tiny[61--91]}} & \makecell{48\\ {\tiny[30--67]}} & \makecell{123\\ {\tiny$\pm$96}}
        & \makecell{84\\ {\tiny[65--94]}} & \makecell{36\\ {\tiny[20--55]}} & \makecell{110\\ {\tiny$\pm$40}}
        & \makecell{32\\ {\tiny[17--52]}} & \makecell{16\\ {\tiny[6--35]}} & \makecell{259\\ {\tiny$\pm$46}} \\

        \cmidrule(lr){2-20}
        \rowcolor{gray!10} & \multicolumn{19}{l}{\color{gray}\textit{Vision Encoders of VLAs}}\\
        & OpenVLA
        & \makecell{48\\ {\tiny[30--67]}} & \makecell{16\\ {\tiny[6--35]}} & \makecell{67\\ {\tiny$\pm$18}}
        & \makecell{88\\ {\tiny[70--96]}} & \makecell{28\\ {\tiny[14--48]}} & \makecell{61\\ {\tiny$\pm$24}}
        & \makecell{76\\ {\tiny[57--89]}} & \makecell{4\\ {\tiny[1--20]}} & \makecell{76\\ {\tiny$\pm$41}}
        & \makecell{48\\ {\tiny[30--67]}} & \makecell{12\\ {\tiny[4--30]}} & \makecell{150\\ {\tiny$\pm$52}}
        & \makecell{60\\ {\tiny[41--77]}} & \makecell{16\\ {\tiny[6--35]}} & \makecell{151\\ {\tiny$\pm$73}}
        & \makecell{40\\ {\tiny[23--59]}} & \makecell{12\\ {\tiny[4--30]}} & \makecell{183\\ {\tiny$\pm$93}} \\

        & $\pi_{0.5}$
        & \makecell{96\\ {\tiny[80--99]}} & \makecell{84\\ {\tiny[65--94]}} & \makecell{55\\ {\tiny$\pm$15}}
        & \makecell{100\\ {\tiny[87--100]}} & \makecell{92\\ {\tiny[75--98]}} & \makecell{49\\ {\tiny$\pm$17}}
        & \makecell{88\\ {\tiny[70--96]}} & \makecell{76\\ {\tiny[57--89]}} & \makecell{108\\ {\tiny$\pm$34}}
        & \makecell{84\\ {\tiny[65--94]}} & \makecell{76\\ {\tiny[57--89]}} & \makecell{112\\ {\tiny$\pm$34}}
        & \makecell{92\\ {\tiny[75--98]}} & \makecell{56\\ {\tiny[37--73]}} & \makecell{132\\ {\tiny$\pm$30}}
        & \makecell{16\\ {\tiny[6--35]}} & \makecell{0\\ {\tiny[0--13]}} & \makecell{298\\ {\tiny$\pm$78}} \\

        & X-VLA
        & \makecell{88\\ {\tiny[70--96]}} & \makecell{88\\ {\tiny[70--96]}} & \makecell{64\\ {\tiny$\pm$30}}
        & \makecell{80\\ {\tiny[61--91]}} & \makecell{80\\ {\tiny[61--91]}} & \makecell{96\\ {\tiny$\pm$40}}
        & \makecell{92\\ {\tiny[75--98]}} & \makecell{88\\ {\tiny[70--96]}} & \makecell{62\\ {\tiny$\pm$23}}
        & \makecell{84\\ {\tiny[65--94]}} & \makecell{84\\ {\tiny[65--94]}} & \makecell{82\\ {\tiny$\pm$37}}
        & \makecell{68\\ {\tiny[48--83]}} & \makecell{48\\ {\tiny[30--67]}} & \makecell{127\\ {\tiny$\pm$44}}
        & \makecell{88\\ {\tiny[70--96]}} & \makecell{48\\ {\tiny[30--67]}} & \makecell{112\\ {\tiny$\pm$38}} \\

        & Gr00t
        & \makecell{72\\ {\tiny[52--86]}} & \makecell{68\\ {\tiny[48--83]}} & \makecell{111\\ {\tiny$\pm$35}}
        & \makecell{76\\ {\tiny[57--89]}} & \makecell{68\\ {\tiny[48--83]}} & \makecell{129\\ {\tiny$\pm$34}}
        & \makecell{36\\ {\tiny[20--55]}} & \makecell{32\\ {\tiny[17--52]}} & \makecell{233\\ {\tiny$\pm$70}}
        & \makecell{24\\ {\tiny[11--43]}} & \makecell{20\\ {\tiny[9--39]}} & \makecell{235\\ {\tiny$\pm$58}}
        & \makecell{28\\ {\tiny[14--48]}} & \makecell{16\\ {\tiny[6--35]}} & \makecell{246\\ {\tiny$\pm$66}}
        & \makecell{16\\ {\tiny[6--35]}} & \makecell{4\\ {\tiny[1--20]}} & \makecell{258\\ {\tiny$\pm$80}} \\
        \bottomrule
    \end{tabular}%
}
\end{table*}

\begin{table*}[t]
    \centering
    \caption{
    \textbf{Exp.~2: From frozen visual representations to downstream
    action prediction.}
    Apple results. The visual encoder is frozen within each comparison.
    Grasp (G) and Place (P) are reported in \%.
    NN denotes nearest-neighbor retrieval, Linear denotes a linear
    action probe, MLP denotes a nonlinear action predictor, and
    VLA denotes the corresponding full vision-language-action model.
    ``N/A'' indicates
    that no corresponding full VLA is included in the comparison.
    Every cell aggregates $n=25$ rollouts (Dataset Init.: 25 dataset starts;
    Unseen Init.: 25 unseen start poses; other conditions: 5 starts $\times$ 5 runs;
    Table~\ref{tab:app_protocols}). Brackets under the cells are 95\% Wilson
    intervals at $n=25$; they treat the outcomes as independent and are likely too
    narrow for the 5-run conditions (the 100-rollout evaluation of the NN rows
    is in Table~\ref{tab:app_rerun100}). The full VLAs use their own action code.
    }
    \label{tab:rq2_policy}

    \setlength{\tabcolsep}{2.2pt}
    \renewcommand{\arraystretch}{0.68}%
    \setcellgapes{0pt}

    \resizebox{0.74\textwidth}{!}{
    \begin{tabular}{ll*{6}{cc}}

        \toprule

        \textbf{Vision Encoder}
        & \textbf{Policy}
        & \multicolumn{2}{c}{\textbf{Dataset Init.}}
        & \multicolumn{2}{c}{\textbf{Unseen Init.}}
        & \multicolumn{2}{c}{\textbf{Light Int.}}
        & \multicolumn{2}{c}{\textbf{Light Color}}
        & \multicolumn{2}{c}{\textbf{Camera Pose}}
        & \multicolumn{2}{c}{\textbf{Texture}}
        \\

        \cmidrule(lr){3-4}
        \cmidrule(lr){5-6}
        \cmidrule(lr){7-8}
        \cmidrule(lr){9-10}
        \cmidrule(lr){11-12}
        \cmidrule(lr){13-14}

        &
        & \textbf{G} & \textbf{P}
        & \textbf{G} & \textbf{P}
        & \textbf{G} & \textbf{P}
        & \textbf{G} & \textbf{P}
        & \textbf{G} & \textbf{P}
        & \textbf{G} & \textbf{P}
        \\

        \midrule

        \multirow{4}{*}{DINOv2}
        & NN
        & \makecell{76\\ {\tiny[57--89]}} & \makecell{48\\ {\tiny[30--67]}}
        & \makecell{72\\ {\tiny[52--86]}} & \makecell{40\\ {\tiny[23--59]}}
        & \makecell{64\\ {\tiny[45--80]}} & \makecell{40\\ {\tiny[23--59]}}
        & \makecell{32\\ {\tiny[17--52]}} & \makecell{20\\ {\tiny[9--39]}}
        & \makecell{48\\ {\tiny[30--67]}} & \makecell{36\\ {\tiny[20--55]}}
        & \makecell{4\\ {\tiny[1--20]}} & \makecell{0\\ {\tiny[0--13]}} \\

        & Linear
        & \makecell{84\\ {\tiny[65--94]}} & \makecell{0\\ {\tiny[0--13]}}
        & \makecell{88\\ {\tiny[70--96]}} & \makecell{16\\ {\tiny[6--35]}}
        & \makecell{28\\ {\tiny[14--48]}} & \makecell{0\\ {\tiny[0--13]}}
        & \makecell{28\\ {\tiny[14--48]}} & \makecell{0\\ {\tiny[0--13]}}
        & \makecell{24\\ {\tiny[11--43]}} & \makecell{0\\ {\tiny[0--13]}}
        & \makecell{0\\ {\tiny[0--13]}} & \makecell{0\\ {\tiny[0--13]}} \\

        & MLP
        & \makecell{84\\ {\tiny[65--94]}} & \makecell{76\\ {\tiny[57--89]}}
        & \makecell{96\\ {\tiny[80--99]}} & \makecell{88\\ {\tiny[70--96]}}
        & \makecell{48\\ {\tiny[30--67]}} & \makecell{44\\ {\tiny[27--63]}}
        & \makecell{40\\ {\tiny[23--59]}} & \makecell{40\\ {\tiny[23--59]}}
        & \makecell{12\\ {\tiny[4--30]}} & \makecell{4\\ {\tiny[1--20]}}
        & \makecell{4\\ {\tiny[1--20]}} & \makecell{0\\ {\tiny[0--13]}} \\

        \midrule

        \multirow{4}{*}{SigLIP}
        & NN
        & \makecell{72\\ {\tiny[52--86]}} & \makecell{56\\ {\tiny[37--73]}}
        & \makecell{76\\ {\tiny[57--89]}} & \makecell{60\\ {\tiny[41--77]}}
        & \makecell{64\\ {\tiny[45--80]}} & \makecell{44\\ {\tiny[27--63]}}
        & \makecell{32\\ {\tiny[17--52]}} & \makecell{12\\ {\tiny[4--30]}}
        & \makecell{32\\ {\tiny[17--52]}} & \makecell{16\\ {\tiny[6--35]}}
        & \makecell{4\\ {\tiny[1--20]}} & \makecell{0\\ {\tiny[0--13]}} \\

        & Linear
        & \makecell{28\\ {\tiny[14--48]}} & \makecell{0\\ {\tiny[0--13]}}
        & \makecell{44\\ {\tiny[27--63]}} & \makecell{4\\ {\tiny[1--20]}}
        & \makecell{4\\ {\tiny[1--20]}} & \makecell{0\\ {\tiny[0--13]}}
        & \makecell{0\\ {\tiny[0--13]}} & \makecell{0\\ {\tiny[0--13]}}
        & \makecell{0\\ {\tiny[0--13]}} & \makecell{0\\ {\tiny[0--13]}}
        & \makecell{0\\ {\tiny[0--13]}} & \makecell{0\\ {\tiny[0--13]}} \\

        & MLP
        & \makecell{88\\ {\tiny[70--96]}} & \makecell{76\\ {\tiny[57--89]}}
        & \makecell{80\\ {\tiny[61--91]}} & \makecell{60\\ {\tiny[41--77]}}
        & \makecell{32\\ {\tiny[17--52]}} & \makecell{24\\ {\tiny[11--43]}}
        & \makecell{4\\ {\tiny[1--20]}} & \makecell{0\\ {\tiny[0--13]}}
        & \makecell{24\\ {\tiny[11--43]}} & \makecell{0\\ {\tiny[0--13]}}
        & \makecell{0\\ {\tiny[0--13]}} & \makecell{0\\ {\tiny[0--13]}} \\

        \midrule

        \multirow{4}{*}{DINO-SigLIP}
        & NN
        & \makecell{92\\ {\tiny[75--98]}} & \makecell{72\\ {\tiny[52--86]}}
        & \makecell{84\\ {\tiny[65--94]}} & \makecell{80\\ {\tiny[61--91]}}
        & \makecell{84\\ {\tiny[65--94]}} & \makecell{52\\ {\tiny[33--70]}}
        & \makecell{84\\ {\tiny[65--94]}} & \makecell{64\\ {\tiny[45--80]}}
        & \makecell{92\\ {\tiny[75--98]}} & \makecell{88\\ {\tiny[70--96]}}
        & \makecell{16\\ {\tiny[6--35]}} & \makecell{16\\ {\tiny[6--35]}} \\

        & Linear
        & \makecell{32\\ {\tiny[17--52]}} & \makecell{0\\ {\tiny[0--13]}}
        & \makecell{28\\ {\tiny[14--48]}} & \makecell{0\\ {\tiny[0--13]}}
        & \makecell{16\\ {\tiny[6--35]}} & \makecell{0\\ {\tiny[0--13]}}
        & \makecell{0\\ {\tiny[0--13]}} & \makecell{0\\ {\tiny[0--13]}}
        & \makecell{0\\ {\tiny[0--13]}} & \makecell{0\\ {\tiny[0--13]}}
        & \makecell{0\\ {\tiny[0--13]}} & \makecell{0\\ {\tiny[0--13]}} \\

        & MLP
        & \makecell{72\\ {\tiny[52--86]}} & \makecell{64\\ {\tiny[45--80]}}
        & \makecell{96\\ {\tiny[80--99]}} & \makecell{72\\ {\tiny[52--86]}}
        & \makecell{40\\ {\tiny[23--59]}} & \makecell{12\\ {\tiny[4--30]}}
        & \makecell{48\\ {\tiny[30--67]}} & \makecell{36\\ {\tiny[20--55]}}
        & \makecell{4\\ {\tiny[1--20]}} & \makecell{0\\ {\tiny[0--13]}}
        & \makecell{0\\ {\tiny[0--13]}} & \makecell{0\\ {\tiny[0--13]}} \\

        \midrule

        \multirow{4}{*}{Prismatic}
        & NN
        & \makecell{76\\ {\tiny[57--89]}} & \makecell{56\\ {\tiny[37--73]}}
        & \makecell{84\\ {\tiny[65--94]}} & \makecell{64\\ {\tiny[45--80]}}
        & \makecell{72\\ {\tiny[52--86]}} & \makecell{64\\ {\tiny[45--80]}}
        & \makecell{76\\ {\tiny[57--89]}} & \makecell{52\\ {\tiny[33--70]}}
        & \makecell{92\\ {\tiny[75--98]}} & \makecell{80\\ {\tiny[61--91]}}
        & \makecell{12\\ {\tiny[4--30]}} & \makecell{4\\ {\tiny[1--20]}} \\

        & Linear
        & \makecell{24\\ {\tiny[11--43]}} & \makecell{4\\ {\tiny[1--20]}}
        & \makecell{20\\ {\tiny[9--39]}} & \makecell{0\\ {\tiny[0--13]}}
        & \makecell{4\\ {\tiny[1--20]}} & \makecell{0\\ {\tiny[0--13]}}
        & \makecell{0\\ {\tiny[0--13]}} & \makecell{0\\ {\tiny[0--13]}}
        & \makecell{0\\ {\tiny[0--13]}} & \makecell{0\\ {\tiny[0--13]}}
        & \makecell{0\\ {\tiny[0--13]}} & \makecell{0\\ {\tiny[0--13]}} \\

        & MLP
        & \makecell{88\\ {\tiny[70--96]}} & \makecell{60\\ {\tiny[41--77]}}
        & \makecell{84\\ {\tiny[65--94]}} & \makecell{20\\ {\tiny[9--39]}}
        & \makecell{40\\ {\tiny[23--59]}} & \makecell{8\\ {\tiny[2--25]}}
        & \makecell{64\\ {\tiny[45--80]}} & \makecell{40\\ {\tiny[23--59]}}
        & \makecell{12\\ {\tiny[4--30]}} & \makecell{8\\ {\tiny[2--25]}}
        & \makecell{0\\ {\tiny[0--13]}} & \makecell{0\\ {\tiny[0--13]}} \\

        \midrule

        \multirow{4}{*}{PaliGemma}
        & NN
        & \makecell{96\\ {\tiny[80--99]}} & \makecell{56\\ {\tiny[37--73]}}
        & \makecell{84\\ {\tiny[65--94]}} & \makecell{32\\ {\tiny[17--52]}}
        & \makecell{40\\ {\tiny[23--59]}} & \makecell{24\\ {\tiny[11--43]}}
        & \makecell{92\\ {\tiny[75--98]}} & \makecell{64\\ {\tiny[45--80]}}
        & \makecell{52\\ {\tiny[33--70]}} & \makecell{24\\ {\tiny[11--43]}}
        & \makecell{20\\ {\tiny[9--39]}} & \makecell{8\\ {\tiny[2--25]}} \\

        & Linear
        & \makecell{24\\ {\tiny[11--43]}} & \makecell{0\\ {\tiny[0--13]}}
        & \makecell{40\\ {\tiny[23--59]}} & \makecell{0\\ {\tiny[0--13]}}
        & \makecell{0\\ {\tiny[0--13]}} & \makecell{0\\ {\tiny[0--13]}}
        & \makecell{0\\ {\tiny[0--13]}} & \makecell{0\\ {\tiny[0--13]}}
        & \makecell{20\\ {\tiny[9--39]}} & \makecell{0\\ {\tiny[0--13]}}
        & \makecell{4\\ {\tiny[1--20]}} & \makecell{0\\ {\tiny[0--13]}} \\

        & MLP
        & \makecell{100\\ {\tiny[87--100]}} & \makecell{84\\ {\tiny[65--94]}}
        & \makecell{100\\ {\tiny[87--100]}} & \makecell{96\\ {\tiny[80--99]}}
        & \makecell{32\\ {\tiny[17--52]}} & \makecell{32\\ {\tiny[17--52]}}
        & \makecell{8\\ {\tiny[2--25]}} & \makecell{4\\ {\tiny[1--20]}}
        & \makecell{32\\ {\tiny[17--52]}} & \makecell{16\\ {\tiny[6--35]}}
        & \makecell{0\\ {\tiny[0--13]}} & \makecell{0\\ {\tiny[0--13]}} \\

        \midrule

        \multirow{4}{*}{OpenVLA}
        & NN
        & \makecell{84\\ {\tiny[65--94]}} & \makecell{40\\ {\tiny[23--59]}}
        & \makecell{60\\ {\tiny[41--77]}} & \makecell{28\\ {\tiny[14--48]}}
        & \makecell{52\\ {\tiny[33--70]}} & \makecell{32\\ {\tiny[17--52]}}
        & \makecell{80\\ {\tiny[61--91]}} & \makecell{44\\ {\tiny[27--63]}}
        & \makecell{72\\ {\tiny[52--86]}} & \makecell{52\\ {\tiny[33--70]}}
        & \makecell{20\\ {\tiny[9--39]}} & \makecell{8\\ {\tiny[2--25]}} \\

        & Linear
        & \makecell{48\\ {\tiny[30--67]}} & \makecell{4\\ {\tiny[1--20]}}
        & \makecell{60\\ {\tiny[41--77]}} & \makecell{16\\ {\tiny[6--35]}}
        & \makecell{12\\ {\tiny[4--30]}} & \makecell{4\\ {\tiny[1--20]}}
        & \makecell{0\\ {\tiny[0--13]}} & \makecell{0\\ {\tiny[0--13]}}
        & \makecell{16\\ {\tiny[6--35]}} & \makecell{0\\ {\tiny[0--13]}}
        & \makecell{0\\ {\tiny[0--13]}} & \makecell{0\\ {\tiny[0--13]}} \\

        & MLP
        & \makecell{80\\ {\tiny[61--91]}} & \makecell{80\\ {\tiny[61--91]}}
        & \makecell{68\\ {\tiny[48--83]}} & \makecell{60\\ {\tiny[41--77]}}
        & \makecell{48\\ {\tiny[30--67]}} & \makecell{32\\ {\tiny[17--52]}}
        & \makecell{40\\ {\tiny[23--59]}} & \makecell{28\\ {\tiny[14--48]}}
        & \makecell{48\\ {\tiny[30--67]}} & \makecell{28\\ {\tiny[14--48]}}
        & \makecell{0\\ {\tiny[0--13]}} & \makecell{0\\ {\tiny[0--13]}} \\

        & VLA
        & \makecell{100\\ {\tiny[87--100]}} & \makecell{100\\ {\tiny[87--100]}}
        & \makecell{88\\ {\tiny[70--96]}} & \makecell{88\\ {\tiny[70--96]}}
        & \makecell{76\\ {\tiny[57--89]}} & \makecell{68\\ {\tiny[48--83]}}
        & \makecell{92\\ {\tiny[75--98]}} & \makecell{88\\ {\tiny[70--96]}}
        & \makecell{68\\ {\tiny[48--83]}} & \makecell{64\\ {\tiny[45--80]}}
        & \makecell{0\\ {\tiny[0--13]}} & \makecell{0\\ {\tiny[0--13]}} \\

        \midrule

        \multirow{4}{*}{$\pi_{0.5}$}
        & NN
        & \makecell{96\\ {\tiny[80--99]}} & \makecell{72\\ {\tiny[52--86]}}
        & \makecell{96\\ {\tiny[80--99]}} & \makecell{88\\ {\tiny[70--96]}}
        & \makecell{88\\ {\tiny[70--96]}} & \makecell{64\\ {\tiny[45--80]}}
        & \makecell{100\\ {\tiny[87--100]}} & \makecell{96\\ {\tiny[80--99]}}
        & \makecell{100\\ {\tiny[87--100]}} & \makecell{44\\ {\tiny[27--63]}}
        & \makecell{24\\ {\tiny[11--43]}} & \makecell{20\\ {\tiny[9--39]}} \\

        & Linear
        & \makecell{16\\ {\tiny[6--35]}} & \makecell{0\\ {\tiny[0--13]}}
        & \makecell{20\\ {\tiny[9--39]}} & \makecell{0\\ {\tiny[0--13]}}
        & \makecell{4\\ {\tiny[1--20]}} & \makecell{0\\ {\tiny[0--13]}}
        & \makecell{0\\ {\tiny[0--13]}} & \makecell{0\\ {\tiny[0--13]}}
        & \makecell{4\\ {\tiny[1--20]}} & \makecell{0\\ {\tiny[0--13]}}
        & \makecell{8\\ {\tiny[2--25]}} & \makecell{0\\ {\tiny[0--13]}} \\

        & MLP
        & \makecell{100\\ {\tiny[87--100]}} & \makecell{100\\ {\tiny[87--100]}}
        & \makecell{100\\ {\tiny[87--100]}} & \makecell{96\\ {\tiny[80--99]}}
        & \makecell{72\\ {\tiny[52--86]}} & \makecell{56\\ {\tiny[37--73]}}
        & \makecell{28\\ {\tiny[14--48]}} & \makecell{12\\ {\tiny[4--30]}}
        & \makecell{24\\ {\tiny[11--43]}} & \makecell{20\\ {\tiny[9--39]}}
        & \makecell{0\\ {\tiny[0--13]}} & \makecell{0\\ {\tiny[0--13]}} \\

        & VLA
        & \makecell{80\\ {\tiny[61--91]}} & \makecell{76\\ {\tiny[57--89]}}
        & \makecell{44\\ {\tiny[27--63]}} & \makecell{36\\ {\tiny[20--55]}}
        & \makecell{60\\ {\tiny[41--77]}} & \makecell{56\\ {\tiny[37--73]}}
        & \makecell{48\\ {\tiny[30--67]}} & \makecell{44\\ {\tiny[27--63]}}
        & \makecell{52\\ {\tiny[33--70]}} & \makecell{48\\ {\tiny[30--67]}}
        & \makecell{44\\ {\tiny[27--63]}} & \makecell{32\\ {\tiny[17--52]}} \\

        \midrule

        \multirow{4}{*}{X-VLA}
        & NN
        & \makecell{100\\ {\tiny[87--100]}} & \makecell{92\\ {\tiny[75--98]}}
        & \makecell{76\\ {\tiny[57--89]}} & \makecell{72\\ {\tiny[52--86]}}
        & \makecell{100\\ {\tiny[87--100]}} & \makecell{88\\ {\tiny[70--96]}}
        & \makecell{100\\ {\tiny[87--100]}} & \makecell{88\\ {\tiny[70--96]}}
        & \makecell{88\\ {\tiny[70--96]}} & \makecell{56\\ {\tiny[37--73]}}
        & \makecell{68\\ {\tiny[48--83]}} & \makecell{12\\ {\tiny[4--30]}} \\

        & Linear
        & \makecell{0\\ {\tiny[0--13]}} & \makecell{0\\ {\tiny[0--13]}}
        & \makecell{8\\ {\tiny[2--25]}} & \makecell{4\\ {\tiny[1--20]}}
        & \makecell{8\\ {\tiny[2--25]}} & \makecell{0\\ {\tiny[0--13]}}
        & \makecell{0\\ {\tiny[0--13]}} & \makecell{0\\ {\tiny[0--13]}}
        & \makecell{12\\ {\tiny[4--30]}} & \makecell{0\\ {\tiny[0--13]}}
        & \makecell{0\\ {\tiny[0--13]}} & \makecell{0\\ {\tiny[0--13]}} \\

        & MLP
        & \makecell{100\\ {\tiny[87--100]}} & \makecell{96\\ {\tiny[80--99]}}
        & \makecell{96\\ {\tiny[80--99]}} & \makecell{96\\ {\tiny[80--99]}}
        & \makecell{92\\ {\tiny[75--98]}} & \makecell{52\\ {\tiny[33--70]}}
        & \makecell{52\\ {\tiny[33--70]}} & \makecell{48\\ {\tiny[30--67]}}
        & \makecell{40\\ {\tiny[23--59]}} & \makecell{4\\ {\tiny[1--20]}}
        & \makecell{28\\ {\tiny[14--48]}} & \makecell{0\\ {\tiny[0--13]}} \\

        & VLA
        & \makecell{80\\ {\tiny[61--91]}} & \makecell{76\\ {\tiny[57--89]}}
        & \makecell{80\\ {\tiny[61--91]}} & \makecell{72\\ {\tiny[52--86]}}
        & \makecell{76\\ {\tiny[57--89]}} & \makecell{76\\ {\tiny[57--89]}}
        & \makecell{60\\ {\tiny[41--77]}} & \makecell{56\\ {\tiny[37--73]}}
        & \makecell{32\\ {\tiny[17--52]}} & \makecell{32\\ {\tiny[17--52]}}
        & \makecell{60\\ {\tiny[41--77]}} & \makecell{60\\ {\tiny[41--77]}} \\

        \midrule

        \multirow{4}{*}{GR00T}
        & NN
        & \makecell{88\\ {\tiny[70--96]}} & \makecell{68\\ {\tiny[48--83]}}
        & \makecell{64\\ {\tiny[45--80]}} & \makecell{48\\ {\tiny[30--67]}}
        & \makecell{40\\ {\tiny[23--59]}} & \makecell{28\\ {\tiny[14--48]}}
        & \makecell{16\\ {\tiny[6--35]}} & \makecell{12\\ {\tiny[4--30]}}
        & \makecell{20\\ {\tiny[9--39]}} & \makecell{12\\ {\tiny[4--30]}}
        & \makecell{8\\ {\tiny[2--25]}} & \makecell{4\\ {\tiny[1--20]}} \\

        & Linear
        & \makecell{4\\ {\tiny[1--20]}} & \makecell{0\\ {\tiny[0--13]}}
        & \makecell{4\\ {\tiny[1--20]}} & \makecell{0\\ {\tiny[0--13]}}
        & \makecell{0\\ {\tiny[0--13]}} & \makecell{0\\ {\tiny[0--13]}}
        & \makecell{4\\ {\tiny[1--20]}} & \makecell{0\\ {\tiny[0--13]}}
        & \makecell{0\\ {\tiny[0--13]}} & \makecell{0\\ {\tiny[0--13]}}
        & \makecell{0\\ {\tiny[0--13]}} & \makecell{0\\ {\tiny[0--13]}} \\

        & MLP
        & \makecell{96\\ {\tiny[80--99]}} & \makecell{60\\ {\tiny[41--77]}}
        & \makecell{100\\ {\tiny[87--100]}} & \makecell{88\\ {\tiny[70--96]}}
        & \makecell{36\\ {\tiny[20--55]}} & \makecell{16\\ {\tiny[6--35]}}
        & \makecell{0\\ {\tiny[0--13]}} & \makecell{0\\ {\tiny[0--13]}}
        & \makecell{24\\ {\tiny[11--43]}} & \makecell{4\\ {\tiny[1--20]}}
        & \makecell{0\\ {\tiny[0--13]}} & \makecell{0\\ {\tiny[0--13]}} \\

        & VLA
        & \makecell{76\\ {\tiny[57--89]}} & \makecell{60\\ {\tiny[41--77]}}
        & \makecell{48\\ {\tiny[30--67]}} & \makecell{40\\ {\tiny[23--59]}}
        & \makecell{36\\ {\tiny[20--55]}} & \makecell{28\\ {\tiny[14--48]}}
        & \makecell{44\\ {\tiny[27--63]}} & \makecell{40\\ {\tiny[23--59]}}
        & \makecell{32\\ {\tiny[17--52]}} & \makecell{20\\ {\tiny[9--39]}}
        & \makecell{20\\ {\tiny[9--39]}} & \makecell{16\\ {\tiny[6--35]}} \\

        \bottomrule

    \end{tabular}%
    }

\end{table*}

\begin{table*}[hbt!]
\centering
\caption{
\textbf{Cross-domain evaluation of pretrained and adapted visual representations.}
Grasp (G) and Place (P) are success rates (\%).
The first domain denotes the demonstration-memory domain and the second
denotes the query and execution domain.
Each cell aggregates $n=10$ rollouts unless stated otherwise; the 95\%
Wilson interval of a cell spans up to about $\pm$30 points. The same action
path and controller are used in every domain, without coordinate, scale or
camera-calibration conversion (Sec.~\ref{sec:rq3}).
}
\label{tab:rq3_sim2real}

\scriptsize
\setlength{\tabcolsep}{3.5pt}
\renewcommand{\arraystretch}{1.15}

\resizebox{\textwidth}{!}{%
\begin{tabular}{ll*{4}{cc}}
\toprule

\textbf{Encoder}
& \textbf{Adaptation}
& \multicolumn{2}{c}{\textbf{Sim$\rightarrow$Sim}}
& \multicolumn{2}{c}{\textbf{Sim$\rightarrow$Real}}
& \multicolumn{2}{c}{\textbf{Real$\rightarrow$Sim}}
& \multicolumn{2}{c}{\textbf{Real$\rightarrow$Real}} \\

\cmidrule(lr){3-4}
\cmidrule(lr){5-6}
\cmidrule(lr){7-8}
\cmidrule(lr){9-10}

&
&
\textbf{G} & \textbf{P}
&
\textbf{G} & \textbf{P}
&
\textbf{G} & \textbf{P}
&
\textbf{G} & \textbf{P} \\

\midrule

DINOv2
& Pretrained
& 80 & 40
& 0 & 0
& 0 & 0
& 100 & 70 \\

SigLIP
& Pretrained
& 90 & 40
& 0 & 0
& 10 & 0
& 90 & 90 \\

DINOv2+SigLIP
& Pretrained
& 80 & 30
& 0 & 0
& 50 & 0
& 100 & 100 \\

PaliGemma
& Pretrained
& 100 & 40
& 0 & 0
& 0 & 0
& 90 & 90 \\

\midrule

OpenVLA
& Pretrained
& 90 & 80
& 0 & 0
& 10 & 0
& 100 & 100 \\

OpenVLA
& Sim-adapted (OFT)
& 100 & 100
& 0 & 0
& 10 & 0
& 100 & 90 \\

OpenVLA
& Real-adapted (OFT)
& 100 & 100
& 10 & 0
& 30 & 0
& 100 & 70 \\

\midrule

X-VLA
& Pretrained
& 90 & 80
& 70 & 20
& 10 & 0
& 90 & 70 \\

X-VLA
& Sim fine-tuned
& 80 & 80
& 50 & 10
& 10 & 0
& 100 & 90 \\

X-VLA
& Real fine-tuned
& 100 & 100
& 80 & 40
& 10 & 0
& 100 & 100 \\

\midrule

GR00T
& Pretrained
& 80 & 60
& 20 & 0
& 0 & 0
& 100 & 100 \\

GR00T
& Sim fine-tuned
& 70 & 60
& 0 & 0
& 0 & 0
& 90 & 90 \\

GR00T
& Real fine-tuned
& 100 & 80
& 40 & 10
& 20 & 0
& 100 & 100 \\

\midrule

$\pi_{0.5}$
& Pretrained
& 100 & 50
& 30 & 0
& 0 & 0
& 100 & 0 \\

$\pi_{0.5}$
& Sim fine-tuned
& 90 & 90
& 0 & 0
& 0 & 0
& 80 & 0 \\

$\pi_{0.5}$
& Real fine-tuned
& 100 & 100
& 50 & 10
& 10 & 0
& 100 & 20 \\

\bottomrule
\end{tabular}%
}

\vspace{2pt}
\footnotesize
G: Grasp success (\%),
P: Place success (\%).
Fine-tuned VLA models are additionally evaluated in their respective
fine-tuning domains, where they retain full task success.

\end{table*}

\clearpage

\clearpage

\section{Additional Experiments and Analyses}
\label{app:additional_experiments}

Table~\ref{tab:app_protocols} summarizes the evaluation protocols. The
main Apple experiment and its 100-rollout extension use a memory of 100
demonstrations. The offline analysis in Appendix~\ref{app:common_query}
uses 10 held-out demonstrations as queries. The experiments with varying
object positions use separate memories. Differences in start poses and
memory coverage limit direct comparisons across these experiments.

\begin{table}[ht]
\centering

\caption{\textbf{Evaluation protocols.} The start schedules are per encoder
and condition. In our simulation and real-robot experiments, VisionNN
retrieves four actions and updates the queue at each control step.
The full VLAs use their own inference code.}
\label{tab:app_protocols}
\footnotesize
\setlength{\tabcolsep}{4pt}
\renewcommand{\arraystretch}{1.16}
\begin{tabularx}{\linewidth}{@{}p{.235\linewidth}p{.215\linewidth}X@{}}
\toprule
\textbf{Experiment} & \textbf{Memory} & \textbf{Evaluation schedule} \\
\midrule
Exp.~1--2 ($n=25$) & 100 demos (Apple) &
25 dataset or unseen starts, one rollout each. For each visual shift, 5 starts $\times$ 5 runs. \\
Exp.~3 (sim and real) & 100 demos (Banana) & 10 dataset starts, one rollout each. \\
Extended Exp.~1 (\ref{app:rerun100}) & 100 demos (Apple) &
100 dataset starts $\times$ 1 run, 25 unseen starts $\times$ 4 runs, or 20 starts $\times$ 5 runs for each visual shift. \\
Moving objects (\ref{app:moving_objects}) & 60, 120 or 240 demos &
10 starts $\times$ 9 layouts. We compare 82 shared scenes across three draws or repeats. \\
Fixed start (\ref{app:fixed_start}) & 192 demos & 1 start, 90 scenes, one rollout per scene.\\
Common queries (\ref{app:common_query}) & 100 demos & 1,215 frames from 10 held-out demonstrations, evaluated offline.\\
LIBERO-Spatial (\ref{app:libero}) & 100 demos per task & 20 official starts for each of 10 tasks in the condition sweep.\\
\bottomrule
\end{tabularx}
\end{table}

\subsection{Moving Objects, Memory Size and Encoder}
\label{app:moving_objects}

\paragraph{Design.}
In the main experiments the pick and place locations are fixed, so an encoder
may succeed by tracking the arm alone. Here we vary both object positions. The task is to
put an apple into a purple bowl (Isaac Sim~5.1, Franka Panda, front and wrist
RGB cameras). The apple takes one of 3 positions and the bowl one of 3
positions, giving 9 layouts. Six layouts appear in the memory (seen); the 3
diagonal layouts never do (held out). Memories hold 60, 120 or 240 expert
demonstrations drawn from 40 robot starts $\times$ 6 seen layouts; the 60- and
120-demonstration memories each have 3 random draws. Each policy is tested on
10 new robot starts, each at least 8\,cm from every demonstration start, times
the 9 layouts, i.e., 90 scenes. We compare 9 encoders (DINOv2, $\pi_{0.5}$,
OpenVLA, SigLIP, X-VLA, DINO-SigLIP, Prismatic,
PaliGemma and GR00T), all retrieving from the same memory frames. The
240-demonstration policies are run 3 times on the same scenes. In total we ran
7,255 closed-loop trials. For matched comparisons we keep the 82 scenes
completed in all 81 runs (9 encoders $\times$ 3 memory sizes $\times$ 3 draws or repeats). This gives 246 trials per encoder and memory size.  Uncertainty is estimated with a start-cluster bootstrap that resamples
the 10 robot starts (95\%, 10,000 resamples), so trials from the same start
stay together.

\paragraph{Differences from the main experiments.}
Compared with the main experiments, the test starts are farther from the
memory starts (at least 8\,cm, versus at least 6--8\,cm for Unseen Init.), the
memory is spread over 6 layouts (40 demonstrations each) instead of one fixed
layout, and 3 layouts are never in memory. Lower success than in the main
tables is therefore expected.

\begin{table}[ht]
\centering

\caption{\textbf{Moving objects, 240 demonstrations, by layout.} Grasp (G) and
Place (P) success in \% on seen and unseen layouts, and Drift and direct
error in mm over all layouts, on the matched set (82 scenes; 246 trials per
encoder: 162 seen-layout and 84 unseen-layout). Drift and direct error are
defined in Sec.~\ref{sec:metrics}. Brackets are 95\% start-cluster bootstrap
intervals (the 10 robot starts are resampled with their trials, 10{,}000 resamples).}
\label{tab:app_moving_objects_layout}
\scriptsize
\setlength{\tabcolsep}{4pt}
\begin{tabular}{@{}l cc cc cc@{}}
\toprule
& \multicolumn{2}{c}{\textbf{Seen}} & \multicolumn{2}{c}{\textbf{Held out}} & \multicolumn{2}{c}{\textbf{All layouts}} \\
\cmidrule(lr){2-3}\cmidrule(lr){4-5}\cmidrule(l){6-7}
\textbf{Encoder} & G & P & G & P & Drift & Direct error \\
\midrule
$\pi_{0.5}$ & \makecell{56\\ {\tiny[39--71]}} & \makecell{38\\ {\tiny[24--52]}} & \makecell{21\\ {\tiny[12--32]}} & \makecell{12\\ {\tiny[3--24]}} & \makecell{135\\ {\tiny[110--165]}} & \makecell{230\\ {\tiny[186--281]}} \\
OpenVLA & \makecell{51\\ {\tiny[36--65]}} & \makecell{28\\ {\tiny[19--36]}} & \makecell{50\\ {\tiny[36--64]}} & \makecell{29\\ {\tiny[18--41]}} & \makecell{149\\ {\tiny[119--181]}} & \makecell{242\\ {\tiny[192--295]}} \\
DINO-SigLIP & \makecell{46\\ {\tiny[30--61]}} & \makecell{32\\ {\tiny[20--44]}} & \makecell{35\\ {\tiny[21--48]}} & \makecell{20\\ {\tiny[7--37]}} & \makecell{259\\ {\tiny[201--345]}} & \makecell{367\\ {\tiny[300--460]}} \\
Prismatic & \makecell{46\\ {\tiny[30--61]}} & \makecell{33\\ {\tiny[21--44]}} & \makecell{38\\ {\tiny[24--52]}} & \makecell{20\\ {\tiny[7--37]}} & \makecell{251\\ {\tiny[201--313]}} & \makecell{360\\ {\tiny[290--449]}} \\
GR00T & \makecell{42\\ {\tiny[27--55]}} & \makecell{30\\ {\tiny[19--40]}} & \makecell{17\\ {\tiny[7--26]}} & \makecell{5\\ {\tiny[1--9]}} & \makecell{228\\ {\tiny[191--273]}} & \makecell{340\\ {\tiny[285--401]}} \\
X-VLA & \makecell{51\\ {\tiny[38--65]}} & \makecell{31\\ {\tiny[21--41]}} & \makecell{17\\ {\tiny[7--27]}} & \makecell{2\\ {\tiny[0--7]}} & \makecell{121\\ {\tiny[113--130]}} & \makecell{208\\ {\tiny[190--227]}} \\
PaliGemma & \makecell{40\\ {\tiny[27--53]}} & \makecell{23\\ {\tiny[15--32]}} & \makecell{21\\ {\tiny[9--33]}} & \makecell{12\\ {\tiny[4--21]}} & \makecell{276\\ {\tiny[230--336]}} & \makecell{395\\ {\tiny[345--456]}} \\
SigLIP & \makecell{32\\ {\tiny[19--47]}} & \makecell{19\\ {\tiny[10--30]}} & \makecell{11\\ {\tiny[5--18]}} & \makecell{5\\ {\tiny[0--10]}} & \makecell{230\\ {\tiny[205--256]}} & \makecell{348\\ {\tiny[306--393]}} \\
DINOv2 & \makecell{28\\ {\tiny[14--41]}} & \makecell{12\\ {\tiny[4--19]}} & \makecell{21\\ {\tiny[11--32]}} & \makecell{10\\ {\tiny[2--17]}} & \makecell{327\\ {\tiny[266--394]}} & \makecell{465\\ {\tiny[373--562]}} \\
\bottomrule
\end{tabular}
\end{table}

\begin{table}[ht]
\centering

\caption{\textbf{Moving objects $\times$ memory size $\times$ encoder.} Pick (G)
and Place (P) success in \% and Drift (D) in mm over all layouts on the
matched set (82 scenes, $n=246$ trials per cell). The 60- and
120-demonstration cells pool 3 sampled memories. Rows are sorted by Place at
240 demonstrations.}
\label{tab:app_moving_objects}
\scriptsize
\setlength{\tabcolsep}{3pt}
\begin{tabular}{@{}l ccc ccc ccc@{}}
\toprule
& \multicolumn{3}{c}{\textbf{60 demos}} & \multicolumn{3}{c}{\textbf{120 demos}} & \multicolumn{3}{c}{\textbf{240 demos}} \\
\cmidrule(lr){2-4}\cmidrule(lr){5-7}\cmidrule(l){8-10}
\textbf{Encoder} & G & P & D & G & P & D & G & P & D \\
\midrule
$\pi_{0.5}$  & 27 & 15 & 151 & 41 & 24 & 129 & 44 & 29 & 135 \\
Prismatic    & 17 &  9 & 255 & 32 & 18 & 224 & 43 & 29 & 251 \\
OpenVLA      & 30 & 12 & 204 & 38 & 18 & 156 & 50 & 28 & 149 \\
DINO-SigLIP  & 17 &  9 & 265 & 29 & 16 & 243 & 42 & 28 & 259 \\
GR00T        & 17 &  9 & 302 & 20 & 14 & 291 & 33 & 22 & 228 \\
X-VLA        & 25 & 10 & 164 & 32 & 19 & 134 & 39 & 21 & 121 \\
PaliGemma    & 21 & 15 & 226 & 27 & 17 & 246 & 34 & 20 & 276 \\
SigLIP       & 13 &  6 & 248 & 16 &  9 & 231 & 25 & 14 & 230 \\
DINOv2       & 17 &  8 & 338 & 24 & 11 & 307 & 26 & 11 & 327 \\
\bottomrule
\end{tabular}
\end{table}

\paragraph{Memory size.}
Grasp and Place improved for all nine encoders when we increased the memory
from 60 to 240 demonstrations. Place rose from 15\% to 29\% for $\pi_{0.5}$,
from 12\% to 28\% for OpenVLA and from 9\% to 28\% for DINO-SigLIP.
Drift fell for eight encoders, including X-VLA (164 to 121\,mm) and
OpenVLA (204 to 149\,mm). PaliGemma was the exception. The changes were
not always monotonic across the three memory sizes.

\paragraph{Generalization to new layouts.}
With 240 demonstrations, $\pi_{0.5}$ achieved the highest placement rate
on seen layouts (38\%) but only 12\% on held-out layouts. OpenVLA achieved
28\% and 29\%, respectively. DINO-SigLIP and Prismatic each reached 20\%
on held-out layouts. The remaining six encoders, including $\pi_{0.5}$, achieved 2--12\% on held-out layouts.
The relative order of SigLIP and DINOv2 also changed. SigLIP placed more
often on seen layouts (19\% vs.\ 12\%), while DINOv2 placed more often on
held-out layouts (10\% vs.\ 5\%). Across all trials, 72\% ended without a
successful grasp. Results varied across repeats. On the same 90 scenes,
DINOv2 with 240 demonstrations reached 18\% Place in one run and averaged
11\% across three runs.

\subsection{Fixed Robot Start With Moved Objects}
\label{app:fixed_start}

In the moving-objects test the robot start also changes, so it is not clear
whether failures come from the new object positions or from the new starts. We
therefore fix the robot: it always starts from the same pose, and only the apple
and the bowl move. They are jittered by at most 3\,cm around the 9 anchor layouts
of Appendix~\ref{app:moving_objects}. The memory holds 192 direct-motion
demonstrations over the 6 seen layouts. We planned 90 trials per encoder (810 in total), with 60 scenes near the six demonstrated layouts and 30 near the three held-out layouts. As in Appendix~\ref{app:moving_objects},
VisionNN retrieves four actions from the closest visual match at each
control step.
Intervals are 95\% percentile bootstrap intervals over the test scenes (10{,}000
resamples).

\newcommand{\fixedOpenPlace}{\makecell{37\\ {\tiny[24--48]}}}
\newcommand{\fixedDinoSigPlace}{\makecell{17\\ {\tiny[9--27]}}}

\begin{table}[ht]
\centering

\caption{\textbf{Fixed robot start, moved objects.} Pick and Place success in \%
and Drift and direct error in mm, on seen layouts (60 scenes) and unseen
layouts (30 scenes) in the test design. Brackets give 95\% bootstrap intervals over scenes.
Cells without any success show the count and an exact (Clopper--Pearson) 95\%
interval over the 30 scenes, because the bootstrap interval is degenerate
($[0,0]$) when there is no success.}
\label{tab:app_fixed_start}
\tiny
\setlength{\tabcolsep}{3pt}
\resizebox{\linewidth}{!}{%
\begin{tabular}{@{}l cccc cccc@{}}
\toprule
& \multicolumn{4}{c}{\textbf{Seen layouts}} & \multicolumn{4}{c}{\textbf{Unseen layouts}} \\
\cmidrule(lr){2-5}\cmidrule(l){6-9}
\textbf{Encoder} & Pick & Place & Drift & Direct & Pick & Place & Drift & Direct \\
\midrule
$\pi_{0.5}$ & \makecell{50\\ {\tiny[37--63]}} & \makecell{40\\ {\tiny[28--53]}} & \makecell{136\\ {\tiny[110--160]}} & \makecell{179\\ {\tiny[146--213]}} & \makecell{0 (0/30)\\ {\tiny[0--12]}} & \makecell{0 (0/30)\\ {\tiny[0--12]}} & \makecell{223\\ {\tiny[213--234]}} & \makecell{307\\ {\tiny[294--321]}} \\
OpenVLA & \makecell{48\\ {\tiny[36--61]}} & \fixedOpenPlace & \makecell{117\\ {\tiny[90--147]}} & \makecell{159\\ {\tiny[123--197]}} & \makecell{0 (0/30)\\ {\tiny[0--12]}} & \makecell{0 (0/30)\\ {\tiny[0--12]}} & \makecell{175\\ {\tiny[145--204]}} & \makecell{246\\ {\tiny[210--281]}} \\
DINO-SigLIP & \makecell{25\\ {\tiny[14--36]}} & \fixedDinoSigPlace & \makecell{171\\ {\tiny[149--193]}} & \makecell{216\\ {\tiny[188--245]}} & \makecell{0 (0/30)\\ {\tiny[0--12]}} & \makecell{0 (0/30)\\ {\tiny[0--12]}} & \makecell{213\\ {\tiny[194--232]}} & \makecell{267\\ {\tiny[245--288]}} \\
Prismatic & \makecell{20\\ {\tiny[12--33]}} & \makecell{10\\ {\tiny[3--18]}} & \makecell{180\\ {\tiny[155--199]}} & \makecell{224\\ {\tiny[195--249]}} & \makecell{0 (0/30)\\ {\tiny[0--12]}} & \makecell{0 (0/30)\\ {\tiny[0--12]}} & \makecell{223\\ {\tiny[214--232]}} & \makecell{279\\ {\tiny[255--292]}} \\
GR00T & \makecell{38\\ {\tiny[27--50]}} & \makecell{35\\ {\tiny[23--47]}} & \makecell{136\\ {\tiny[113--159]}} & \makecell{175\\ {\tiny[144--204]}} & \makecell{0 (0/30)\\ {\tiny[0--12]}} & \makecell{0 (0/30)\\ {\tiny[0--12]}} & \makecell{213\\ {\tiny[198--226]}} & \makecell{282\\ {\tiny[259--301]}} \\
X-VLA & \makecell{55\\ {\tiny[42--67]}} & \makecell{52\\ {\tiny[38--65]}} & \makecell{79\\ {\tiny[59--102]}} & \makecell{110\\ {\tiny[81--142]}} & \makecell{0 (0/30)\\ {\tiny[0--12]}} & \makecell{0 (0/30)\\ {\tiny[0--12]}} & \makecell{236\\ {\tiny[220--251]}} & \makecell{319\\ {\tiny[297--340]}} \\
PaliGemma & \makecell{50\\ {\tiny[37--63]}} & \makecell{35\\ {\tiny[23--47]}} & \makecell{167\\ {\tiny[138--196]}} & \makecell{216\\ {\tiny[177--255]}} & \makecell{0 (0/30)\\ {\tiny[0--12]}} & \makecell{0 (0/30)\\ {\tiny[0--12]}} & \makecell{252\\ {\tiny[241--263]}} & \makecell{329\\ {\tiny[313--345]}} \\
SigLIP & \makecell{48\\ {\tiny[35--62]}} & \makecell{45\\ {\tiny[32--58]}} & \makecell{130\\ {\tiny[106--155]}} & \makecell{169\\ {\tiny[137--202]}} & \makecell{7\\ {\tiny[0--17]}} & \makecell{7\\ {\tiny[0--17]}} & \makecell{222\\ {\tiny[205--238]}} & \makecell{306\\ {\tiny[281--327]}} \\
DINOv2 & \makecell{32\\ {\tiny[20--43]}} & \makecell{25\\ {\tiny[15--37]}} & \makecell{150\\ {\tiny[130--169]}} & \makecell{196\\ {\tiny[168--222]}} & \makecell{0 (0/30)\\ {\tiny[0--12]}} & \makecell{0 (0/30)\\ {\tiny[0--12]}} & \makecell{210\\ {\tiny[202--219]}} & \makecell{295\\ {\tiny[280--309]}} \\
\bottomrule
\end{tabular}%
}
\end{table}

\begin{table}[ht]
\centering

\caption{\textbf{Place success (\%) with a fixed and with moving robot starts}
(240-demonstration moving-start memory, all its trials, about 270 per encoder;
fixed start: Table~\ref{tab:app_fixed_start}). Brackets are 95\% bootstrap
intervals (over scenes for the fixed start, over the 10 robot starts for moving
starts). Fixed-start cells without any success show the count and an exact
(Clopper--Pearson) 95\% interval over the 30 scenes, because the bootstrap interval
is degenerate there.}
\label{tab:app_fixed_vs_moving}
\scriptsize
\setlength{\tabcolsep}{4pt}
\begin{tabular}{@{}l cc cc@{}}
\toprule
& \multicolumn{2}{c}{\textbf{Seen layouts}} & \multicolumn{2}{c}{\textbf{Unseen layouts}} \\
\cmidrule(lr){2-3}\cmidrule(l){4-5}
\textbf{Encoder} & Fixed & Moving & Fixed & Moving \\
\midrule
$\pi_{0.5}$ & \makecell{40\\ {\tiny[28--53]}} & \makecell{38\\ {\tiny[22--52]}} & \makecell{0 (0/30)\\ {\tiny[0--12]}} & \makecell{11\\ {\tiny[3--22]}} \\
OpenVLA & \fixedOpenPlace & \makecell{27\\ {\tiny[18--35]}} & \makecell{0 (0/30)\\ {\tiny[0--12]}} & \makecell{28\\ {\tiny[19--40]}} \\
DINO-SigLIP & \fixedDinoSigPlace & \makecell{33\\ {\tiny[21--44]}} & \makecell{0 (0/30)\\ {\tiny[0--12]}} & \makecell{19\\ {\tiny[7--34]}} \\
Prismatic & \makecell{10\\ {\tiny[3--18]}} & \makecell{33\\ {\tiny[21--44]}} & \makecell{0 (0/30)\\ {\tiny[0--12]}} & \makecell{20\\ {\tiny[7--37]}} \\
GR00T & \makecell{35\\ {\tiny[23--47]}} & \makecell{28\\ {\tiny[17--38]}} & \makecell{0 (0/30)\\ {\tiny[0--12]}} & \makecell{4\\ {\tiny[1--8]}} \\
X-VLA & \makecell{52\\ {\tiny[38--65]}} & \makecell{30\\ {\tiny[20--41]}} & \makecell{0 (0/30)\\ {\tiny[0--12]}} & \makecell{2\\ {\tiny[0--7]}} \\
PaliGemma & \makecell{35\\ {\tiny[23--47]}} & \makecell{23\\ {\tiny[16--32]}} & \makecell{0 (0/30)\\ {\tiny[0--12]}} & \makecell{11\\ {\tiny[3--20]}} \\
SigLIP & \makecell{45\\ {\tiny[32--58]}} & \makecell{18\\ {\tiny[9--28]}} & \makecell{7\\ {\tiny[0--17]}} & \makecell{4\\ {\tiny[0--10]}} \\
DINOv2 & \makecell{25\\ {\tiny[15--37]}} & \makecell{11\\ {\tiny[5--18]}} & \makecell{0 (0/30)\\ {\tiny[0--12]}} & \makecell{10\\ {\tiny[3--18]}} \\
\bottomrule
\end{tabular}
\end{table}

On seen layouts, Place is 10--52\% across encoders (X-VLA 52\%, SigLIP 45\%,
$\pi_{0.5}$ 40\%, DINO-SigLIP 17\%, Prismatic 10\%), and 7 of 9 encoders place more often than
with moving starts (e.g., X-VLA 52 vs.\ 30\%, SigLIP 45 vs.\ 18\%), although most
intervals overlap; DINO-SigLIP and Prismatic are lower (17 vs.\ 33\% and 10 vs.\ 33\%). On unseen layouts, Place
is 0\% for 8 of 9 encoders (SigLIP 7\%), against 2--28\% with moving starts. Drift
is lower than with moving starts for 7 of 9 encoders. Holding the initial arm pose fixed did not resolve the difficulty
of combining familiar object positions in new layouts. The two experiments
also differ in memory size, demonstration trajectories and object jitter,
so their difference cannot be attributed to the starting pose alone.

\subsection{Changing Scene Textures While Preserving Robot Appearance}
\label{app:texture_norobot}

In the Texture condition we change the appearance of the robot, table,
stand, walls, floor and a gray plate mesh. We repeat the simulation with the
same scene textures and the robot's original materials. The bowl remains
unchanged in both conditions. Each condition uses a 100-demonstration Apple
memory and 100 rollouts per encoder (20 starts $\times$ 5 runs).
Figure~\ref{fig:app_texture_norobot} shows the two conditions.

\begin{table}[ht]
\centering

\caption{\textbf{Texture with and without re-coloring the robot} (Apple, Grasp
/ Place in \%, Drift in mm). The first group reproduces the Texture column of
Table~\ref{tab:rq1}. The two groups with 100 rollouts use the same 20
starts and five runs per start. Table~\ref{tab:app_rerun100} reports
their 95\% start-cluster bootstrap intervals.}
\label{tab:app_texture_norobot}
\scriptsize
\setlength{\tabcolsep}{4pt}
\begin{tabular}{@{}l ccc ccc ccc@{}}
\toprule
& \multicolumn{3}{c}{\textbf{$n=25$, robot changed}} & \multicolumn{3}{c}{\textbf{$n=100$, robot changed}} & \multicolumn{3}{c}{\textbf{$n=100$, robot unchanged}} \\
\cmidrule(lr){2-4}\cmidrule(lr){5-7}\cmidrule(lr){8-10}
\textbf{Encoder} & G & P & D & G & P & D & G & P & D \\
\midrule
DINOv2      & 4  & 0  & 261 & 3 & 2 & 272 & 12 & 10 & 131 \\
$\pi_{0.5}$ & 24 & 20 & 250 & 14 & 5 & 214 & 36 & 21 & 120 \\
SigLIP      & 4  & 0  & 326 & 1 & 1 & 353 & 15 & 8 & 212 \\
DINO-SigLIP & 16 & 16 & 240 & 14 & 11 & 292 & 14 & 8 & 285 \\
Prismatic   & 12 & 4 & 229 & 16 & 13 & 272 & 12 & 5 & 295 \\
PaliGemma   & 20 & 8  & 257 & 9 & 4 & 308 & 18 & 7 & 278 \\
OpenVLA     & 20 & 8  & 213 & 32 & 18 & 158 & 33 & 15 & 152 \\
X-VLA       & 68 & 12 & 77 & 52 & 19 & 142 & 65 & 21 & 76 \\
GR00T       & 8  & 4  & 322 & 9 & 4 & 315 & 15 & 10 & 318 \\
\bottomrule
\end{tabular}
\end{table}

Keeping the robot's appearance roughly halves Drift for four of the nine
encoders (DINOv2 272$\rightarrow$131\,mm, $\pi_{0.5}$ 214$\rightarrow$120\,mm,
SigLIP 353$\rightarrow$212\,mm, X-VLA 142$\rightarrow$76\,mm) and raises their
Grasp by 9 to 22 points (DINOv2 3$\rightarrow$12\%, $\pi_{0.5}$
14$\rightarrow$36\%, SigLIP 1$\rightarrow$15\%, X-VLA 52$\rightarrow$65\%). For
OpenVLA, DINO-SigLIP, Prismatic, PaliGemma and GR00T, Drift changes by at most 30\,mm and
Grasp by at most 9 points (Prismatic: Drift +23\,mm, Grasp $-4$ points). Re-coloring the robot is therefore a large part of
what makes the texture condition hard for some encoders, but not for all; even
without it, Grasp stays at or below 36\% for every encoder except X-VLA
(65\%). Paired start-cluster bootstrap intervals
for the differences exclude zero for Drift of DINOv2, $\pi_{0.5}$, SigLIP,
X-VLA and PaliGemma.

\newcommand{\textureimg}[1]{\includegraphics[width=0.24\linewidth]{figs/observations/#1}}
\begin{figure}[ht]
\centering
\setlength{\tabcolsep}{1pt}
\renewcommand{\arraystretch}{0.8}
\begin{tabular}{@{}ccccc@{}}
& \scriptsize Draw A, start & \scriptsize Draw A, mid-rollout & \scriptsize Draw B, start & \scriptsize Draw B, mid-rollout \\
\rotatebox{90}{\scriptsize\quad Changed} &
\textureimg{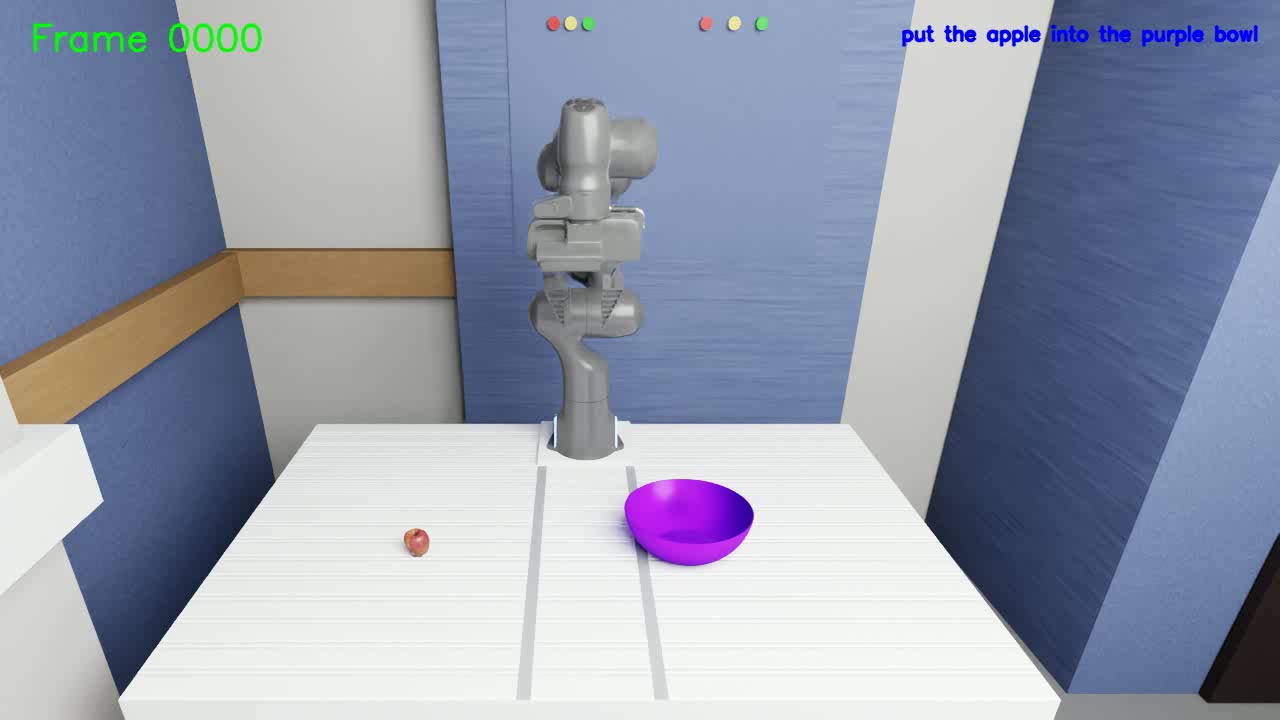} & \textureimg{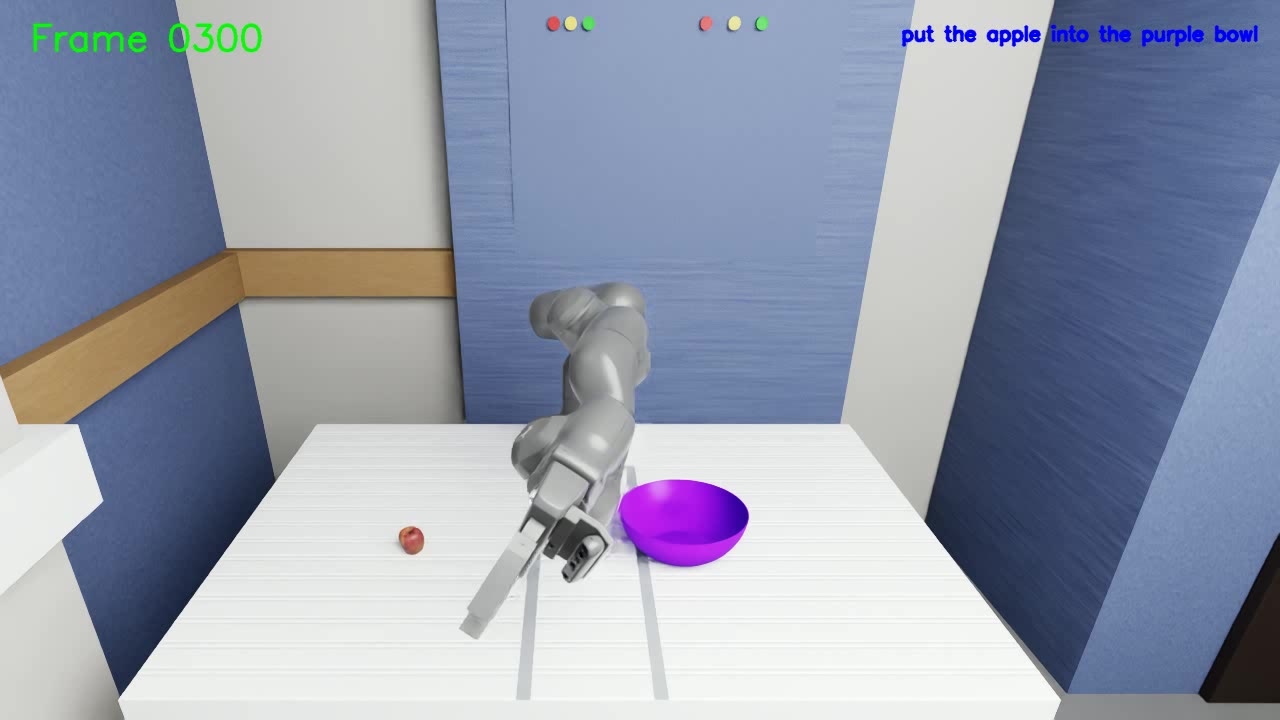} &
\textureimg{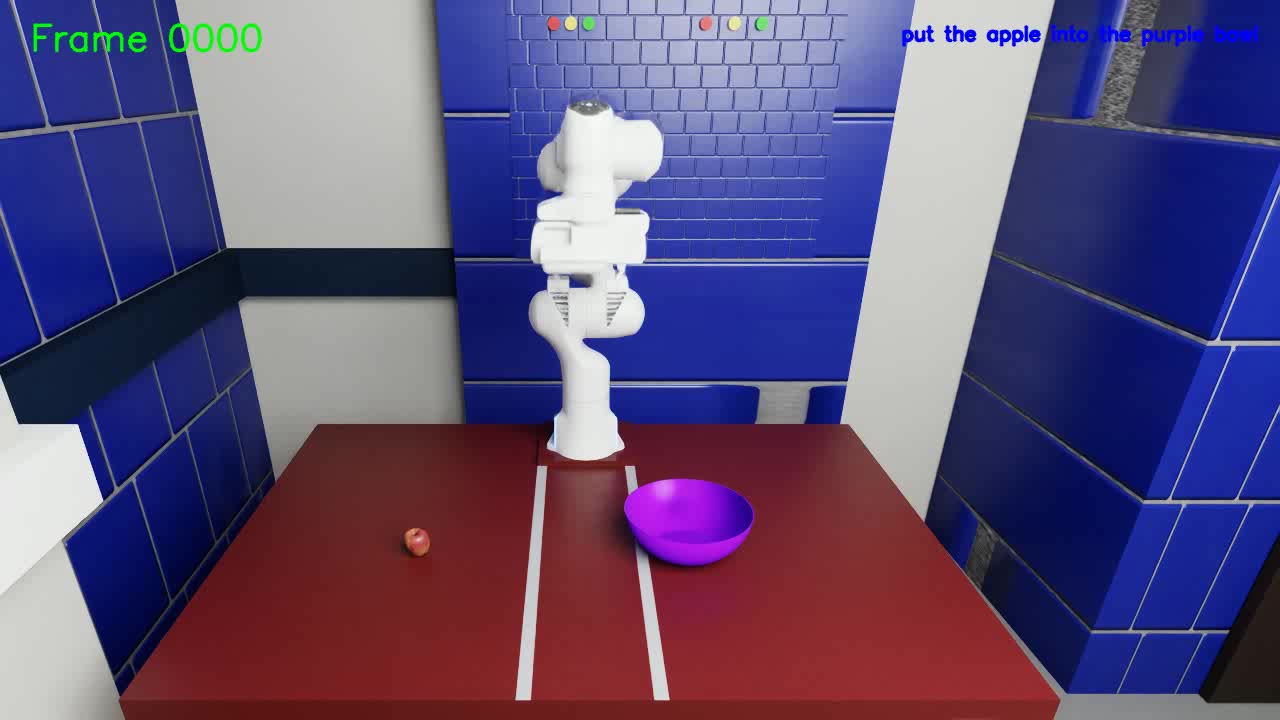} & \textureimg{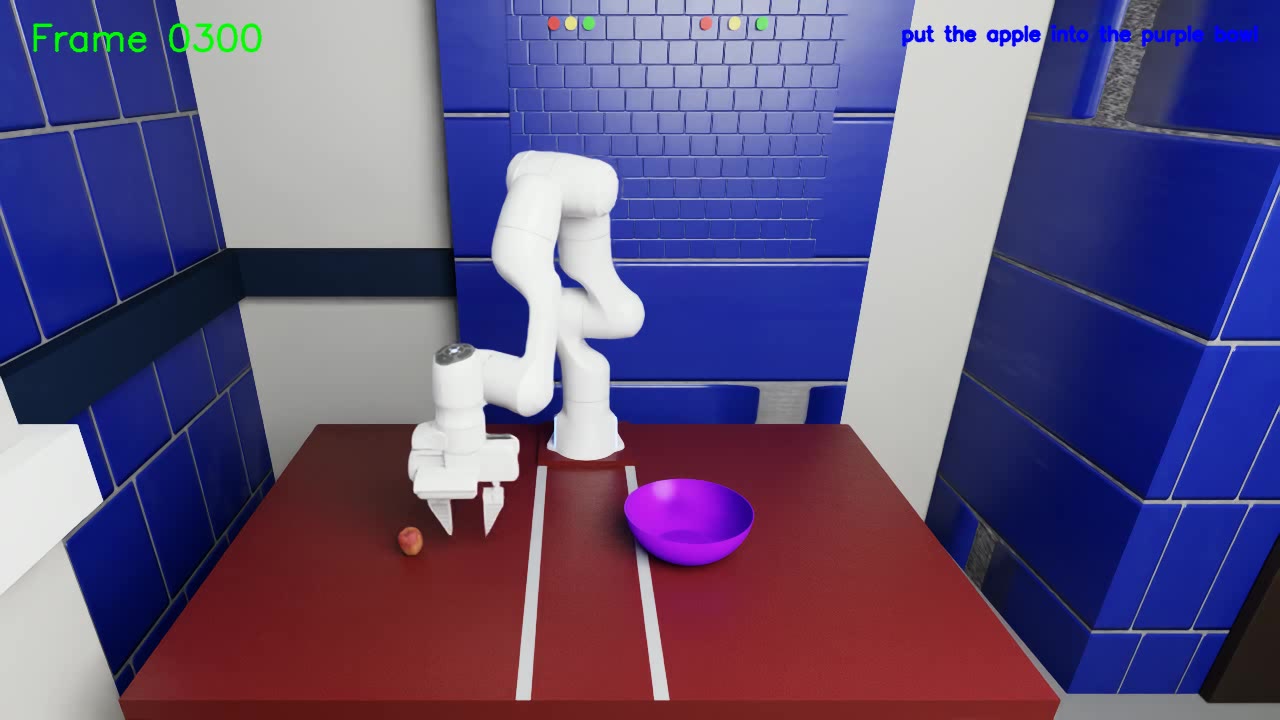} \\
\rotatebox{90}{\scriptsize\quad Unchanged} &
\textureimg{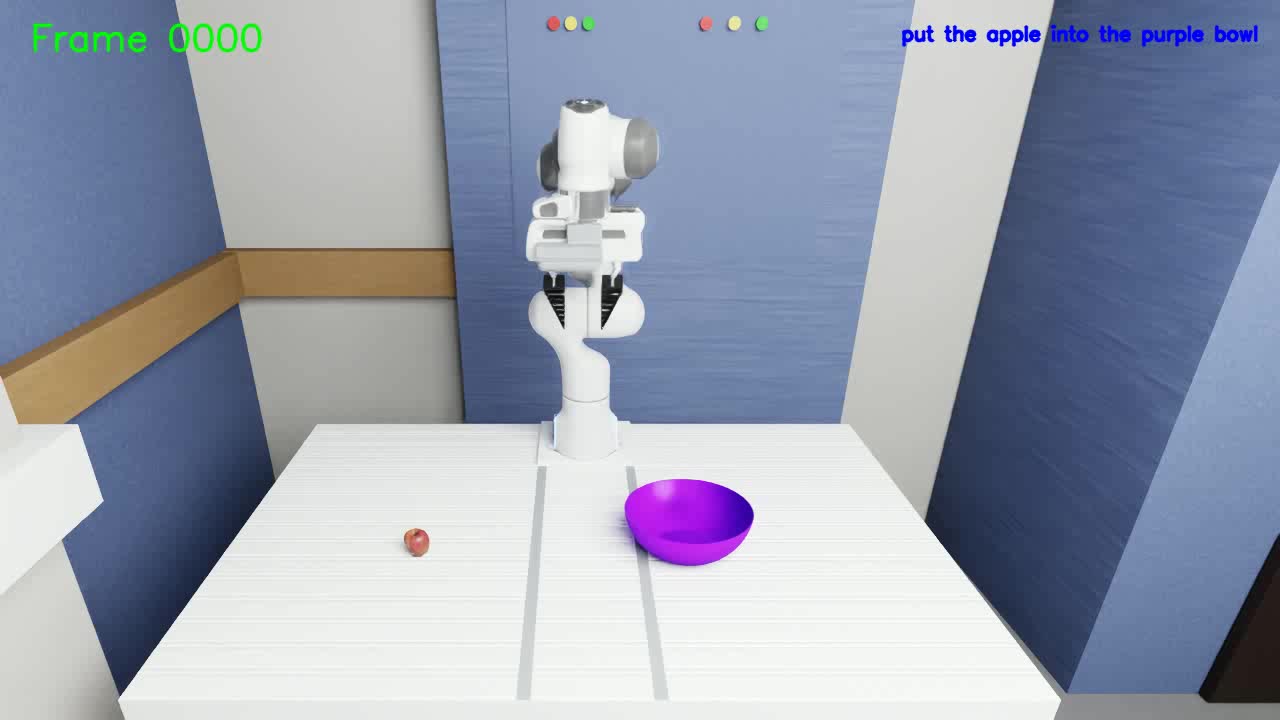} & \textureimg{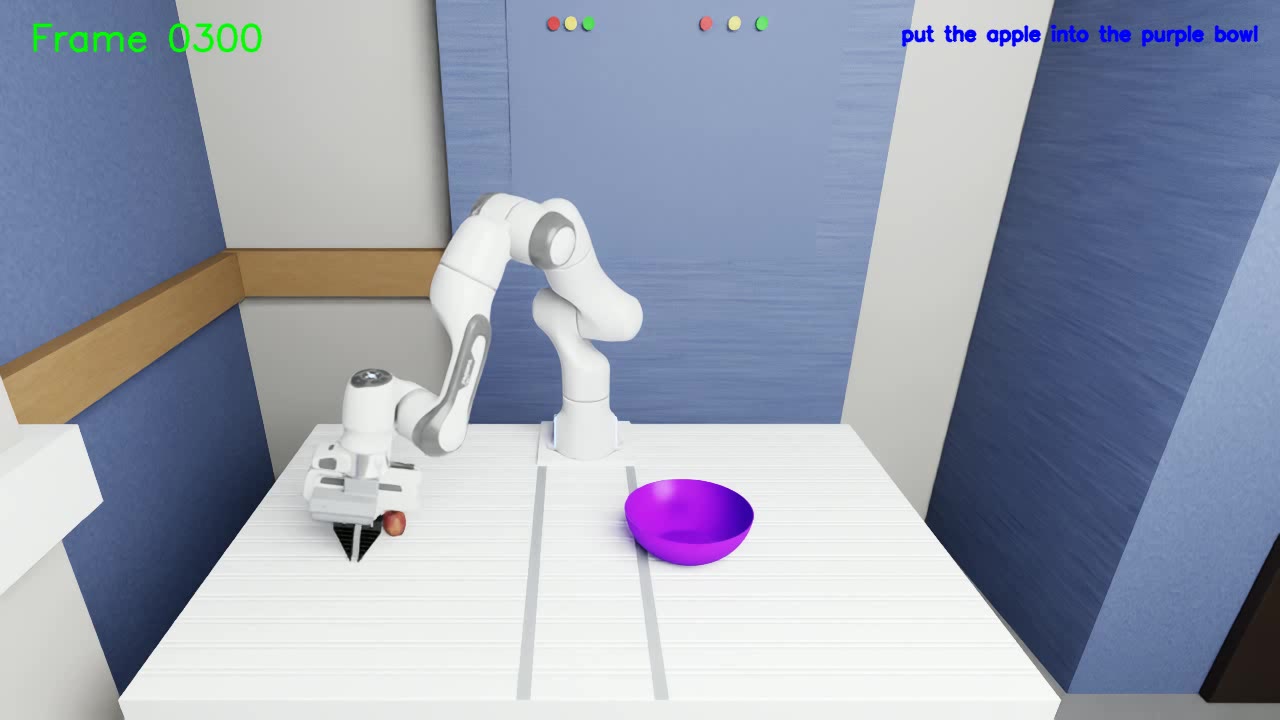} &
\textureimg{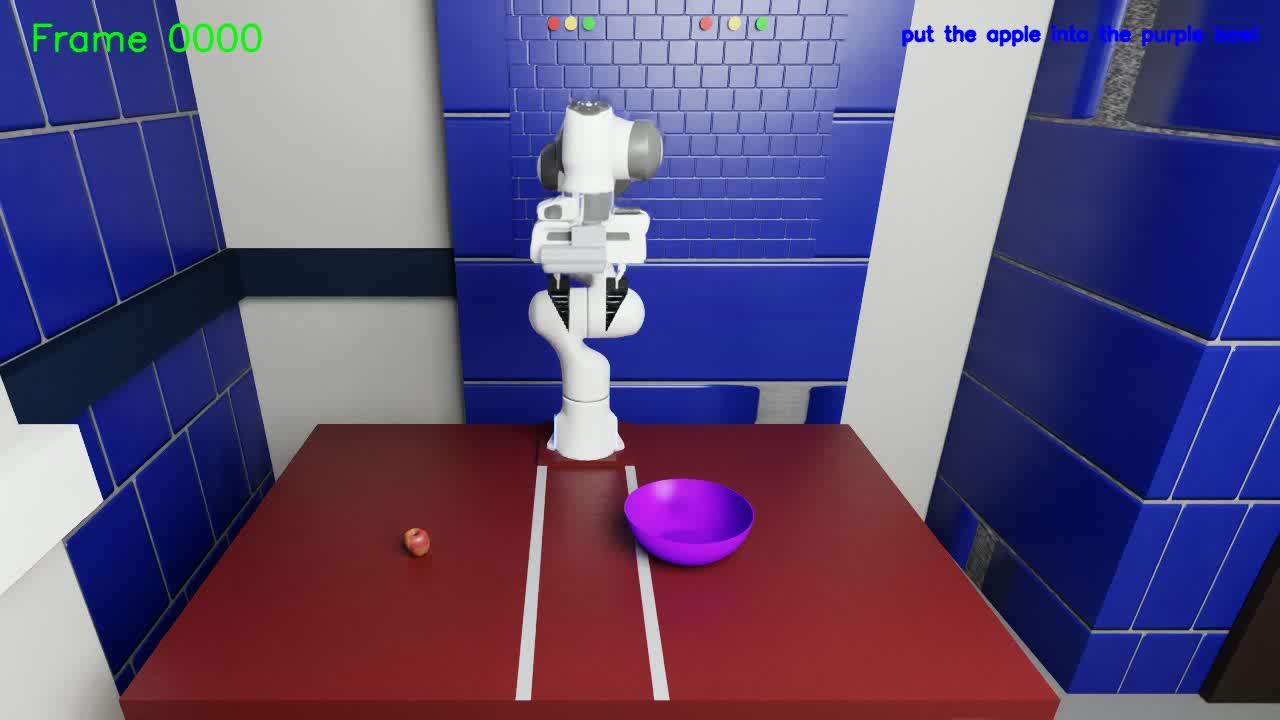} & \textureimg{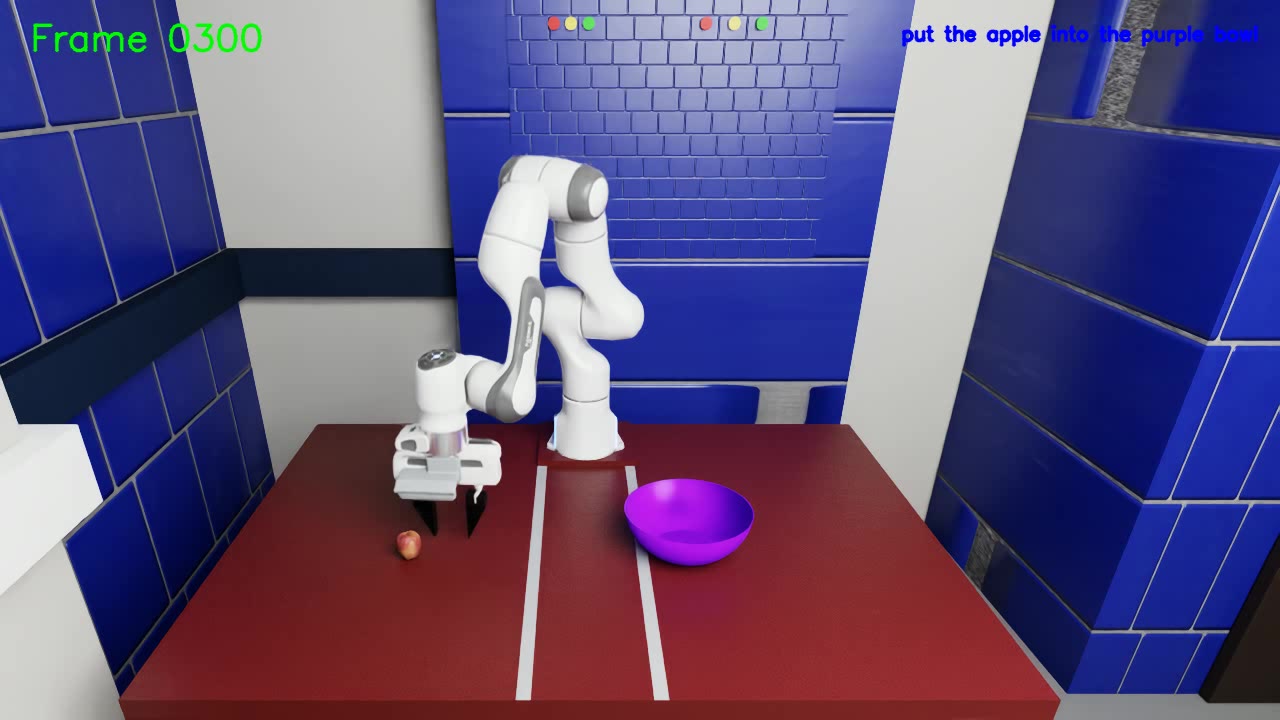} \\
\end{tabular}
\caption{\textbf{Effect of changing the robot's appearance.}
DINOv2 evaluation frames with the robot's materials changed (top) or
unchanged (bottom). The two rows use the same room textures. For each
texture draw, we show the first frame and frame 300. The arm poses can
differ by frame 300 because the retrieved actions depend on the images.}
\label{fig:app_texture_norobot}
\end{figure}

\subsection{Drift and Direct Error on Common Queries}
\label{app:common_query}

Drift is measured on each encoder's own rollouts, so different actions can
lead to different visited states. To remove this effect, we evaluate retrieval
offline on the same recorded images for every method: an Apple memory of 100
demonstrations, 10 unseen demonstrations as queries (1,215 query frames) and
DINOv2 CLS features. For each query we compute the distance from the current
hand position to the VisionNN pick (direct error), from the current hand
position to the StateNN pick, and between the two picks (Drift). All are
Euclidean end-effector position distances in mm. We average within each
episode and then across episodes.

\begin{table}[ht]
\centering

\caption{\textbf{Common-query distances} (mm; Apple memory, 1,215 unseen
query frames, DINOv2 CLS).}
\label{tab:app_common_query}
\scriptsize
\begin{tabular}{@{}lc@{}}
\toprule
\textbf{Distance} & \textbf{mm} \\
\midrule
Current hand $\rightarrow$ VisionNN pick (direct error) & 7.06 \\
Current hand $\rightarrow$ StateNN pick & 2.99 \\
StateNN pick $\leftrightarrow$ VisionNN pick (Drift) & 7.02 \\
\bottomrule
\end{tabular}
\end{table}

The mean Drift (7.02\,mm) was close to the mean direct error (7.06\,mm)
on these recorded queries. The two measures can still differ for individual
queries. StateNN uses the current state to select a reference from memory,
while direct error compares the visual match with the current position
itself. In closed-loop evaluation, the actions taken also affect the states
visited later in the rollout (Appendix~\ref{app:richer_state}).

\subsection{A Richer State Reference for Drift}
\label{app:richer_state}

StateNN uses only the end-effector pose and gripper state. We test whether a
richer reference changes Drift, using a separate simulation experiment with an apple and
a gray plate on a 3$\times$3 position grid (60-demonstration memory). We keep
each query's visual pick fixed and change only the state reference, adding
object poses relative to the end effector, the 7 joint angles and motion
history over the last 0.1--0.2\,s, one at a time and together. The analysis
uses 5,992 expert query frames and 431 closed-loop rollouts. The variants R1--R5
normalize each block by its median scale; R1 applies this normalization to the
original end-effector and gripper state only.

\begin{table}[ht]
\centering

\caption{\textbf{Richer state references on expert queries} (DINOv2 CLS,
5,992 frames). Direct error and Drift in mm; the last two columns give the
error of the state-reference pick with respect to the query in apple position
relative to the end effector (mm) and in joint angles (RMS, rad).}
\label{tab:app_richer_state}
\scriptsize
\setlength{\tabcolsep}{4pt}
\begin{tabular}{@{}lcccc@{}}
\toprule
\textbf{State reference} & \textbf{Direct error} & \textbf{Drift} & \textbf{Apple error} & \textbf{Joint error} \\
\midrule
R0: original  & 6.64 & 5.42 & 10.1 & 0.058 \\
R1: normalized pose + gripper & 6.64 & 10.38 & 12.0 & 0.055 \\
R2: R1 + object poses & 6.64 & 12.02 & 4.0 & 0.074 \\
R3: R1 + joint angles & 6.64 & 7.70 & 10.6 & 0.024 \\
R4: R1 + motion history & 6.64 & 9.53 & 9.0 & 0.052 \\
R5: R1 + all & 6.64 & 7.15 & 4.7 & 0.038 \\
\bottomrule
\end{tabular}
\end{table}

Adding object poses reduced apple-position error from 10.1 to 4.0\,mm
relative to the original reference. Adding joint angles reduced joint error
from 0.058 to 0.024\,rad. Mean Drift rose from 5.42\,mm to 7.15--12.02\,mm
across the richer, normalized references. A demonstration can match the
scene more closely while lying farther from the visual match.

In closed-loop rollouts, Drift with the original
reference is negatively associated with grasp success for every readout
(point-biserial $r$: DINOv2 CLS $-0.25$, DINOv2 mean-patch $-0.25$,
$\pi_{0.5}$ $-0.50$, X-VLA $-0.40$), about as strongly as the direct error
($-0.27$, $-0.32$, $-0.44$, $-0.36$). Adding objects, joints or history at the
original weights (with a small, pre-specified coefficient) changes Drift by at
most 0.5\,mm on expert queries and $r$ by at most 0.04. Changing the weights has a larger effect (normalization alone changes $r$ by $+0.35$, $-0.15$,
$+0.54$ and $+0.62$). Over the first five replanning steps of a rollout (about
0.4\,s, before the paths diverge), the association is weak, so the
rollout-level association is carried by later behavior. Place successes were
too rare in this experiment to test. We conclude that hand pose alone is not the
task state once objects move, and we therefore present Drift as a
retrieval-consistency check rather than as task-state recovery.

\subsection{Memory Size, Diversity and Retrieval Along the Trial (Offline)}
\label{app:offline_memory}

On the same apple--plate experiment (DINOv2 CLS, stored frames), we vary the
memory while keeping the queries fixed. The direct error falls with memory
size: on unseen layouts from 20.2 to 14.7 to 12.0\,mm for 12, 30 and 60
demonstrations, and on seen layouts from 9.7 to 8.3 to 5.1\,mm. At a fixed size
of 30 demonstrations, a
memory covering 6 layouts retrieves a demonstration of the correct layout for
78\% of seen-layout queries, against 50\% for a memory covering 3 layouts.

In the closed-loop apple--plate trials, we measure the share of
approach steps whose retrieved demonstration has the actual apple position.
It is 82--95\% in grasped trials and 13--78\% in failed trials. For $\pi_{0.5}$
and X-VLA, the first step retrieves the right apple position in 78--80\% of
trials on seen layouts but only 10--17\% on unseen layouts. This is an
association, not proof of cause.

\subsection{Probe--VLA Correlation With All Four Models}
\label{app:vla_correlation}

Table~\ref{tab:app_vla_correlation} recomputes the probe--VLA correlations of
Sec.~\ref{sec:rq2} from the Apple results of Table~\ref{tab:rq2_policy},
with and without OpenVLA, and separates agreement across conditions from
agreement on rankings within a condition.

\begin{table}[ht]
\centering

\caption{\textbf{Probe--VLA agreement} (Apple, six conditions). Pearson $r$
pooled over models and conditions, per model across conditions, and Kendall
$\tau$ between the four-model rankings within a condition (averaged over
conditions).}
\label{tab:app_vla_correlation}
\scriptsize
\setlength{\tabcolsep}{4pt}
\begin{tabular}{@{}llcc@{}}
\toprule
\textbf{Comparison} & \textbf{Models} & \textbf{Grasp} & \textbf{Place} \\
\midrule
NN vs.\ full VLA, pooled $r$ & 3 (without OpenVLA) & 0.64 & 0.63 \\
NN vs.\ full VLA, pooled $r$ & 4 & 0.57 & 0.40 \\
MLP vs.\ full VLA, pooled $r$ & 3 (without OpenVLA) & 0.71 & 0.63 \\
MLP vs.\ full VLA, pooled $r$ & 4 & 0.63 & 0.57 \\
\midrule
NN vs.\ full VLA, $r$ across conditions & OpenVLA & 0.90 & 0.71 \\
 & GR00T & 0.89 & 0.86 \\
 & $\pi_{0.5}$ & 0.34 & 0.23 \\
 & X-VLA & 0.13 & 0.39 \\
\midrule
NN vs.\ full VLA, Kendall $\tau$ within a condition & 4 & 0.12 & 0.08 \\
\bottomrule
\end{tabular}
\end{table}

Across conditions, NN and full-VLA success vary together more closely
for OpenVLA and GR00T than for $\pi_{0.5}$ and X-VLA.
Within a condition, the two evaluations show little agreement on model
rankings. The four-model comparison includes OpenVLA-OFT, whose MLP action
head fit our small fine-tuning set faster than the diffusion or flow-matching
action experts. We also report the three-model subset to show how much
including OpenVLA affects the pooled correlations.
Experiment~2 trains the same MLP architecture separately on each encoder.
A comparison using a shared action architecture at full VLA scale remains
future work.

\subsection{Extended Apple Evaluation With 100 Rollouts per Cell}
\label{app:rerun100}

We repeated Exp.~1 on Apple with 100 rollouts for each of nine encoders
and seven conditions (6,300 rollouts). We used the six conditions in
Table~\ref{tab:rq1} and a seventh that preserves the robot's appearance
during texture changes (Appendix~\ref{app:texture_norobot}). The memory
contains 100 demonstrations. Dataset Init.\ uses 100 starts with one run
each, Unseen Init.\ uses 25 starts with four runs each, and each visual
shift uses 20 starts with five runs each (Table~\ref{tab:app_protocols}).
A trial counts when its 600 simulation frames take 30--50\,s of wall time and the
policy executes at least 250 actions. Intervals are 95\% start-cluster bootstrap
intervals: whole start groups are resampled (the 100, 25 or 20 starts of a cell, 10{,}000
resamples), so the runs from one start stay together.

\begin{table}[ht]
\centering

\caption{\textbf{Extended Exp.~1, Apple, $n=100$ per cell} (Dataset Init.: 100 starts
$\times$ 1 run; Unseen Init.: 25 starts $\times$ 4 runs; other conditions: 20 starts $\times$ 5 runs; 100-demonstration memory). Each cell lists Grasp (\%), Place
(\%), Drift (mm) and direct error (mm), the distance from the robot's
current end-effector position at query time to the end effector of the
VisionNN-retrieved frame (fourth line, mean over a trial's replans), with 95\%
start-cluster bootstrap intervals in brackets (10{,}000 resamples of the start
episodes; Drift and direct error are means over rollouts).
}
\label{tab:app_rerun100}
\tiny
\setlength{\tabcolsep}{2.5pt}
\resizebox{\linewidth}{!}{%
\begin{tabular}{@{}lccccccc@{}}
\toprule
\textbf{Encoder} & \textbf{Dataset Init.} & \textbf{Unseen Init.} & \textbf{Light Int.} & \textbf{Light Color} & \textbf{Camera Pose} & \textbf{Texture} & \textbf{Texture w/o robot} \\
\midrule
DINOv2 & \makecell{76 [67--84]\\ 57 [47--67]\\ 43 [37--51]\\ 52 [45--60]} & \makecell{51 [38--64]\\ 36 [26--47]\\ 43 [38--49]\\ 54 [48--61]} & \makecell{62 [52--71]\\ 44 [36--52]\\ 75 [61--93]\\ 91 [75--112]} & \makecell{60 [49--70]\\ 40 [27--53]\\ 52 [45--59]\\ 66 [59--74]} & \makecell{39 [29--49]\\ 30 [21--39]\\ 114 [99--131]\\ 148 [125--172]} & \makecell{3 [0--6]\\ 2 [0--5]\\ 272 [255--289]\\ 363 [336--394]} & \makecell{12 [6--19]\\ 10 [5--15]\\ 131 [112--151]\\ 160 [136--184]} \\
\addlinespace[2pt]
SigLIP & \makecell{71 [62--80]\\ 65 [55--74]\\ 88 [71--106]\\ 126 [99--157]} & \makecell{83 [73--92]\\ 65 [53--77]\\ 73 [61--85]\\ 105 [87--125]} & \makecell{58 [44--71]\\ 50 [38--62]\\ 115 [89--143]\\ 156 [118--197]} & \makecell{23 [13--33]\\ 9 [4--15]\\ 257 [211--303]\\ 366 [296--435]} & \makecell{44 [29--59]\\ 33 [19--47]\\ 157 [129--187]\\ 247 [201--300]} & \makecell{1 [0--3]\\ 1 [0--3]\\ 353 [325--379]\\ 521 [466--577]} & \makecell{15 [9--22]\\ 8 [4--12]\\ 212 [180--244]\\ 301 [253--349]} \\
\addlinespace[2pt]
DINO-SigLIP & \makecell{69 [60--78]\\ 48 [38--58]\\ 72 [59--87]\\ 106 [85--129]} & \makecell{68 [57--79]\\ 51 [40--61]\\ 69 [55--85]\\ 99 [79--121]} & \makecell{59 [45--73]\\ 30 [20--40]\\ 108 [88--128]\\ 163 [132--195]} & \makecell{66 [58--74]\\ 37 [28--46]\\ 78 [55--106]\\ 107 [78--141]} & \makecell{75 [62--87]\\ 58 [44--71]\\ 77 [54--102]\\ 108 [75--148]} & \makecell{14 [8--20]\\ 11 [6--17]\\ 292 [252--334]\\ 431 [365--501]} & \makecell{14 [7--22]\\ 8 [3--14]\\ 285 [257--315]\\ 398 [350--444]} \\
\addlinespace[2pt]
Prismatic & \makecell{72 [64--80]\\ 50 [43--58]\\ 68 [54--85]\\ 100 [85--129]} & \makecell{69 [57--79]\\ 53 [43--64]\\ 65 [55--80]\\ 94 [76--120]} & \makecell{59 [47--71]\\ 33 [26--47]\\ 103 [89--120]\\ 156 [142--185]} & \makecell{68 [60--76]\\ 37 [29--46]\\ 77 [64--112]\\ 104 [88--143]} & \makecell{75 [62--87]\\ 60 [47--74]\\ 75 [54--102]\\ 106 [78--143]} & \makecell{16 [9--22]\\ 13 [8--17]\\ 272 [246--327]\\ 411 [332--481]} & \makecell{12 [4--20]\\ 5 [1--10]\\ 295 [269--325]\\ 409 [371--457]} \\
\addlinespace[2pt]
PaliGemma & \makecell{72 [63--81]\\ 41 [32--51]\\ 76 [63--90]\\ 106 [88--127]} & \makecell{71 [63--79]\\ 29 [20--38]\\ 94 [83--106]\\ 145 [126--164]} & \makecell{24 [13--35]\\ 13 [7--20]\\ 164 [150--179]\\ 218 [199--237]} & \makecell{64 [54--73]\\ 37 [28--46]\\ 104 [68--146]\\ 133 [88--189]} & \makecell{43 [32--54]\\ 9 [4--14]\\ 156 [131--185]\\ 232 [190--284]} & \makecell{9 [3--16]\\ 4 [0--9]\\ 308 [281--334]\\ 465 [424--508]} & \makecell{18 [9--28]\\ 7 [2--13]\\ 278 [237--318]\\ 418 [353--482]} \\
\addlinespace[2pt]
OpenVLA & \makecell{79 [71--87]\\ 55 [45--64]\\ 28 [25--32]\\ 41 [36--47]} & \makecell{68 [55--80]\\ 49 [33--65]\\ 35 [28--42]\\ 58 [45--74]} & \makecell{73 [60--85]\\ 56 [42--69]\\ 43 [34--56]\\ 64 [51--86]} & \makecell{88 [75--98]\\ 77 [63--89]\\ 33 [28--39]\\ 46 [37--56]} & \makecell{82 [71--92]\\ 33 [23--43]\\ 54 [43--68]\\ 87 [69--107]} & \makecell{32 [23--42]\\ 18 [11--26]\\ 158 [122--200]\\ 250 [186--330]} & \makecell{33 [24--43]\\ 15 [9--22]\\ 152 [125--180]\\ 221 [178--267]} \\
\addlinespace[2pt]
$\pi_{0.5}$ & \makecell{92 [86--97]\\ 71 [62--80]\\ 30 [26--34]\\ 41 [36--46]} & \makecell{94 [88--98]\\ 64 [49--78]\\ 41 [32--52]\\ 58 [45--73]} & \makecell{78 [73--83]\\ 43 [34--53]\\ 54 [47--61]\\ 74 [66--82]} & \makecell{81 [72--89]\\ 65 [54--75]\\ 54 [47--62]\\ 69 [61--79]} & \makecell{71 [59--82]\\ 11 [5--17]\\ 87 [77--96]\\ 128 [118--138]} & \makecell{14 [8--20]\\ 5 [2--9]\\ 214 [187--242]\\ 297 [253--341]} & \makecell{36 [26--47]\\ 21 [13--30]\\ 120 [92--152]\\ 166 [126--213]} \\
\addlinespace[2pt]
X-VLA & \makecell{95 [90--99]\\ 82 [74--89]\\ 32 [26--40]\\ 45 [36--59]} & \makecell{98 [95--100]\\ 85 [77--92]\\ 27 [22--34]\\ 39 [30--50]} & \makecell{95 [91--98]\\ 66 [58--74]\\ 49 [41--58]\\ 74 [62--88]} & \makecell{96 [91--100]\\ 74 [64--84]\\ 51 [41--62]\\ 71 [56--87]} & \makecell{99 [97--100]\\ 42 [33--51]\\ 52 [44--62]\\ 85 [74--100]} & \makecell{52 [41--62]\\ 19 [11--28]\\ 142 [122--163]\\ 198 [169--227]} & \makecell{65 [55--74]\\ 21 [14--28]\\ 76 [62--90]\\ 114 [95--133]} \\
\addlinespace[2pt]
GR00T & \makecell{57 [47--67]\\ 41 [31--51]\\ 117 [99--135]\\ 157 [130--185]} & \makecell{38 [22--55]\\ 35 [19--51]\\ 121 [95--147]\\ 151 [119--183]} & \makecell{28 [17--39]\\ 13 [6--21]\\ 197 [168--226]\\ 267 [230--305]} & \makecell{7 [2--13]\\ 4 [1--8]\\ 299 [264--335]\\ 411 [353--471]} & \makecell{17 [8--28]\\ 8 [2--16]\\ 216 [188--244]\\ 306 [256--361]} & \makecell{9 [3--17]\\ 4 [1--8]\\ 315 [266--360]\\ 461 [382--534]} & \makecell{15 [7--24]\\ 10 [4--16]\\ 318 [272--362]\\ 446 [373--521]} \\
\addlinespace[2pt]
\bottomrule
\end{tabular}%
}
\end{table}

\begin{table}[ht]
\centering

\caption{\textbf{Original ($n=25$) and extended ($n=100$) Apple results, mean over
the nine encoders}. Grasp / Place in
\%, Drift in mm.}
\label{tab:app_rerun_compare}
\scriptsize
\setlength{\tabcolsep}{4pt}
\begin{tabular}{@{}l cc cc@{}}
\toprule
& \multicolumn{2}{c}{\textbf{Grasp / Place}} & \multicolumn{2}{c}{\textbf{Drift}} \\
\cmidrule(lr){2-3}\cmidrule(l){4-5}
\textbf{Condition} & $n=25$ & $n=100$ & $n=25$ & $n=100$ \\
\midrule
Dataset Init. & 86.7 / 62.2 & 75.9 / 56.7 & 54.1 & 61.6 \\
Unseen Init.  & 77.3 / 56.9 & 71.1 / 51.9 & 67.7 & 63.1 \\
Light Int.    & 67.1 / 48.4 & 59.6 / 38.7 & 82.4 & 100.9 \\
Light Color   & 68.0 / 50.2 & 61.4 / 42.2 & 91.4 & 111.7 \\
Camera Pose   & 66.2 / 45.3 & 60.6 / 31.6 & 111.6 & 109.8 \\
Texture       & 19.6 / 8.0  & 16.7 / 8.6  & 241.7 & 258.4 \\
\bottomrule
\end{tabular}
\end{table}

Across the six shared conditions, Texture remained the most difficult.
The correlation between Drift and Grasp was $-0.88$ in the original
evaluation and $-0.93$ in the extended evaluation (95\% bootstrap interval
for the latter $[-0.93,-0.88]$). The corresponding correlations with Place
were $-0.80$ and $-0.83$. Average success under familiar conditions was
lower in the extended evaluation.

Replacing only the NN results in Table~\ref{tab:app_vla_correlation}
with the 100-rollout estimates changed the pooled NN--VLA correlations
from $0.57$ to $0.60$ for Grasp and from $0.40$ to $0.67$ for Place.
Mean within-condition Kendall's $\tau$ rose from $0.12$ to $0.32$ for
Grasp and from $0.08$ to $0.47$ for Place. Agreement on model rankings
therefore varied with the evaluation protocol.

\FloatBarrier
\subsection{VisionNN on LIBERO}
\label{app:libero}

We also tested VisionNN on LIBERO-Spatial \citep{liu2023liberobenchmarkingknowledgetransfer},
a separate simulation benchmark with ten tasks.

\begin{itemize}[leftmargin=*,itemsep=1pt]
  \item Evaluation: 20 official starts per task (200 episodes per condition).
  \item Probe: VisionNN as in Section~\ref{sec:method}: $k=1$, cosine
  similarity, front and wrist features concatenated. We train no additional action predictor.
  \item Memory: 100 demonstrations per task, each 100--200 frames long.
  \item Encoders: the vision encoders of four VLAs, OpenVLA-OFT
  \citep{kim2025finetuningvisionlanguageactionmodelsoptimizing}, X-VLA
  \citep{zheng2025xvlasoftpromptedtransformerscalable}, $\pi_{0.5}$
  \citep{intelligence2025pi05visionlanguageactionmodelopenworld} and GR00T N1.7
  \citep{nvidia2025gr00tn1openfoundation}, each in two versions:
  \begin{itemize}
    \item \emph{Base}: the backbone before training on robot data.
    \item \emph{LIBERO-fine-tuned}: the encoder of the VLA's official
    LIBERO-fine-tuned release.
  \end{itemize}
  \item Metrics: LIBERO's success criterion and our grasp detector.
  \item Levels: the six conditions of Exp.~1 (Dataset Init., Unseen Init.,
  Light Int., Light Color, Camera Pose, Texture), applied to LIBERO.
\end{itemize}

\paragraph{Full-policy evaluation.}
We first evaluated each full VLA with its own evaluation script
(Table~\ref{tab:app_libero_vla}). Success ranged from 97.0\% to 98.6\%.
The published X-VLA result averages four suites and is therefore only an
approximate comparison.

\begin{table}[ht]
\centering

\caption{\textbf{Full VLAs on LIBERO-Spatial}, each with its authors'
evaluation script, 50 starts per task (500 episodes; GR00T: 200).
95\% Wilson intervals. $^\dagger$Mean of four LIBERO suites.
}
\label{tab:app_libero_vla}
\small
\begin{tabular}{@{}lccc@{}}
\toprule
\textbf{Model} & \textbf{Success} & \textbf{Success (\%)} & \textbf{Published (\%)} \\
\midrule
OpenVLA-OFT & 493/500 & 98.6 [97, 99] & 97.6 \\
X-VLA       & 485/500 & 97.0 [95, 98] & 98.1$^\dagger$ \\
$\pi_{0.5}$ & 489/500 & 97.8 [96, 99] & 98.8 \\
GR00T N1.7  & 196/200 & 98.0 [95, 99] & 97.7 \\
\bottomrule
\end{tabular}
\end{table}

\paragraph{Action retrieval.}
Using the frozen encoders from the four LIBERO releases, VisionNN achieved
53.5--69.5\% success under Dataset Init.\ (Table~\ref{tab:app_libero_nn}).
For OpenVLA-OFT, X-VLA and $\pi_{0.5}$, these encoders improved success by
4--4.5 percentage points and Grasp by 7--11.5 points relative to the base
encoders. The 95\% intervals overlap. GR00T keeps its vision tower frozen
during post-training, so its comparison reflects differences in VLA
pretraining.

\begin{table}[ht]
\centering

\caption{\textbf{VisionNN on LIBERO-Spatial, Dataset Init.} (200 episodes
per cell). Success and Grasp in \%, 95\% Wilson intervals in brackets.
}
\label{tab:app_libero_nn}
\small
\setlength{\tabcolsep}{4pt}
\begin{tabular}{@{}lcccc@{}}
\toprule
 & \multicolumn{2}{c}{\textbf{Base encoder}} & \multicolumn{2}{c}{\textbf{LIBERO-adapted encoder}} \\
\cmidrule(lr){2-3}\cmidrule(l){4-5}
\textbf{VLA} & \textbf{Success} & \textbf{Grasp} & \textbf{Success} & \textbf{Grasp} \\
\midrule
OpenVLA-OFT & 65.5 [59, 72] & 70.5 [64, 76] & 69.5 [63, 75] & 82.0 [76, 87] \\
X-VLA       & 61.5 [55, 68] & 70.5 [64, 76] & 65.5 [59, 72] & 78.5 [72, 84] \\
$\pi_{0.5}$ & 49.0 [42, 56] & 65.5 [59, 72] & 53.5 [47, 60] & 72.5 [66, 78] \\
GR00T N1.7  & 68.0 [61, 74] & 84.5 [79, 89] & 64.5 [58, 71] & 77.0 [71, 82] \\
\bottomrule
\end{tabular}
\end{table}

\paragraph{Robustness across conditions.}
Unseen robot starts were the most difficult condition for all four
VisionNN configurations, with 3--6\% success
(Table~\ref{tab:app_libero_levels}). This was also the most difficult
condition for three full VLAs. X-VLA performed worst under Camera Pose
(63.5\%, compared with 82.5\% for unseen starts).
Under lighting, camera and texture changes, full-policy success was at
least 93\% in all other cases. VisionNN was more variable. With the GR00T
encoder, success fell to 19.5\% under Light Color and 10.5\% under Texture.
With X-VLA, it ranged from 57\% to 70\% across these visual changes.
Across the 24 model--condition pairs, the Spearman correlation between
VisionNN and full-policy success was $\rho=0.41$ ($p=0.05$).

\begin{table}[ht]
\centering

\caption{\textbf{LIBERO-Spatial success (\%) by level}, 200 episodes per
cell. VisionNN uses the LIBERO-adapted encoders. Full VLAs use one
220-step episode cap for all models (X-VLA's own script allows 800 steps).
}
\label{tab:app_libero_levels}
\scriptsize
\setlength{\tabcolsep}{3pt}
\begin{tabular}{@{}llcccccc@{}}
\toprule
 & \textbf{Model} & \textbf{Dataset Init.} & \textbf{Unseen Init.} & \textbf{Light Int.} & \textbf{Light Color} & \textbf{Camera Pose} & \textbf{Texture} \\
\midrule
\multirow{4}{*}{Full VLA}
 & OpenVLA-OFT & 99.5 & 16.0 & 98.5 & 97.0 & 96.0 & 98.5 \\
 & X-VLA       & 97.0 & 82.5 & 97.0 & 98.0 & 63.5 & 97.5 \\
 & $\pi_{0.5}$ & 98.5 & 62.0 & 99.5 & 98.5 & 99.5 & 98.5 \\
 & GR00T N1.7  & 98.0 & 25.5 & 98.0 & 98.0 & 93.5 & 97.0 \\
\midrule
\multirow{4}{*}{VisionNN}
 & OpenVLA-OFT & 69.5 & 3.0 & 64.5 & 69.5 & 35.5 & 49.0 \\
 & X-VLA       & 65.5 & 4.0 & 68.0 & 70.0 & 57.0 & 65.5 \\
 & $\pi_{0.5}$ & 53.5 & 6.0 & 55.0 & 56.5 & 50.5 & 48.5 \\
 & GR00T N1.7  & 64.5 & 4.0 & 59.0 & 19.5 & 49.5 & 10.5 \\
\bottomrule
\end{tabular}
\end{table}

These results show that retrieval can solve more than half of the
episodes under the standard LIBERO-Spatial setup. Performance depends
strongly on the starting pose, and the ordering of the encoders does
not consistently match that of the full policies.

\FloatBarrier
\subsection{Cross-Domain Execution and Scene Setup}
\label{app:matched_state}

\paragraph{Execution.}
In Exp.~3, we pass the recorded end-effector changes from the source domain
to the same controller in both domains, without a coordinate or camera
calibration conversion.

\paragraph{Scene setup.}
We recreated the physical scene in simulation and aligned the end-effector
pose, joint configuration, object and bowl positions as closely as possible.
The two policies can still visit different states during execution.
The transfer results alone therefore cannot isolate the contribution of
visual differences between domains.

\subsection{Extended Limitations}
\label{app:limitations}

\noindent\textbf{Fixed locations.}
Exp.~1--3 keep the pick and place locations fixed, so arm tracking may
suffice despite changes to the start pose or visual conditions. The
moving-object tests use a 3$\times$3 grid
(Appendices~\ref{app:moving_objects} and~\ref{app:fixed_start}).
Unseen layouts remain difficult, including when the robot start is
fixed and object positions are jittered.

\par\noindent\textbf{Action execution.}
NN, Linear, and MLP share an action interface, while the full VLAs use
their own inference code with chunk size 4. Probe--VLA differences may
therefore reflect execution as well as representation quality.

\par\noindent\textbf{Benchmark scope.}
The LIBERO probe evaluation covers LIBERO-Spatial only
(Appendix~\ref{app:libero}).

\par\noindent\textbf{State reference.}
StateNN uses only end-effector pose and gripper state. Drift measures
retrieval consistency, not recovery of the full task state
(Appendix~\ref{app:richer_state}).

\end{document}